\pdfoutput=1
\PassOptionsToPackage{table,dvipsnames}{xcolor}
\documentclass[10pt,twocolumn,letterpaper]{article}

\usepackage[pagenumbers]{cvpr}

\usepackage{amsmath}
\usepackage{mathtools}
\usepackage{amssymb}
\usepackage{booktabs}
\usepackage{multirow}
\usepackage{graphicx}
\usepackage{xspace}

\newcommand{\paper}{LoopMap\xspace}

\usepackage{xcolor}
\definecolor{tabfirst}{HTML}{F2B2B9}
\definecolor{tabsecond}{HTML}{FCE2E5}
\definecolor{tabdrop}{RGB}{220,0,0}

\makeatletter
\renewcommand\paragraph{\@startsection{paragraph}{4}{\z@}{0.18\baselineskip}{-1em}{\normalfont\normalsize\bfseries}}
\makeatother

\AtBeginDocument{\captionsetup[table]{skip=3pt}\captionsetup[figure]{skip=4pt}}

\definecolor{cvprblue}{rgb}{0.21,0.49,0.74}
\usepackage[pagebackref,breaklinks,colorlinks,allcolors=cvprblue]{hyperref}

\def\confName{CVPR}
\def\confYear{2027}

\title{
\vspace{-45pt}
Structure-from-Motion by Looping a Feedforward Transformer}
\author{%
Linfei Pan$^{1}$ \quad
Samuel Rota Bul\`{o}$^{1}$ \quad
Nikhil Keetha$^{1,2}$ \quad
Duncan Zauss$^{1}$ \quad
Yuchen Zhang$^{2}$ \\
Manuel Lopez-Antequera$^{1}$ \quad
Peter Hedman$^{1}$ \quad
Peter Kontschieder$^{1}$ \quad
Johannes Sch\"{o}nberger$^{1}$ \\[3pt]
{\small $^{1}$Meta Reality Labs \qquad $^{2}$Carnegie Mellon University} \\[2pt]
{\small \url{https://facebookresearch.github.io/loopmap/}}
}

\begin{document}
\twocolumn[{%
\renewcommand\twocolumn[1][]{#1}%
\maketitle
\vspace{-30pt}
\begin{center}
    \centering
    \includegraphics[width=\textwidth]{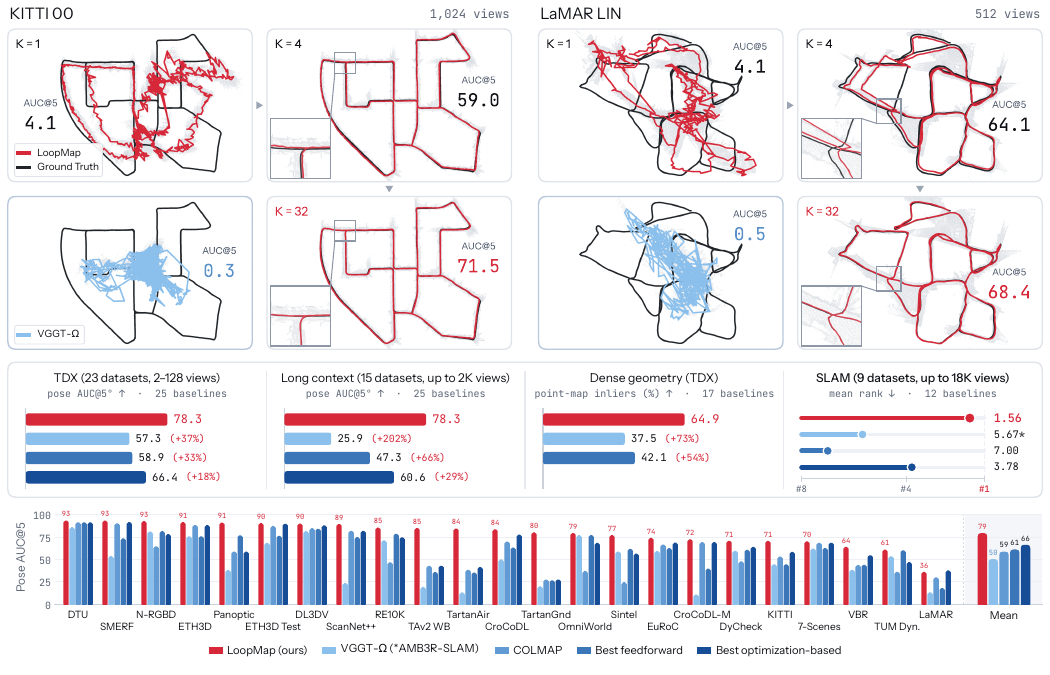}
    \vspace{-15pt}
    \captionof{figure}{
        \textbf{\paper iteratively refines its reconstruction in latent space and outperforms every feedforward and optimization-based baseline across all benchmark suites.}
\textbf{Top:} KITTI~00~\cite{geiger2012kitti} and LaMAR LIN~\cite{sarlin2022lamar}, reconstructed by VGGT-$\Omega$~\cite{wang2026vggtomega} and \paper after $K{=}1$, 4, and 32 iterations.
\textbf{Middle:} Summary across TDX, long context, dense geometry, and SLAM, with relative gains shown for pose and geometry (\cref{tab:main} and~\cref{tab:slam}).
\textbf{Bottom:} Pose AUC@5 on all 23 datasets (sorted by \paper), averaged over TDX and long context, vs.\ COLMAP~\cite{schonberger2016sfm}, VGGT-$\Omega$, and the per-dataset best feedforward and optimization-based~\cite{pan2024glomap,pan2026gluemap} baselines.
    }
    \label{fig:teaser}
\end{center}%
\vspace{2pt}
}]

\begin{abstract}
Feedforward 3D reconstruction models predict cameras and geometry in a single pass: unlike classical Structure-from-Motion, they cannot refine their estimates, and their accuracy drops on more difficult problems. We trace this degradation to their fixed depth: in a controlled study, trained transformers propagate pose information only locally through the graph of overlapping views, and the depth they need grows linearly with the view-graph radius. We propose a simple, architecture-agnostic recipe that loops a pretrained feedforward model, adding depth at test time by reusing its weights and letting the model correct its own estimate, with the image encodings re-injected at every iteration as an anchor. Trained at random depths with the memory of a single pass, it stays stable far beyond its training horizon and adapts its iterations to each input. Applied to VGGT-$\Omega$, the recipe yields \paper, which outperforms all feedforward and optimization-based baselines in camera and geometry accuracy across 23 datasets on average, with margins that grow on hard view graphs and long sequences. Iterating improves accuracy even on the easiest view graphs, and the same model also reconstructs scenes incrementally, hierarchically, or across sessions without being trained for it. We release model weights and code.
\end{abstract}

\section{Introduction}
\label{sec:introduction}

3D reconstruction is a fundamental computer vision task with many downstream applications, such as localization~\cite{sarlin2019coarse,sarlin2020superglue}, view synthesis~\cite{kerbl20233dgs}, navigation~\cite{savva2019habitat,zhu2017target}, interaction~\cite{brohan2023rt2,ze2024dp3}, and other embodied tasks~\cite{driess2023palme,kim2024openvla}.
It estimates camera poses and scene geometry from a collection of ordered or unordered images.
Improving reconstruction matters both as an end task and as a route towards more broadly useful spatial intelligence.

Classical Structure-from-Motion (SfM) pipelines combine feature matching, view selection, global pose estimation, and bundle adjustment (BA)~\cite{triggs2000bundle,schonberger2016sfm,pan2024glomap}, and after decades of development they reconstruct thousands of images robustly and accurately.
However, their many interdependent stages require expert knowledge for tuning, and their non-convex objectives can settle in poor local minima when tracks are insufficient or unreliable~\cite{pan2024glomap,pan2026gluemap}.
Feedforward models instead predict cameras and dense geometry directly from an image set~\cite{wang2024dust3r,wang2025vggt,keetha2026mapanything,wang2026vggtomega}, replacing the pipeline with a single learned mapping that is simple, fast, and robust.
Yet optimization-based pipelines equipped with modern learned components for matching~\cite{lindenberger2026flexglue} and calibration~\cite{tiradogarin2025anycalib} still clearly outperform state-of-the-art feedforward models at strict pose thresholds and on long sequences (\cref{sec:main_results}).
A key reason is that they refine their estimates until convergence, whereas feedforward models attempt to reconstruct every input in a single shot, regardless of how difficult it is to reconstruct them.
Their pose accuracy degrades sharply as the view-graph radius grows and can even drop when more images of the same scene are provided~\cite{pan2026gluemap}.\looseness=-1

Our controlled study (\cref{sec:depth_vs_diameter}) attributes this degradation to the fixed depth of these models: a trained transformer poses views at most one hop (a step between overlapping views) per layer, even on view graphs from its own training distribution, although far fewer layers would suffice in principle~\cite{sanford2024transformers}.
The depth needed to recover global camera poses thus grows linearly with the radius of the covisibility graph, and a network of fixed depth covers only a bounded radius, so reconstruction requires computation that scales with problem difficulty.
Looped transformers~\cite{dehghani2019universal,yang2024looped} provide exactly this: they repeatedly apply the same network to its own state, so that the effective depth can grow at test time without adding parameters.\looseness=-1

With \paper we propose a simple, architecture-agnostic recipe that turns a pretrained feedforward model into a looped latent optimizer (\cref{sec:method}).
The model encodes the images once and repeatedly applies its multi-view aggregator to its own latent scene state, which is fused with the fixed image encodings at every iteration.
This re-injection keeps the refinement anchored to the observations: previous looped reconstruction models replay only their latent state and degrade when run beyond their trained number of iterations~\cite{burzio2026dejaview}, whereas ours remains stable far beyond its training horizon.
The fusion is initialized so that every iteration initially reproduces the pretrained model, and training at random depths with gradients through only the last iteration keeps the memory of a single forward pass.
At test time, a simple criterion on the change of the latent state adapts the number of iterations to each input without decoding intermediate predictions.
We find that our proposed recipe also transfers to other backbones~\cite{burzio2026dejaview,lin2025da3} (\cref{sec:other_models}).

Applied to VGGT-$\Omega$~\cite{wang2026vggtomega}, this recipe yields \paper, which outperforms all feedforward and optimization-based baselines across the 23 datasets of our benchmark on average (\cref{sec:main_results}).
Iteration, not capacity, is the source of this gain: a few iterations of the same network clearly outperform a deeper network at the same compute (\cref{sec:ablation}).
The benefit grows with difficulty (\cref{fig:teaser}, \cref{sec:difficulty}): after a single iteration, \paper degrades on large and sparse view graphs like all baselines, whereas with adaptive iterations its accuracy remains nearly constant, and the compute it needs grows with the view-graph radius.
Although trained on at most 128 views, \paper remains accurate on scenes with thousands of frames, and without any SLAM-specific training, it ranks in the top two on all 9 SLAM benchmarks.

Remarkably, without supervision of its intermediate steps, \paper learns an optimizer-like behavior, akin to iterative matching, triangulation, disambiguation, pose graph optimization, and BA all at once.
On image sets of up to 128 views, BA does not further improve its poses, and it recovers quickly from perturbed or partially reset latent states.
Because its update does not depend on how many iterations have led to the current state, new views or partial reconstructions can simply be added to the state and jointly refined.
Without dedicated training, it thus supports incremental, hierarchical, and multi-session SfM with accuracy comparable to the global setting, and outperforms Solv3R~\cite{kwak2026solv3r}, a concurrent approach trained specifically for these settings, by a large margin (\cref{sec:paradigms}).

In summary, \textbf{our main contributions} are:
(1)~controlled evidence that trained transformers propagate camera poses by only about one hop per layer, so that the depth needed for global pose estimation grows with the view-graph radius;
(2)~a simple, architecture-agnostic recipe that turns pretrained feedforward models into looped latent optimizers, which remain stable beyond their training horizon and adapt its computation to each input;
(3)~\paper, which outperforms all feedforward and optimization-based baselines in camera and geometry accuracy, with margins that grow on hard view graphs and long sequences; and
(4)~evidence that the looped model exhibits an optimizer-like behavior, enabling a single model for global, incremental, hierarchical, and multi-session SfM paradigms without being explicitly trained for all of them.
(5) We release model weights and code.\looseness=-1

\section{Related Work}
\label{sec:related_work}

We review multi-view reconstruction, transformer depth and test-time computation, and learned iterative solvers.

\paragraph{Multi-view reconstruction.}
Optimization-based SfM systems are incremental, growing and re-optimizing a partial model~\cite{snavely2006photo,schonberger2015single,schonberger2016sfm,liu2024hybrid}, global, estimating all camera poses jointly from the view graph~\cite{sweeney2015theia,moulon2016openmvg,pan2024glomap}, or hierarchical, reconstructing subsets of the collection independently and merging them~\cite{toldo2015hierarchical,heinly2015reconstructing}, followed by separate multi-view stereo~\cite{schoenberger2016mvs} for dense geometry.
Scalable view-graph construction~\cite{schoenberger2015paige}, motion averaging, global positioning, and image registration make them scalable, BA~\cite{triggs2000bundle} makes them accurate, and learned matching~\cite{sarlin2020superglue,lindenberger2026flexglue}, multi-view feature refinement~\cite{dusmanu2020multiview}, and calibration~\cite{tiradogarin2025anycalib} have further improved their robustness.
However, they contain many interdependent stages, and their non-convex objectives can converge to poor local minima when the available tracks insufficiently constrain the scene~\cite{pan2026gluemap}.
Feedforward reconstruction replaces this pipeline with a single network.
Starting from DUSt3R~\cite{wang2024dust3r}, these models evolved from two-view point maps~\cite{leroy2024mast3r} to multi-view prediction~\cite{yang2025fast3r,wang2025vggt,wang2025pi3,wang2026pi4,lin2025da3,keetha2026mapanything,wang2025amb3r,wang2026vggtomega,hu2026uni3d} and to streaming and long-sequence variants~\cite{wang2025continuous,jin2026zipmap,zhang2026loger,chen2026lingbotmap,chen2026lingbotmapv2,cheng2026horizonstream}.
They are simple and fast, but fall short at strict pose thresholds, and their pose accuracy drops sharply as the view-graph radius grows~\cite{pan2026gluemap}.
Hybrid systems combine learned predictions with explicit geometric optimization~\cite{wang2024vggsfm,duisterhof2025mast3rsfm,pataki2025mpsfm,pan2026gluemap} at the cost of additional system complexity, and dedicated video-based reconstruction and SLAM systems exploit the temporal order of the input~\cite{pataki2026vidmap,wang2026amb3rslam}.
In contrast, \paper retains the simplicity and end-to-end differentiability of feedforward models while learning an optimizer-like behavior.\looseness=-1

\paragraph{Depth and test-time compute.}
Theoretical work shows that fixed-depth transformers can express only limited sequential computation~\cite{hahn2020limitations,merrill2023parallelism}, while graph connectivity can be solved with a depth growing logarithmically with graph size~\cite{sanford2024transformers}.
Our controlled study shows that trained models do not find such solutions in practice: the depth they need grows linearly with the view-graph radius.
Stacking more layers adds parameters and fixes the depth at training time, and generating intermediate tokens, as language models do~\cite{wei2022chainofthought,wang2023selfconsistency,snell2024scaling}, has no direct counterpart in multi-view reconstruction.
Weight sharing instead increases the effective depth without adding parameters: Universal Transformers and ALBERT share parameters across depth~\cite{dehghani2019universal,lan2020albert}, recurrent and looped networks learn iterative algorithms that extrapolate to harder problems~\cite{schwarzschild2021can,bansal2022endtoend,yang2024looped}, and recurrent-depth language models and COCONUT reason in latent space~\cite{geiping2025recurrentdepth,hao2024coconut}.
Adaptive computation methods learn when to halt~\cite{graves2016act,banino2021pondernet,elbayad2020depthadaptivetransformer}; our stopping rule instead reads the change of the latent state and requires no additional training.

\paragraph{Learned iterative refinement and solvers.}
Learned iterative refinement has been widely applied to optical flow, stereo, multi-view depth, BA, and visual SLAM~\cite{teed2020raft,lipson2021raftstereo,wang2022itermvs,tang2019banet,teed2021droid,teed2023dpvo,zhang2026bat}, and more generally, learned optimizers and unrolled solvers learn the update rule of an iterative algorithm~\cite{gregor2010lista,andrychowicz2016learning,li2016learningoptimize,putzky2017rim}.
Deep equilibrium models directly solve for a fixed point of a shared layer~\cite{bai2019deq}, and path-independent equilibrium models converge to the same solution from any initialization, which lets them exploit additional test-time computation~\cite{anil2022pathindependent}.
D{\'e}j{\`a} View~\cite{burzio2026dejaview} applies looped transformers~\cite{yang2024looped,geiping2025recurrentdepth} to multi-view reconstruction and improves with more iterations within its trained range, but it adds a time embedding and replays only its latent state without re-injecting the image features, and its accuracy degrades sharply beyond that range.
Concurrent with our work, Solv3R~\cite{kwak2026solv3r} fine-tunes D{\'e}j{\`a} View to preserve accurate reconstructions under continued iteration and to correct perturbed states, but it does not convert additional computation into substantial accuracy gains.
In contrast, our recipe applies to any pretrained feedforward model and uses looping to increase its effective depth; since the resulting update is largely independent of how the current state was produced, the same model also serves the incremental, hierarchical, and multi-session paradigms without being trained for them, and it outperforms Solv3R, which is trained for these settings, by a large margin.

\begin{figure*}[!ht]
    \centering
    \includegraphics[width=\textwidth]{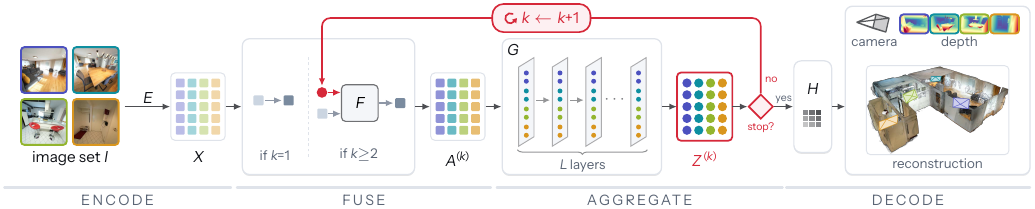}
    \caption{
        \textbf{Architecture.} Looped latent optimizer with input re-injection.
        After encoding the inputs, each iteration runs the complete shared multi-view aggregator, fusing the recurrent latent state with the fixed input tokens.
        During training, all iterations but the last run without gradients and only the last one is supervised; inference passes the recurrent state directly.
    }
    \label{fig:latent_optimizer_pipeline}
\end{figure*}

\section{Method}
\label{sec:method}

We review feedforward reconstruction models (\cref{sec:backbone}) and then our recipe for looping them (\crefrange{sec:recipe}{sec:adaptive_stopping}).

\subsection{Feedforward Reconstruction Backbone}
\label{sec:backbone}

Modern transformer-based feedforward reconstruction models infer scene geometry directly from a collection of images \cite{wang2024dust3r,yang2025fast3r,wang2025vggt,wang2026vggtomega}.
Although their geometric representations and output parameterizations differ, they commonly comprise three components: an image/token encoder $E$, an $L$-layer multi-view transformer aggregator $G$, and task-specific prediction heads $H$.
Their forward pass is
\begin{equation}
    X \coloneqq E(I), \quad Z \coloneqq G(X), \quad Y \coloneqq H(Z).
    \label{eq:feedforward_model}
\end{equation}
The encoder maps every image in $I$ to a set of visual tokens with optional positional encodings or register tokens, producing the encoded representation $X$.
The aggregator exchanges information within and across views, yielding a globally contextualized representation $Z$.
Finally, the heads decode the geometry, such as cameras, depth, point maps.
For compactness, $H$ includes access to any intermediate aggregator activations used by the original heads.

A conventional feedforward model executes this pipeline once.
Its $L$ aggregator layers provide a fixed transformer compute budget for every image collection, and neither the decoded geometry nor the final latent representation is returned to the aggregator for further refinement.
This budget does not scale with problem difficulty: a single pass poses a view-graph radius of only about one hop per global-attention layer, and on real scenes the number of iterations needed grows linearly with radius (\cref{sec:analysis}).
Our method preserves the encoder, aggregator, and heads but turns this single-pass computation into a variable-depth loop.

\subsection{Architecture-Agnostic Recipe}
\label{sec:recipe}

Our model follows the input-injected looped-transformer update $S_{k+1}\coloneqq M(S_k+P)$ \cite{bansal2022endtoend,yang2024looped}: the recurrent state $S_k$ changes across iterations, while the problem embedding $P$ remains fixed.
We map this structure to the feedforward model in \cref{eq:feedforward_model}: its encoded image representation $X$ becomes the fixed problem input, and its final multi-view representation $Z$ becomes the recurrent latent state.

Given a pretrained feedforward reconstruction model, our goal is to post-train it into a looped latent optimizer.
More specifically, the model should be anytime, \ie, decodable after any iteration, and it should remain stable when run beyond its training horizon.
We use the following general post-training recipe:
(1)~\textbf{Preserve the stationary input.}
Encode the images once and retain $X$ for the complete trajectory.
(2)~\textbf{Fuse and replay.}
Run the original aggregator directly on $X$ in the first pass; in every later pass, combine the previous latent state with $X$ and feed the result through the same shared multi-view aggregator.
The fusion is initialized to ignore the latent state.
(3)~\textbf{Post-train at random depths.}
Sample a random number of iterations, run all but the last one without gradients, and supervise only the last iteration.\looseness=-1

\subsection{Recurrent Latent Update}
\label{sec:recurrent_update}

Let $A^{(k)}$ and $Z^{(k)} \coloneqq G(A^{(k)})$ be the aggregator input and output at iteration $k$.
The recurrence applies
\begin{equation}
    A^{(k)}
    \coloneqq
    \begin{cases}
        X, & k=1, \\
        F\!\left(X,Z^{(k-1)}\right), & k\geq2,
    \end{cases}
    \label{eq:full_replay}
\end{equation}
where the aggregator $G$ and the fusion module $F$ are shared across all iterations.
The default fusion module applies a token-wise linear projection, initialized with $W_X = I_d$, $W_Z = 0$, and $b = 0$ to ignore the latent:
\begin{equation}
    A^{(k)} \coloneqq W_X X + W_Z Z^{(k-1)} + b,
    \label{eq:fusion_initialization}
\end{equation}
where $d$ is the token dimension.
The first iteration has exactly the form of the feedforward model, and before post-training, every iteration reproduces it.
During learning, $W_Z$ introduces recurrent corrections while $X$ remains a direct observation anchor which empirically prevents collapse in latent trajectory. See supp. mat. for more options.\looseness=-1

\subsection{Random-Depth Detached Post-Training}
\label{sec:random_depth}

Backpropagating through a long recurrent trajectory would retain every iteration's activation graph, and largely increase training time and GPU memory usage.
We instead sample the number of iterations for every training sample, $k \sim \mathcal{U}\{1,\ldots,K_{\mathrm{train}}\}$,
detach the gradient of the first $k-1$ iterations, $\overline{Z}^{(k-1)} \coloneqq \operatorname{stopgrad}(Z^{(k-1)})$,
and keep only the last iteration differentiable, similar to incremental progress training~\cite{bansal2022endtoend} and the truncated backpropagation of recurrent-depth models~\cite{geiping2025recurrentdepth}.\looseness=-1
The final endpoint is decoded by the prediction heads, $Y^{(k)}\coloneqq H(Z^{(k)})$, and trained with a geometric reconstruction loss $\mathcal{L}_k \coloneqq \mathcal{L}_{\mathrm{rec}}(Y^{(k)}, Y^{*})$, where $Y^{*}$ is the ground truth (GT) and $\mathcal{L}_{\mathrm{rec}}$ is a reconstruction loss on the predicted cameras and geometry (see the supplementary material for its concrete terms).
With such a training scheme (RDD), gradients traverse exactly one recurrent update, and activation memory equals that of a single forward pass, independent of the sampled depth, preventing excessive GPU memory increase.\looseness=-1

\begin{table*}[!ht]
\centering
\caption{\textbf{TDX and long context benchmark.}
Pose AUC at $1^\circ$ / $5^\circ$ / $30^\circ$, ATE ($\times100$), ray error in $^\circ$, and inlier ratios (@1.03, \%) of depth and point maps (Pt Inl).
Best and second best per column: \colorbox{tabfirst}{first}, \colorbox{tabsecond}{second}; --: not predicted or not completed on all samples of a band.
Rows are grouped into optimization-based SfM pipelines, learned baselines, and \paper; grey rows---VGGT-$\Omega$ (orig.\ release, potential train/test overlap~\cite{wang2026vggtomega}) and fixed-$K$ / +\,BA \paper variants---are unranked.
For LingBot-Map 2, we use the official public checkpoint; weights with context reconsolidation (GCR) are not yet released.
Band, full-collection, and per-dataset tables are in the appendix.}
\label{tab:main}\label{tab:long_context}
\setlength{\tabcolsep}{3.2pt}
\renewcommand{\arraystretch}{0.87}
\resizebox{\textwidth}{!}{%
\begin{tabular}{@{}lccc|cc|cc||cccc|cccc|cccc@{}}
\toprule
& \multicolumn{7}{c||}{\textbf{TDX} (2--128 views)} & \multicolumn{12}{c}{\textbf{Long context}} \\
& \multicolumn{3}{c|}{Pose AUC $\uparrow$} & & & \multicolumn{2}{c||}{Inliers $\uparrow$} & \multicolumn{4}{c|}{2--512 frames} & \multicolumn{4}{c|}{513--1,024 frames} & \multicolumn{4}{c}{1,025--2,048 frames} \\
\textbf{Method} & @1 & @5 & @30 & ATE $\downarrow$ & Ray $\downarrow$ & Depth & Pt & @1 $\uparrow$ & @5 $\uparrow$ & @30 $\uparrow$ & Pt Inl $\uparrow$ & @1 $\uparrow$ & @5 $\uparrow$ & @30 $\uparrow$ & Pt Inl $\uparrow$ & @1 $\uparrow$ & @5 $\uparrow$ & @30 $\uparrow$ & Pt Inl $\uparrow$ \\
\midrule
COLMAP~\cite{schonberger2016sfm} & 31.3 & 56.3 & 70.8 & 14.40 & 21.19 & -- & -- & 35.3 & 60.6 & 73.6 & -- & 33.3 & 59.7 & 73.1 & -- & 33.4 & 58.9 & 72.3 & -- \\
COLMAP (full res.)~\cite{schonberger2016sfm} & 34.5 & 58.2 & 71.7 & 15.67 & 24.42 & -- & -- & \cellcolor{tabsecond}39.9 & \cellcolor{tabsecond}64.0 & 75.8 & -- & \cellcolor{tabsecond}35.2 & \cellcolor{tabsecond}60.3 & 72.7 & -- & \cellcolor{tabsecond}35.0 & \cellcolor{tabsecond}60.6 & \cellcolor{tabsecond}73.9 & -- \\
GLOMAP~\cite{pan2024glomap} & 35.3 & 65.0 & 82.4 & 8.72 & 9.46 & -- & -- & 32.7 & 60.4 & 78.5 & -- & 25.1 & 51.0 & 71.3 & -- & 24.1 & 48.8 & 70.1 & -- \\
GLOMAP (full res.)~\cite{pan2024glomap} & \cellcolor{tabsecond}38.3 & \cellcolor{tabsecond}66.4 & 82.9 & 8.77 & 9.51 & -- & -- & 37.9 & 62.6 & 78.5 & -- & 28.8 & 53.4 & 72.7 & -- & 28.6 & 51.7 & 71.4 & -- \\
GLUEMAP~\cite{pan2026gluemap} & 26.5 & 59.1 & 82.5 & 8.02 & 2.97 & -- & -- & 23.5 & 59.0 & 81.2 & -- & 22.1 & 51.2 & 72.4 & -- & 24.4 & 52.6 & 69.5 & -- \\
\midrule
HorizonStream~\cite{cheng2026horizonstream} & 7.1 & 25.6 & 58.5 & 18.05 & 2.64 & 30.8 & 17.5 & 1.2 & 10.1 & 35.8 & 5.4 & 0.5 & 7.2 & 32.2 & 5.7 & 0.2 & 4.8 & 28.9 & 2.0 \\
MapAnything~\cite{keetha2026mapanything} & 9.3 & 33.9 & 72.0 & 8.49 & 2.44 & 31.2 & 19.5 & 3.3 & 24.8 & 62.0 & 16.8 & -- & -- & -- & -- & -- & -- & -- & -- \\
LingBot-Map~\cite{chen2026lingbotmap} & 9.9 & 35.5 & 72.6 & 8.90 & 2.01 & 30.1 & 20.0 & 3.5 & 25.1 & 62.0 & 14.7 & 2.5 & 22.2 & 56.2 & 17.4 & 1.9 & 20.0 & 53.1 & 15.7 \\
LingBot-Map 2~\cite{chen2026lingbotmapv2} & 12.9 & 42.9 & 78.1 & 6.69 & 1.82 & 35.7 & 26.0 & 5.3 & 32.8 & 68.5 & 21.6 & 3.8 & 28.9 & 61.7 & 23.8 & 3.2 & 26.8 & 59.4 & 22.5 \\
MUSt3R~\cite{cabon2025must3r} & 10.1 & 38.2 & 74.8 & 7.96 & 2.27 & 33.6 & 27.3 & 4.1 & 30.3 & 66.2 & 26.0 & 4.0 & 27.5 & 56.2 & 31.8 & -- & -- & -- & -- \\
VGGT~\cite{wang2025vggt} & 14.6 & 40.4 & 72.5 & 11.28 & 2.71 & 34.7 & 27.8 & 6.2 & 24.0 & 52.2 & 25.0 & 3.2 & 17.3 & 37.7 & 21.6 & -- & -- & -- & -- \\
Uni3D~\cite{hu2026uni3d} & 9.3 & 41.0 & 77.7 & 7.01 & 1.70 & 43.3 & 35.2 & 2.7 & 23.9 & 55.0 & 30.7 & 2.1 & 20.5 & 44.7 & 27.2 & 1.6 & 17.2 & 39.6 & 22.9 \\
AMB3R~\cite{wang2025amb3r} & 13.1 & 41.1 & 74.8 & 9.46 & 2.37 & 42.2 & 31.0 & -- & -- & -- & -- & -- & -- & -- & -- & -- & -- & -- & -- \\
VGGT-$\mu$~\cite{dillen2026vggtmu} & 13.1 & 43.4 & 74.2 & 10.76 & 2.42 & -- & -- & 6.1 & 31.1 & 58.7 & -- & 5.3 & 27.2 & 48.6 & -- & 5.2 & 25.8 & 45.3 & -- \\
Flow3r~\cite{cong2026flow3r} & 14.1 & 46.7 & 79.7 & 6.64 & 1.89 & 40.8 & 33.5 & 6.5 & 32.2 & 65.1 & 32.5 & 4.6 & 27.4 & 54.9 & 27.7 & -- & -- & -- & -- \\
$\pi^3$~\cite{wang2025pi3} & 16.3 & 48.8 & 80.0 & 6.66 & 1.93 & 43.8 & 37.3 & 8.3 & 35.5 & 67.5 & 36.3 & 6.4 & 30.0 & 56.7 & 34.6 & -- & -- & -- & -- \\
$\pi^3$X~\cite{wang2025pi3} & 17.8 & 51.2 & 80.8 & 6.79 & 1.93 & 45.1 & 38.5 & -- & -- & -- & -- & -- & -- & -- & -- & -- & -- & -- & -- \\
$\pi^4$~\cite{wang2026pi4} & 20.2 & 58.9 & \cellcolor{tabsecond}87.4 & \cellcolor{tabsecond}3.60 & \cellcolor{tabsecond}1.31 & \cellcolor{tabsecond}47.6 & \cellcolor{tabsecond}42.1 & 13.6 & 55.3 & \cellcolor{tabsecond}83.3 & \cellcolor{tabsecond}44.5 & 12.4 & 48.5 & \cellcolor{tabsecond}74.5 & \cellcolor{tabsecond}43.0 & 12.0 & 47.3 & 72.3 & 41.7 \\
D{\'e}j{\`a} View~\cite{burzio2026dejaview} & 19.1 & 53.6 & 81.8 & 6.81 & 2.17 & 45.5 & 38.2 & 11.0 & 46.2 & 77.2 & 37.6 & 9.8 & 40.2 & 66.9 & 41.3 & 8.8 & 37.0 & 63.0 & 39.9 \\
DA3~\cite{lin2025da3} & 20.1 & 53.9 & 81.4 & 6.69 & 3.22 & 40.5 & 34.1 & 10.9 & 38.0 & 65.4 & 32.7 & -- & -- & -- & -- & -- & -- & -- & -- \\
DA3-Nested~\cite{lin2025da3} & 20.2 & 54.2 & 81.5 & 6.64 & 3.10 & 39.7 & 33.4 & 10.9 & 37.4 & 63.6 & 31.6 & -- & -- & -- & -- & -- & -- & -- & -- \\
ARROW~\cite{fradlin2026arrow} & 20.6 & 57.6 & 83.5 & 6.55 & 2.78 & -- & -- & 9.4 & 39.8 & 69.8 & -- & -- & -- & -- & -- & -- & -- & -- & -- \\
Solv3R~\cite{kwak2026solv3r} & 20.3 & 56.2 & 83.2 & 6.21 & 1.79 & 46.1 & 39.1 & 12.9 & 51.1 & 79.3 & 39.2 & 11.6 & 43.7 & 68.9 & 42.8 & 11.1 & 41.8 & 66.7 & \cellcolor{tabsecond}42.9 \\
\textcolor{gray}{VGGT-$\Omega$ (orig.\ release)~\cite{wang2026vggtomega}} & \textcolor{gray}{16.1} & \textcolor{gray}{50.8} & \textcolor{gray}{82.5} & \textcolor{gray}{5.70} & \textcolor{gray}{1.98} & \textcolor{gray}{49.1} & \textcolor{gray}{38.9} & \textcolor{gray}{8.1} & \textcolor{gray}{39.0} & \textcolor{gray}{72.9} & \textcolor{gray}{39.4} & \textcolor{gray}{4.1} & \textcolor{gray}{27.4} & \textcolor{gray}{58.4} & \textcolor{gray}{27.8} & \textcolor{gray}{--} & \textcolor{gray}{--} & \textcolor{gray}{--} & \textcolor{gray}{--} \\
VGGT-$\Omega$~\cite{wang2026vggtomega} & 22.8 & 57.3 & 84.0 & 5.49 & 1.70 & 43.9 & 37.5 & 11.8 & 44.2 & 74.4 & 37.8 & 6.6 & 30.7 & 59.7 & 27.8 & 5.3 & 25.9 & 54.4 & 29.0 \\
VGGT-$\Omega$ + BA & 28.7 & 61.1 & 83.8 & 5.43 & 2.45 & -- & -- & 20.5 & 52.8 & 76.7 & -- & 11.6 & 38.5 & 62.5 & -- & 10.5 & 34.7 & 57.9 & -- \\
\midrule
\textcolor{gray}{\textbf{\paper} ($K{=}1$)} & \textcolor{gray}{31.3} & \textcolor{gray}{69.0} & \textcolor{gray}{91.0} & \textcolor{gray}{2.76} & \textcolor{gray}{0.64} & \textcolor{gray}{61.5} & \textcolor{gray}{58.0} & \textcolor{gray}{26.5} & \textcolor{gray}{65.9} & \textcolor{gray}{87.9} & \textcolor{gray}{56.8} & \textcolor{gray}{23.3} & \textcolor{gray}{57.4} & \textcolor{gray}{80.7} & \textcolor{gray}{56.9} & \textcolor{gray}{22.4} & \textcolor{gray}{55.8} & \textcolor{gray}{78.2} & \textcolor{gray}{56.5} \\
\textcolor{gray}{\textbf{\paper} ($K{=}4$)} & \textcolor{gray}{42.6} & \textcolor{gray}{77.8} & \textcolor{gray}{94.2} & \textcolor{gray}{1.85} & \textcolor{gray}{0.51} & \textcolor{gray}{66.3} & \textcolor{gray}{64.3} & \textcolor{gray}{46.2} & \textcolor{gray}{80.8} & \textcolor{gray}{93.9} & \textcolor{gray}{67.0} & \textcolor{gray}{41.0} & \textcolor{gray}{75.3} & \textcolor{gray}{89.9} & \textcolor{gray}{73.8} & \textcolor{gray}{41.5} & \textcolor{gray}{75.3} & \textcolor{gray}{89.0} & \textcolor{gray}{77.2} \\
\textcolor{gray}{\textbf{\paper} ($K{=}32$)} & \textcolor{gray}{42.9} & \textcolor{gray}{78.0} & \textcolor{gray}{94.4} & \textcolor{gray}{1.78} & \textcolor{gray}{0.54} & \textcolor{gray}{66.7} & \textcolor{gray}{64.4} & \textcolor{gray}{47.3} & \textcolor{gray}{82.1} & \textcolor{gray}{94.7} & \textcolor{gray}{68.0} & \textcolor{gray}{42.1} & \textcolor{gray}{77.1} & \textcolor{gray}{91.3} & \textcolor{gray}{75.7} & \textcolor{gray}{42.5} & \textcolor{gray}{78.1} & \textcolor{gray}{91.8} & \textcolor{gray}{81.0} \\
\textbf{\paper} (adaptive) & \cellcolor{tabfirst}43.1 & \cellcolor{tabfirst}78.3 & \cellcolor{tabfirst}94.5 & \cellcolor{tabfirst}1.76 & \cellcolor{tabfirst}0.50 & \cellcolor{tabfirst}66.8 & \cellcolor{tabfirst}64.9 & \cellcolor{tabfirst}47.5 & \cellcolor{tabfirst}82.2 & \cellcolor{tabfirst}94.8 & \cellcolor{tabfirst}67.9 & \cellcolor{tabfirst}42.4 & \cellcolor{tabfirst}77.3 & \cellcolor{tabfirst}91.3 & \cellcolor{tabfirst}76.1 & \cellcolor{tabfirst}43.1 & \cellcolor{tabfirst}78.3 & \cellcolor{tabfirst}91.9 & \cellcolor{tabfirst}81.1 \\
\textcolor{gray}{\textbf{\paper} + BA} & \textcolor{gray}{41.3} & \textcolor{gray}{75.1} & \textcolor{gray}{92.4} & \textcolor{gray}{1.88} & \textcolor{gray}{0.50} & \textcolor{gray}{--} & \textcolor{gray}{--} & \textcolor{gray}{47.6} & \textcolor{gray}{81.2} & \textcolor{gray}{94.4} & \textcolor{gray}{--} & \textcolor{gray}{44.8} & \textcolor{gray}{77.9} & \textcolor{gray}{91.3} & \textcolor{gray}{--} & \textcolor{gray}{46.4} & \textcolor{gray}{79.5} & \textcolor{gray}{92.1} & \textcolor{gray}{--} \\
\bottomrule
\end{tabular}%
}
\end{table*}

\subsection{Adaptive Stopping}
\label{sec:adaptive_stopping}

Different image sets require different numbers of iterations, so we determine this number dynamically.
Here, we quantify the convergence of the trajectory by the change in the latent state.
Let $z^{(k)}_{v}$ denote the camera token of view $v$ in $Z^{(k)}$, let $\mathcal{J}$ be the set of image tokens of all $V$ views (register tokens are excluded), and let $\varepsilon(u, v)\coloneqq\sqrt{\lVert u - v\rVert_2^2/d}$ be the root mean square over the $d$ channels of a token.
The latent change at iteration $k\geq2$ is the mean per-token change of the camera tokens plus that of the image tokens:
\begin{equation}
    \begin{aligned}
        \delta_k
        \coloneqq {}& \frac{1}{V}\sum_{v=1}^{V}
          \varepsilon\!\left(z^{(k)}_{v},z^{(k-1)}_{v}\right) \\
        &+ \frac{1}{|\mathcal{J}|}\sum_{j\in\mathcal{J}}
          \varepsilon\!\left(z^{(k)}_{j},z^{(k-1)}_{j}\right).
    \end{aligned}
    \label{eq:latent_change}
\end{equation}
After each iteration, the model decides whether to stop:
\begin{equation}
    d_k \coloneqq
    \begin{cases}
        \mathrm{stop},
            & k{=}K_{\max}\text{ or }(k{\geq}2\text{ and }\delta_k{<}\gamma), \\
        \mathrm{continue}, & \text{otherwise}.
    \end{cases}
    \label{eq:adaptive_stopping}
\end{equation}
The selected endpoint $K_{\mathrm{stop}}$ is the iteration at which this rule first returns \emph{stop}.
Here, $\gamma$ is the stopping threshold and $K_{\max}$ the maximum number of iterations.
The first possible stopping point is $k=2$, and $K_{\max}$ is used when the change does not fall below the threshold earlier.
The criterion reads only consecutive latent states, which every iteration computes anyway: neither the camera nor the dense head needs to run before the selected endpoint, and the rule requires neither GT nor an additional supervised signal.

\section{Experiments}
\label{sec:experiments}

We first compare the final model with state-of-the-art feedforward and optimization-based baselines on our TDX benchmark, on long-context reconstruction, on SLAM, and as an input to novel view synthesis (\cref{sec:main_results}), and then ablate the key design decisions of our recipe (\cref{sec:ablation}).
Finally, we apply the recipe to two other backbones (\cref{sec:other_models}) and apply the same model, without retraining, to the incremental, hierarchical, and multi-session reconstruction paradigms (\cref{sec:paradigms}).
Training and test data of \paper are strictly non-overlapping in all experiments.\looseness=-1

\paragraph{Metrics.}
Camera accuracy is the AUC of the pairwise pose error at $1^\circ$/$5^\circ$/$30^\circ$, where the error of a view pair is the maximum of its rotation and oriented translation-direction errors (pairs whose ground-truth baseline is below $d_{\mathrm{scene}}\tan(0.5^\circ)$ are scored on rotation alone so stationary or near-pure-rotation pairs do not have ill-conditioned translation directions; see supp.\ material), and failed pairs score zero.
We further report the normalized absolute trajectory error (ATE), the absolute relative error ($\times 100$) on all datasets, and inlier ratio (predictions within 3\% of the GT) of the predicted depth and point maps, evaluated on the TDX datasets with dense GT.
The ray error is the angle between the predicted and GT camera-frame ray directions, averaged over pixels and views.

\begin{table*}[t]
\centering
\caption{\textbf{SLAM} under the AMB3R-SLAM~\cite{wang2026amb3rslam} protocol (all frames, linear interp.; keyframes-only in \cref{tab:supp_slam_keyframes}; --: OOM). Mean rank averages the 12 ranked complete methods; grey variants (VidMap every-frame, \paper $K{=}1$/$4$/+\,BA) are unranked (swap-in ranks in parentheses). Groups: opt./hybrid, feedforward, \paper; LingBot-Map 2: public ckpt.; colors as in \cref{tab:main}.}
\label{tab:slam}
\setlength{\tabcolsep}{2.5pt}
\renewcommand{\arraystretch}{0.79}
\resizebox{\textwidth}{!}{%
\begin{tabular}{@{}l|*{3}{>{\centering\arraybackslash}p{66pt}}|*{2}{>{\centering\arraybackslash}p{66pt}}|*{2}{>{\centering\arraybackslash}p{66pt}}|*{2}{>{\centering\arraybackslash}p{66pt}}||>{\centering\arraybackslash}p{48pt}}
\toprule
& \multicolumn{3}{c|}{ATE [m] $\downarrow$} & \multicolumn{2}{c|}{ATE [cm] $\downarrow$} & \multicolumn{2}{c|}{W-AUC@10\,m $\uparrow$} & \multicolumn{2}{c||}{AUC@5\,cm $\uparrow$} & \textbf{Mean} \\
\textbf{Method} & KITTI & Oxford Spires & VBR & TUM RGB-D & Bonn & LaMAR & CroCoDL & ETH3D-SLAM & EuRoC & \textbf{Rank}\makebox[0pt][l]{\,$\downarrow$} \\
\midrule
VGGT-$\mu$~\cite{dillen2026vggtmu} & 127.59 & 11.22 & 28.82 & 12.70 & 5.71 & 43.3 & 36.2 & 13.6 & 2.8 & 10.78 \\
MetricTrail~\cite{gao2026metrictrail} & 14.27 & 2.25 & 33.70 & 8.75 & 9.81 & 89.2 & 81.4 & 24.4 & 0.6 & 8.22 \\
Map2SLAM~\cite{gao2026map2slam} & \cellcolor{tabsecond}7.47 & 2.54 & 4.55 & 3.82 & 3.87 & 64.9 & 67.5 & 22.0 & 6.9 & 6.22 \\
AMB3R-SLAM~\cite{wang2026amb3rslam} (VGGT-$\Omega$) & 19.24 & 1.97 & 9.22 & 4.16 & 2.08 & 88.9 & 88.3 & 31.7 & 14.7 & 5.67 \\
AMB3R-SLAM~\cite{wang2026amb3rslam} (DA3) & 13.44 & 2.43 & 7.26 & \cellcolor{tabsecond}2.29 & \cellcolor{tabfirst}1.28 & 88.2 & 90.8 & 43.9 & 20.4 & 3.89 \\
VidMap~\cite{pataki2026vidmap} (keyframes) & 29.59 & \cellcolor{tabfirst}0.11 & \cellcolor{tabfirst}1.25 & 3.63 & 5.76 & \cellcolor{tabfirst}92.9 & \cellcolor{tabsecond}93.5 & 35.9 & \cellcolor{tabfirst}42.7 & 3.89 \\
\textcolor{gray}{VidMap~\cite{pataki2026vidmap} (every-frame)} & \textcolor{gray}{21.69} & \textcolor{gray}{2.37} & \textcolor{gray}{5.67} & \textcolor{gray}{2.36} & \textcolor{gray}{3.15} & \textcolor{gray}{92.7} & \textcolor{gray}{95.6} & \textcolor{gray}{75.5} & \textcolor{gray}{42.3} & \textcolor{gray}{(3.44)} \\
Xtream~\cite{lozano2026xtream} & 9.98 & 1.23 & 5.39 & 2.41 & 1.47 & 90.3 & 84.5 & 48.0 & 14.0 & \cellcolor{tabsecond}3.78 \\
\midrule
HorizonStream~\cite{cheng2026horizonstream} & 17.78 & 15.33 & 25.33 & 3.76 & 6.20 & 65.9 & 64.4 & 5.7 & 0.3 & 9.33 \\
LingBot-Map~\cite{chen2026lingbotmap} & 28.49 & 8.28 & 28.66 & 4.41 & 4.59 & 30.5 & 35.4 & 18.9 & 3.5 & 10.00 \\
LingBot-Map 2~\cite{chen2026lingbotmapv2} & 18.77 & 3.58 & 16.54 & 3.69 & 3.75 & 55.3 & 65.3 & 21.4 & 5.9 & 7.67 \\
$\pi^4$~\cite{wang2026pi4} & 153.42 & 3.27 & 27.10 & 4.03 & 4.20 & 63.8 & 86.3 & \cellcolor{tabsecond}51.0 & 24.6 & 7.00 \\
Solv3R~\cite{kwak2026solv3r} & 113.70 & -- & -- & 2.49 & 1.46 & -- & 65.4 & -- & -- & -- \\
\midrule
\textcolor{gray}{\textbf{\paper} ($K{=}1$)} & \textcolor{gray}{42.31} & \textcolor{gray}{3.04} & \textcolor{gray}{12.20} & \textcolor{gray}{1.90} & \textcolor{gray}{1.61} & \textcolor{gray}{50.6} & \textcolor{gray}{81.7} & \textcolor{gray}{52.8} & \textcolor{gray}{33.9} & \textcolor{gray}{(5.11)} \\
\textcolor{gray}{\textbf{\paper} ($K{=}4$)} & \textcolor{gray}{4.67} & \textcolor{gray}{0.33} & \textcolor{gray}{2.74} & \textcolor{gray}{1.43} & \textcolor{gray}{1.27} & \textcolor{gray}{88.4} & \textcolor{gray}{95.9} & \textcolor{gray}{59.7} & \textcolor{gray}{41.1} & \textcolor{gray}{(1.78)} \\
\textbf{\paper} (adaptive) & \cellcolor{tabfirst}3.85 & \cellcolor{tabsecond}0.24 & \cellcolor{tabsecond}2.83 & \cellcolor{tabfirst}1.47 & \cellcolor{tabsecond}1.31 & \cellcolor{tabsecond}90.5 & \cellcolor{tabfirst}96.1 & \cellcolor{tabfirst}59.5 & \cellcolor{tabsecond}40.6 & \cellcolor{tabfirst}1.56 \\
\textcolor{gray}{\textbf{\paper} + BA} & \textcolor{gray}{4.41} & \textcolor{gray}{0.15} & \textcolor{gray}{2.83} & \textcolor{gray}{2.22} & \textcolor{gray}{1.76} & \textcolor{gray}{92.8} & \textcolor{gray}{96.7} & \textcolor{gray}{56.3} & \textcolor{gray}{24.9} & \textcolor{gray}{(1.67)} \\
\bottomrule
\end{tabular}%
}
\end{table*}

\begin{table}[t]
\centering
\caption{\textbf{Novel view synthesis} with 3DGS-MCMC~\cite{kheradmand2024mcmc} on Mip-NeRF~360~\cite{barron2022mipnerf360} (9 scenes), initialized with each method's cameras.
Init.: 100k random points or the methods' geometry matched to COLMAP's point count.
Cam.\ opt.: whether 3DGS refines train poses and aligns test poses.
Colors as in \cref{tab:main}.}
\label{tab:nvs}
\setlength{\tabcolsep}{3.5pt}
\renewcommand{\arraystretch}{0.86}
\resizebox{\columnwidth}{!}{%
\begin{tabular}{@{}llcccccc@{}}
\toprule
& & \multicolumn{3}{c}{Cam.\ opt.\ on} & \multicolumn{3}{c}{Cam.\ opt.\ off} \\
\cmidrule(lr){3-5} \cmidrule(l){6-8}
Init. & Method & PSNR$\uparrow$ & SSIM$\uparrow$ & LPIPS$\downarrow$ & PSNR$\uparrow$ & SSIM$\uparrow$ & LPIPS$\downarrow$ \\
\midrule
\multirow{3}{*}{Random} & VGGT-$\Omega$~\cite{wang2026vggtomega} & 25.99 & 0.752 & 0.242 & 23.26 & 0.613 & 0.314 \\
 & COLMAP~\cite{schonberger2016sfm} & \cellcolor{tabfirst}28.14 & \cellcolor{tabfirst}0.845 & \cellcolor{tabfirst}0.174 & \cellcolor{tabfirst}27.84 & \cellcolor{tabfirst}0.834 & \cellcolor{tabfirst}0.180 \\
 & \textbf{\paper} & \cellcolor{tabsecond}28.07 & \cellcolor{tabfirst}0.845 & \cellcolor{tabsecond}0.177 & \cellcolor{tabsecond}26.36 & \cellcolor{tabsecond}0.776 & \cellcolor{tabsecond}0.212 \\
\midrule
\multirow{3}{*}{Geometry} & VGGT-$\Omega$~\cite{wang2026vggtomega} & 26.36 & 0.765 & 0.229 & 23.52 & 0.619 & 0.303 \\
 & COLMAP~\cite{schonberger2016sfm} & \cellcolor{tabfirst}28.68 & \cellcolor{tabsecond}0.857 & \cellcolor{tabfirst}0.163 & \cellcolor{tabfirst}28.36 & \cellcolor{tabfirst}0.845 & \cellcolor{tabfirst}0.169 \\
 & \textbf{\paper} & \cellcolor{tabsecond}28.40 & \cellcolor{tabfirst}0.858 & \cellcolor{tabsecond}0.164 & \cellcolor{tabsecond}26.64 & \cellcolor{tabsecond}0.787 & \cellcolor{tabsecond}0.200 \\
\bottomrule
\end{tabular}%
}
\end{table}

\subsection{Main Results}
\label{sec:main_results}

\paragraph{Setup.}
We evaluate the final \paper model, post-trained from VGGT-$\Omega$ on image sets of 2--128 views.
We train on internal data of about 790M unique images from 4.6M synthetic and real, indoor and outdoor, static and dynamic scenes, captured with setups ranging from free virtual cameras to vehicle and robot rigs, plus views generated from 10.5M panoramas and single images, and sample the views of each training set by covisibility.
Post-training has two stages with $K_{\mathrm{train}}{=}4$ (70K steps on 2--36 views, then 54K on 2--128 views) and a warmup--stable--decay learning rate; it processes 1.36B images, about half as many as were used to train VGGT-$\Omega$ and its VGGT initialization, in about 40K H100 GPU-hours (details in the supp.\ material).
Unless stated otherwise, \paper uses adaptive stopping (\cref{sec:adaptive_stopping}) with $\gamma{=}0.2$ and $K_{\max}{=}32$, selected on a training split of a small scene subsample with an earlier checkpoint (details in the supp.\ material).
The optimization-based baselines COLMAP and GLOMAP use FlexGlue~\cite{lindenberger2026flexglue} matching and AnyCalib~\cite{tiradogarin2025anycalib} intrinsics; we report both the standard 518-pixel input resolution used by the neural models and full-resolution images.
We also evaluated LoMa~\cite{nordstrom2026loma} matching with both COLMAP and GLOMAP, but omit it from the tables as it performs strictly worse than FlexGlue on all 23 TDX datasets.
All baselines are evaluated on exactly the same samples as \paper; view-count breakdowns, full-collection averages, and per-dataset tables are in the supp.\ material.\looseness=-1

\paragraph{TDX.}
This benchmark contains around 194K image sets of 2--128 views from 23 datasets~\cite{zhou2018stereo,blum2025crocodl,ling2024dl3dv,jensen2014dtu,schops2017eth3d,burri2016euroc,geiger2012kitti,sarlin2022lamar,zhou2025omniworld,joo2015panoptic,yeshwanth2023scannetpp,shotton2013scene,duckworth2024smerf,wang2020tartanair,patel2025tartanground,brizi2024vbr,gao2022dycheck,azinovic2022neural,butler2012sintel,sturm2012benchmark}, selected with three view-sampling objectives and their combinations: T favors chain-like view graphs with a large radius, D favors dense, repeated observation of a compact region, and X favors broad spatial coverage of the scene.
Every dataset is weighted equally; details are in the supp.\ material.
\paper achieves the best camera accuracy at every threshold (\cref{tab:main}).
Even a single pass ($K{=}1$) already surpasses every feedforward baseline across TDX (31.3/69.0/91.0 AUC) and all long-context bands, while looping lifts it decisively past optimization-based SfM: with adaptive stopping, it reaches 43.1 AUC@1, compared with 22.8 for the best feedforward baseline and 38.3 for the best optimization-based pipeline---to our knowledge, the first feedforward model that, on average, surpasses optimization-based SfM in the high-accuracy regime.
While BA substantially improves VGGT-$\Omega$, adding it on top of \paper lowers its accuracy on these image sets, as rigid BA gains on static scenes but degrades dynamic and low-texture sequences.
For dense geometry, \paper is best on both metrics, with depth and point-map inlier ratios of 66.8 and 64.9, compared with at most 47.6 and 42.1 for any baseline.\looseness=-1

\paragraph{Long context.}
We next evaluate whole scenes from the same 23 TDX benchmark datasets in three view-count bands: 2--512, 513--1,024, and 1,025--2,048 frames.
A scene with at most the band's maximum number of frames is used whole; a longer scene is subsampled to that maximum along its covisibility graph.
For SMERF, the 2--512-frame band also includes the four MP-SfM~\cite{pataki2025mpsfm} test splits of the same captures as separate entries (27 entries in total).
A longer scene whose largest covisibility component is smaller than the band's maximum is left out of that band (details in the supp.\ material).
We do not report a method on a band if it runs out of memory or exceeds its frame limit on any of its samples (--).
Although \paper is trained on at most 128 views, its accuracy remains stable up to 2,048 frames (\cref{tab:long_context}).
Feedforward baselines degrade quickly with the number of frames: the strongest of them, $\pi^4$, drops from 55.3 AUC@5 on 2--512 frames to 47.3 on 1,025--2,048 frames.
COLMAP at full resolution has the highest AUC@1 and AUC@5 among the baselines in every band, but on 1,025--2,048 frames \paper still improves on it by 8.1 AUC@1 and 17.7 AUC@5.
Its point maps stay accurate as well: on 513--1,024 frames, \paper reaches a point-map inlier ratio of 76.1, 1.8$\times$ that of the best feedforward baseline (and 81.1 on 1,025--2,048 frames, 1.9$\times$).
Unlike on the TDX benchmark, BA still slightly improves the poses of \paper on long sequences and, we believe, further training on long contexts and larger step counts would close this gap.\looseness=-1

\paragraph{SLAM.}
We then evaluate on nine SLAM datasets~\cite{geiger2012kitti,tao2025spires,brizi2024vbr,sarlin2022lamar,blum2025crocodl,sturm2012benchmark,schops2019bad,burri2016euroc,palazzolo2019refusion} under the AMB3R-SLAM protocol~\cite{wang2026amb3rslam} (all frames scored with linear interpolation, up to 18K frames and 5.2\,km; details and keyframes-only scoring in \cref{sec:supp_slam} and~\cref{tab:supp_slam_keyframes}).
Without SLAM-specific training or customization, and trained on at most 128 views, \paper ranks top-two on all nine benchmarks---best on four, second on five (\cref{tab:slam})---with the best mean rank (1.56 vs.\ 3.78 for Xtream~\cite{lozano2026xtream} and 3.89 for AMB3R-SLAM and VidMap~\cite{pataki2026vidmap}; 1.67 vs.\ 3.22 for VidMap on keyframes only).
On KITTI, it nearly halves the trajectory error of the best baseline (3.85 vs.\ 7.47\,m for Map2SLAM~\cite{gao2026map2slam}).
Even a single pass ($K{=}1$, mean rank 5.11) outperforms every pure feedforward baseline (at best 7.00 for $\pi^4$), while iterating lifts it well past dedicated SLAM systems with explicit loop closure and pose-graph optimization ($K{=}4$: 1.78; adaptive: 1.56).\looseness=-1

\paragraph{Novel view synthesis.}
Finally, we initialize 3D Gaussian Splatting~\cite{kerbl20233dgs} on Mip-NeRF~360~\cite{barron2022mipnerf360} (\cref{tab:nvs}) and SMERF~\cite{duckworth2024smerf} (\cref{tab:supp_nvs_smerf}) from each method's predicted cameras and geometry, evaluating both with training-pose refinement plus independent test-pose alignment and with fixed poses.
Whereas Mip-NeRF~360 captures single object-centric indoor and outdoor scenes, SMERF consists of four large multi-room apartments spanning roughly 1,000--1,900 images each, where single-pass pose drift severely degrades view synthesis.
With pose refinement and no extra bundle adjustment, \paper beats VGGT-$\Omega$ by over 2.0\,dB on Mip-NeRF~360 and by 7.4\,dB on SMERF (where VGGT-$\Omega$ drops to 18.8\,dB), coming within 0.3\,dB and 0.6\,dB PSNR of COLMAP respectively and matching or exceeding COLMAP in SSIM on Mip-NeRF~360.\looseness=-1

\subsection{Ablation}
\label{sec:ablation}

\paragraph{Setup.}
All variants are trained from the same VGGT-$\Omega$ checkpoint for 70K steps on a fixed subset of the training data (2--36 views per sample; details in \cref{sec:supp_ablation_setup}) and differ from the default configuration in a single design axis.
More ablations can be found in \cref{sec:supp_ablation}.
We evaluate on the 23 TDX datasets with 2--64 views.
For iterative models, we report results with adaptive stopping (\cref{sec:adaptive_stopping}).
Compute is measured as aggregator passes per sample relative to one pass of the base network, excluding the image encoder and the heads.
The right block of \cref{tab:loop3d_ablation} reports AUC@5 after a fixed number of iterations $K$.
Each configuration was trained once, so differences of about one AUC point or less should not be over-interpreted.\looseness=-1

\paragraph{Iteration, not capacity.}
\cref{tab:loop3d_ablation} shows that the accuracy of \paper stems from iterative refinement rather than capacity.
At matched compute and runtime, four iterations reach 67.6 AUC@5, compared with at most 62.1 for a single pass through a $4\times$ deeper network, regardless of how its additional blocks are arranged or shared, and with a quarter of its aggregator parameters.
The gap to the deeper network widens as the number of views grows, and relative to the accuracy level it is largest at the strict threshold (26\% higher AUC@1 at 64 views versus 11\% at AUC@5): the iterations mainly sharpen an already roughly correct estimate, much like an optimizer.\looseness=-1

\paragraph{Injecting the state.}
With linear fusion, accuracy is retained at 32 iterations, eight times the training horizon (\cref{tab:loop3d_ablation}, right).
Replacing the input tokens with the state instead makes refinement unstable.
All replacement variants were trained with at most four iterations; they peak at or before this horizon, and the detached schedules already degrade within it.
Beyond it, accuracy collapses, to 20--43 AUC@5 after 32 iterations.
We attribute this to the loss of the image-conditioned tokens, which fusion retains as an anchor at every iteration; without them, errors accumulate with every additional step.
Comparing fusion mechanisms (\emph{State fusion}, formulations in \cref{sec:supp_fusion}), all learned alternatives---a scalar gate, a bounded gated mixture, and intra-frame cross-attention---remain stable up to 32 iterations, yet simple token-wise linear fusion achieves the highest pose accuracy (68.0 vs.\ 64.7--65.3 AUC@5 and 29.1 vs.\ 25.4--26.1 AUC@1) with fewer passes.\looseness=-1

\paragraph{Replay starting point.}
Instead of looping the entire 24-layer aggregator, we also test running the first $s$ layers once and replaying only layers $s,\ldots,23$ (\emph{Replay start}, details in \cref{sec:supp_replay_start}).
Replaying from mid-network (layer~12) nearly matches full replay (67.5 vs.\ 68.0 AUC@5) at 54\% of the aggregator compute (6.9 vs.\ 12.8 passes), whereas looping only the final layer (layer~23, 59.5) or the camera heads (59.4) stays at single-pass accuracy (59.7).
Effective iterative refinement therefore requires sufficient multi-view capacity inside the loop, though looping the second half of the aggregator already captures almost the entire gain.\looseness=-1

\paragraph{Training schedule.}
Detached training, which does not backpropagate through every iteration, comes within one AUC@1 point of full unrolling while adding only 0.9\% GPU memory and 5.7\% training time, compared with 56.8\% and 34.7\% for full unrolling.\looseness=-1

\begin{table}[t]
\centering
\caption{\textbf{Ablation study.}
Each block varies one design axis of the default.
Random-depth detached training (\cref{sec:random_depth}) samples the number of iterations, runs all but the last without gradients, and supervises only the last; full unroll backpropagates through every iteration; deep detached supervises outputs of every iteration detaching the replayed latent.
$^\dagger$Weights shared across the four copies; trained and evaluated at this depth. Colors as in \cref{tab:main}.}
\label{tab:loop3d_ablation}
\setlength{\tabcolsep}{3pt}
\renewcommand{\arraystretch}{0.82}
\resizebox{\columnwidth}{!}{%
\begin{tabular}{@{}lccccc|c|ccc@{}}
\toprule
& \multicolumn{3}{c}{\textbf{Pose AUC} $\uparrow$} & \multicolumn{2}{c|}{\textbf{Depth}} & \textbf{Compute} & \multicolumn{3}{c}{\textbf{AUC@5 at $K$} $\uparrow$} \\
\cmidrule(lr){2-4} \cmidrule(lr){5-6} \cmidrule(lr){7-7} \cmidrule(l){8-10}
\textbf{Method} & @1 & @5 & @30 & Err$\downarrow$ & Inl$\uparrow$ & Passes & 1 & 4 & 32 \\
\midrule
Default & \cellcolor{tabsecond}29.1 & \cellcolor{tabsecond}68.0 & \cellcolor{tabfirst}90.7 & 20.93 & \cellcolor{tabsecond}56.7 & 12.8 & 58.7 & 67.6 & 67.7 \\
\midrule
\multicolumn{10}{@{}l}{\textit{\underline{Training schedule} (default: random-depth detached)}} \\
\quad Full unroll & \cellcolor{tabfirst}29.3 & \cellcolor{tabfirst}68.4 & \cellcolor{tabfirst}90.7 & 22.54 & \cellcolor{tabfirst}57.6 & 12.6 & 58.0 & 67.7 & 68.3 \\
\quad Deep detached & 28.4 & 67.6 & \cellcolor{tabsecond}90.5 & \cellcolor{tabfirst}20.46 & \cellcolor{tabsecond}56.7 & 14.6 & 58.4 & 67.0 & 67.1 \\
\addlinespace[2pt]
\multicolumn{10}{@{}l}{\textit{\underline{State replacement instead of fusion} (default: linear fusion)}} \\
\quad Random-depth detached & 13.8 & 41.7 & 74.6 & 30.61 & 34.6 & 12.5 & 56.0 & 54.4 & 21.7 \\
\quad Deep detached & 16.8 & 46.8 & 77.2 & 44.46 & 35.0 & 10.3 & 58.1 & 57.0 & 19.9 \\
\quad Full unroll & 20.6 & 57.4 & 86.2 & 26.86 & 51.0 & 8.3 & 58.0 & 60.2 & 43.4 \\
\addlinespace[2pt]
\multicolumn{10}{@{}l}{\textit{\underline{State fusion} (default: linear)}} \\
\quad Scalar gate & 25.8 & 65.0 & 89.7 & 23.66 & 54.4 & 13.2 & 59.1 & 65.0 & 65.0 \\
\quad Bounded gated mixture & 26.1 & 65.3 & 89.9 & \cellcolor{tabsecond}20.55 & 55.2 & 14.1 & 58.4 & 65.1 & 65.3 \\
\quad Cross-attention & 25.4 & 64.7 & 89.7 & 22.06 & 56.3 & 14.3 & 58.7 & 64.9 & 64.7 \\
\addlinespace[2pt]
\multicolumn{10}{@{}l}{\textit{\underline{Replay start} (default: layer 0, full replay)}} \\
\quad Layer 12 & 28.6 & 67.5 & \cellcolor{tabsecond}90.5 & 24.80 & 56.2 & 6.9 & 56.1 & 66.7 & 67.8 \\
\quad Layer 23 & 22.3 & 59.5 & 86.9 & 24.74 & 52.3 & 1.1 & 56.9 & 59.5 & 59.5 \\
\quad Camera heads only & 22.2 & 59.4 & 87.1 & 24.56 & 52.2 & 1.0 & 59.5 & 59.4 & 59.4 \\
\addlinespace[2pt]
\multicolumn{10}{@{}l}{\textit{\underline{Single pass, fixed depth} (default: iterative refinement, base depth)}} \\
\quad Base depth & 22.1 & 59.7 & 87.2 & 24.60 & 52.7 & 1.0 & \multicolumn{3}{c}{--} \\
\quad $2\times$ depth (stacked) & 23.5 & 61.4 & 88.0 & 24.98 & 53.9 & 2.0 & \multicolumn{3}{c}{--} \\
\quad $2\times$ depth (interleaved) & 22.8 & 60.7 & 87.9 & 23.42 & 52.6 & 2.0 & \multicolumn{3}{c}{--} \\
\quad $4\times$ depth (stacked) & 24.0 & 61.6 & 88.0 & 25.17 & 53.3 & 4.0 & \multicolumn{3}{c}{--} \\
\quad $4\times$ depth (interleaved) & 24.2 & 62.1 & 88.1 & 23.72 & 54.1 & 4.0 & \multicolumn{3}{c}{--} \\
\quad $4\times$ depth (shared weights)$^\dagger$ & 22.7 & 60.4 & 87.6 & 24.45 & 52.1 & 4.0 & \multicolumn{3}{c}{--} \\
\bottomrule
\end{tabular}%
}
\end{table}

\subsection{Application to other models}
\label{sec:other_models}

To test whether the recipe transfers to other architectures, we apply it to D{\'e}j{\`a} View~\cite{burzio2026dejaview} and to the feedforward DA3~\cite{lin2025da3}, starting from their released weights and keeping their losses and resolutions, but with the data, schedule and evaluation of the ablation (\cref{tab:other_backbones}).
For D{\'e}j{\`a} View, we keep its original $k_\mathrm{inner}$ recurrent steps as an inner loop and add our iterations as an outer loop around it: each outer iteration runs a full D{\'e}j{\`a} View solve, whose final state is fused with the image tokens before the next solve.
The outer loop improves D{\'e}j{\`a} View by 3.8 AUC@5 over its first iterate at the released $k_\mathrm{inner}{=}16$ (52.2 to 56.0); for DA3, it improves on the single-pass model by 5.8 AUC@5 (59.0 to 64.8); its depth error rises from 29.0 to 35.5, entirely attributed to a single outlier (Sintel), while its depth inlier ratio improves (52.7 to 54.1).
Since these variants differ from ours in architecture, initialization, loss, resolution and precision, we compare them only among themselves.\looseness=-1

\begin{table}[t]
\centering
\caption{\textbf{Application to other backbones.}
Single-pass and RDD-refined variants of D{\'e}j{\`a} View and DA3, trained and evaluated as in \cref{tab:loop3d_ablation}.
VGGT-$\Omega$-based default of \cref{tab:loop3d_ablation} is listed for reference.
For D{\'e}j{\`a} View, $k_\mathrm{inner}$ is its number of recurrent steps per outer iteration at test time (trained with $k_\mathrm{inner}{\in}[8,16]$, $^\S$fixed at 16).
Compute is relative to one 16-step D{\'e}j{\`a} View solve and one DA3 pass, respectively; DA3 iterations replay its last 27 of 40 blocks.}
\label{tab:other_backbones}
\setlength{\tabcolsep}{3pt}
\renewcommand{\arraystretch}{0.86}
\resizebox{\columnwidth}{!}{%
\begin{tabular}{@{}lccccc|c|ccc@{}}
\toprule
& \multicolumn{3}{c}{\textbf{Pose AUC} $\uparrow$} & \multicolumn{2}{c|}{\textbf{Depth}} & \textbf{Compute} & \multicolumn{3}{c}{\textbf{AUC@5 at $K$} $\uparrow$} \\
\cmidrule(lr){2-4} \cmidrule(lr){5-6} \cmidrule(lr){7-7} \cmidrule(l){8-10}
\textbf{Method} & @1 & @5 & @30 & Err$\downarrow$ & Inl$\uparrow$ & Passes & 1 & 4 & 32 \\
\midrule
Default (VGGT-$\Omega$) & 29.1 & 68.0 & 90.7 & 20.93 & 56.7 & 12.8 & 58.7 & 67.6 & 67.7 \\
\midrule
\multicolumn{10}{@{}l}{\textit{\underline{D{\'e}j{\`a} View backbone}}~\cite{burzio2026dejaview}} \\
\quad Single pass, $k_\mathrm{inner}{=}8$ & 12.0 & 40.5 & 76.0 & 37.02 & 32.4 & 0.5 & \multicolumn{3}{c}{--} \\
\quad Single pass, $k_\mathrm{inner}{=}12$ & 15.2 & 49.0 & 81.1 & 34.42 & 38.0 & 0.8 & \multicolumn{3}{c}{--} \\
\quad Single pass, $k_\mathrm{inner}{=}16$ & 16.1 & 51.9 & 82.7 & 33.68 & 39.9 & 1.0 & \multicolumn{3}{c}{--} \\
\quad RDD, $k_\mathrm{inner}{=}8$ & 15.5 & 51.5 & 82.7 & 31.96 & 39.6 & 6.5 & 39.1 & 51.3 & 51.4 \\
\quad RDD, $k_\mathrm{inner}{=}12$ & 17.8 & 55.3 & 84.3 & 30.99 & 41.7 & 8.7 & 48.5 & 55.2 & 55.3 \\
\quad RDD, $k_\mathrm{inner}{=}16$ & 18.1 & 56.0 & 84.8 & 30.35 & 42.4 & 11.2 & 52.2 & 55.9 & 56.0 \\
\quad RDD, $k_\mathrm{inner}{=}16^{\S}$ & 18.4 & 56.2 & 84.6 & 30.49 & 43.3 & 11.1 & 52.0 & 56.0 & 56.2 \\
\addlinespace[2pt]
\multicolumn{10}{@{}l}{\textit{\underline{DA3 backbone}}~\cite{lin2025da3}} \\
\quad Single pass & 21.6 & 59.0 & 85.6 & 29.00 & 52.7 & 1.0 & \multicolumn{3}{c}{--} \\
\quad RDD & 25.4 & 64.8 & 88.1 & 35.53 & 54.1 & 12.8 & 56.7 & 64.4 & 64.8 \\
\bottomrule
\end{tabular}%
}
\end{table}

\begin{figure*}[t]
    \centering
    \captionsetup[subfigure]{position=bottom,labelformat=parens,font=footnotesize,skip=0pt,justification=centering}%
    \makebox[\textwidth][c]{\footnotesize\bfseries%
        \makebox[1.40in][c]{Controlled study}\hspace{0.09in}%
        \makebox[2.42in][c]{Computation needed}\hspace{0.065in}%
        \makebox[2.88in][c]{Pose accuracy}}\par\vspace{-2pt}
    \makebox[\textwidth][c]{%
        \begin{subfigure}[t]{1.40in}\includegraphics{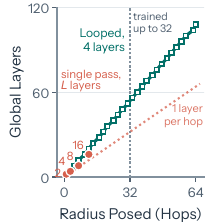}\captionsetup{margin={0.38in,0.04in}}\caption{}\label{fig:analysis_a}\end{subfigure}\hspace{0.09in}%
        \begin{subfigure}[t]{1.32in}\includegraphics{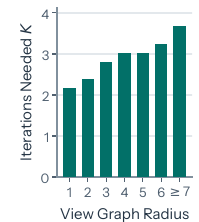}\captionsetup{margin={0.38in,0.04in}}\caption{}\label{fig:analysis_b}\end{subfigure}%
        \begin{subfigure}[t]{1.10in}\includegraphics{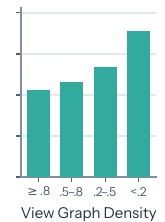}\captionsetup{margin={0.14in,0.06in}}\caption{}\label{fig:analysis_c}\end{subfigure}\hspace{0.065in}%
        \begin{subfigure}[t]{1.32in}\includegraphics{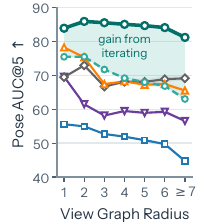}\captionsetup{margin={0.38in,0.04in}}\caption{}\label{fig:analysis_d}\end{subfigure}%
        \begin{subfigure}[t]{1.56in}\includegraphics{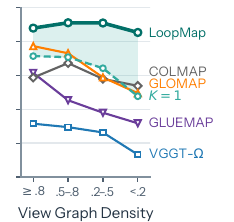}\captionsetup{margin={0.14in,0.56in}}\caption{}\label{fig:analysis_e}\end{subfigure}}
    \vspace{-9pt}
    \caption{
        \textbf{Computation needed and accuracy gains versus problem difficulty.}
        \subref{fig:analysis_a}~Controlled study (\cref{sec:depth_vs_diameter}): global-attention layers applied versus the radius posed correctly on radius-64 rings, for single-pass networks with $L$ layers and our looped 4-layer network, which reaches twice the training radius with linearly growing compute.
        \subref{fig:analysis_b},\subref{fig:analysis_c}~Iterations needed (first $K$ whose ATE is within 5\% of the best) and \subref{fig:analysis_d},\subref{fig:analysis_e}~pose accuracy (\paper with adaptive stopping and $K{=}1$) versus the view-graph radius and density.
    }
    \label{fig:analysis_iterations}
\end{figure*}

\subsection{One Solver for Every SfM Paradigm}
\label{sec:paradigms}

Because \paper refines a latent scene state that does not depend on how many iterations produced it, the same model, without retraining, also supports incremental, hierarchical, and multi-session reconstruction: new views or partial reconstructions are added to the current state and refined jointly with it.
Incremental reconstruction adds views in chunks of ten; hierarchical and multi-session reconstruction merge independently solved clusters or sessions by concatenating their latent states.
We compare against the concurrent looped solver Solv3R~\cite{kwak2026solv3r} in its best configuration and against COLMAP's global~\cite{pan2024glomap}, incremental~\cite{schonberger2016sfm}, and hierarchical mappers on held-out CroCoDL~\cite{blum2025crocodl} sessions, EuRoC~\cite{burri2016euroc}, ETH3D SLAM~\cite{schops2019bad}, and Oxford Spires~\cite{tao2025spires} (\cref{tab:paradigms}) with more details in the supp.\ material.\looseness=-1

\paper is more accurate than Solv3R in all entries, although Solv3R is trained for these paradigms and on Oxford Spires.
Solv3R is a smaller model (117M vs.\ 1.15B) that loops a single pair of frame- and global-attention layers: in global reconstruction, it runs 128 calls, \ie, 128 global-attention layers, while \paper stops after 10 iterations of its 24 global-attention layers on average (240 layers).
Running Solv3R for up to 256 calls does not close the gap.
It also beats COLMAP in 20 of the 24 per-session entries; COLMAP is ahead only on EuRoC in global and incremental reconstruction.
Its accuracy is nearly independent of the paradigm: incremental and hierarchical reconstruction stay within 5\% of its global AUC@5, and merging separately solved sessions matches solving them jointly except on ETH3D SLAM, where three small, weakly overlapping scenes fail to merge.\looseness=-1

\begin{table}[t]
\centering
\caption{\textbf{One model for every SfM paradigm.}
Pose AUC (\%) on multi-session datasets whose GT does not come from SfM.
Multi-session rows score pairs of views from different sessions; joint rows (grey) solve all sessions of a scene at once.
Colors as in \cref{tab:main}, ranked within each block; grey rows are not ranked.}
\label{tab:paradigms}
\setlength{\tabcolsep}{3pt}
\renewcommand{\arraystretch}{0.82}
\resizebox{\columnwidth}{!}{%
\begin{tabular}{@{}llcccccccc}
\toprule
& & \multicolumn{2}{c}{CroCoDL} & \multicolumn{2}{c}{EuRoC} & \multicolumn{2}{c}{ETH3D SLAM} & \multicolumn{2}{c}{Oxford Spires} \\
\cmidrule(lr){3-4} \cmidrule(lr){5-6} \cmidrule(lr){7-8} \cmidrule(l){9-10}
Paradigm & Method & @1 & @5 & @1 & @5 & @1 & @5 & @1 & @5 \\
\midrule
\multirow{3}{*}{Global} & COLMAP~\cite{schonberger2016sfm} & \cellcolor{tabsecond}36.9 & \cellcolor{tabsecond}70.7 & \cellcolor{tabfirst}28.1 & \cellcolor{tabfirst}81.0 & \cellcolor{tabsecond}38.2 & \cellcolor{tabsecond}64.8 & \cellcolor{tabsecond}50.8 & \cellcolor{tabsecond}78.6 \\
 & Solv3R~\cite{kwak2026solv3r} & 3.7 & 45.4 & 3.3 & 57.8 & 0.4 & 25.6 & 5.3 & 48.7 \\
 & \textbf{\paper} & \cellcolor{tabfirst}38.1 & \cellcolor{tabfirst}83.1 & \cellcolor{tabsecond}25.1 & \cellcolor{tabsecond}79.6 & \cellcolor{tabfirst}39.6 & \cellcolor{tabfirst}79.8 & \cellcolor{tabfirst}51.2 & \cellcolor{tabfirst}89.4 \\
\midrule
\multirow{3}{*}{Incremental} & COLMAP & \cellcolor{tabsecond}32.1 & \cellcolor{tabsecond}63.0 & \cellcolor{tabfirst}28.0 & \cellcolor{tabfirst}81.0 & \cellcolor{tabsecond}38.5 & \cellcolor{tabsecond}67.1 & \cellcolor{tabsecond}46.8 & \cellcolor{tabsecond}72.3 \\
 & Solv3R & 3.7 & 43.2 & 3.2 & 57.6 & 0.4 & 24.6 & 3.9 & 40.7 \\
 & \textbf{\paper} & \cellcolor{tabfirst}37.4 & \cellcolor{tabfirst}82.3 & \cellcolor{tabsecond}23.1 & \cellcolor{tabsecond}75.8 & \cellcolor{tabfirst}38.8 & \cellcolor{tabfirst}79.2 & \cellcolor{tabfirst}49.8 & \cellcolor{tabfirst}86.8 \\
\midrule
\multirow{3}{*}{Hierarchical} & COLMAP & \cellcolor{tabsecond}10.3 & 30.7 & \cellcolor{tabsecond}16.8 & \cellcolor{tabsecond}74.3 & \cellcolor{tabsecond}29.1 & \cellcolor{tabsecond}60.9 & \cellcolor{tabsecond}23.5 & \cellcolor{tabsecond}53.9 \\
 & Solv3R & 3.8 & \cellcolor{tabsecond}45.4 & 3.2 & 57.8 & 0.4 & 24.5 & 5.6 & 49.2 \\
 & \textbf{\paper} & \cellcolor{tabfirst}37.1 & \cellcolor{tabfirst}81.6 & \cellcolor{tabfirst}24.1 & \cellcolor{tabfirst}79.0 & \cellcolor{tabfirst}38.8 & \cellcolor{tabfirst}77.2 & \cellcolor{tabfirst}48.3 & \cellcolor{tabfirst}88.8 \\
\midrule
\multirow{4}{*}{Multi-session} & Solv3R merge & \cellcolor{tabsecond}2.5 & \cellcolor{tabsecond}52.6 & \cellcolor{tabsecond}2.6 & \cellcolor{tabsecond}57.3 & \cellcolor{tabsecond}0.2 & \cellcolor{tabsecond}24.1 & \cellcolor{tabsecond}7.3 & \cellcolor{tabsecond}51.8 \\
 & {\color{gray}Solv3R joint} & {\color{gray}2.5} & {\color{gray}52.5} & {\color{gray}2.6} & {\color{gray}57.4} & {\color{gray}0.1} & {\color{gray}24.3} & {\color{gray}7.1} & {\color{gray}50.9} \\
 & \textbf{\paper} merge & \cellcolor{tabfirst}50.3 & \cellcolor{tabfirst}88.7 & \cellcolor{tabfirst}19.7 & \cellcolor{tabfirst}78.5 & \cellcolor{tabfirst}40.0 & \cellcolor{tabfirst}68.7 & \cellcolor{tabfirst}51.2 & \cellcolor{tabfirst}89.1 \\
 & {\color{gray}\textbf{\paper} joint} & {\color{gray}50.9} & {\color{gray}88.9} & {\color{gray}20.2} & {\color{gray}78.8} & {\color{gray}48.5} & {\color{gray}85.7} & {\color{gray}51.0} & {\color{gray}89.2} \\
\bottomrule
\end{tabular}%
}
\end{table}

\section{Why Compute Needs to Scale with Difficulty}
\label{sec:analysis}

We study synthetic (\cref{sec:depth_vs_diameter}) and real scenes (\cref{sec:difficulty}).

\subsection{Controlled Study}
\label{sec:depth_vs_diameter}

To isolate how much depth multi-view pose estimation requires, we train a small pixel-free VGGT-like model on synthetic view graphs, rings of views in which overlapping views share a single landmark encoding their relative rotation, so that views can only be posed by chaining relative rotations.
We measure the radius posed around the reference, \ie, the largest number of hops within which all views are posed correctly.
Trained on rings with views up to 32 hops from the reference, a single pass with $L\in\{2,4,8,16\}$ global-attention layers poses at most one hop per layer (1, 3, 7, and 12) and fails beyond it (\cref{fig:analysis_a}).
Looping the 4-layer model with our recipe (fully unrolled, \cref{tab:loop3d_ablation}) extends the radius linearly, by about 2.4 hops per loop, posing whole rings of twice the training radius.
A fixed-depth network thus covers only a bounded radius, whereas looping provides the required depth with the same weights (details in the supp.\ material).\looseness=-1

\subsection{Real Scenes}
\label{sec:difficulty}

We next test \paper on 21 benchmark datasets (\cref{fig:analysis_iterations}).

\paragraph{Harder view graphs need more iterations.}
The mean number of iterations needed to come within 5\% of the best ATE grows from 2.2 at radius 1 to 3.7 at radius 7 and above, and from 2.1 at an edge density of 0.8 and above to 3.6 below 0.2, in line with the controlled study.\looseness=-1

\paragraph{Extra iterations remove the degradation.}
GLUEMAP has shown that feedforward models degrade heavily with the view-graph radius~\cite{pan2026gluemap}.
With a single iteration, \paper degrades in the same way: from radius 1 to 7 and above, its AUC@5 drops from 75.5 to 63.0, like that of GLOMAP (78.2 to 65.5) and VGGT-$\Omega$ (55.6 to 44.7).
With adaptive stopping, it drops only from 83.9 to 81.2 and, at radius 7 and above, exceeds the best baseline, full-resolution COLMAP, by 12.1 points; the gain from iterating thus grows with difficulty, from 8.4 to 18.2 points across radii and from 8.3 to 18.8 points across view graph densities.\looseness=-1

\section{Conclusion}
\label{sec:conclusion}

We showed that the fixed computation of feedforward reconstruction models is a fundamental limitation: in a controlled study, trained transformers propagate camera poses by at most one hop per layer, even on view graphs from their own training distribution, so a network of fixed depth covers only a bounded view-graph radius.
Our simple, architecture-agnostic recipe lifts this limitation by turning a pretrained feedforward model into a looped latent optimizer.
It re-injects the image encodings at every iteration, trains with the memory of a single pass, remains stable far beyond its training horizon, and adapts its computation to each input.
The resulting model, \paper, outperforms all feedforward and optimization-based baselines in camera and geometry accuracy.
Its margins grow on hard view graphs and long sequences, and without supervision of its intermediate steps it learns an optimizer-like behavior that lets a single model serve the global, incremental, hierarchical, and multi-session paradigms of SfM.
These results echo the bitter lesson~\cite{sutton2019bitter}: rather than hand-designing the stages of an optimization pipeline, a general learned model that is allowed to scale its computation at test time can discover an optimizer-like strategy on its own.\looseness=-1

\paragraph{Limitations and future work.}
\paper predicts geometry up to scale and processes each image set as a whole, so its memory still grows with the number of views and SLAM sequences are handled offline.
Our stopping rule is a heuristic, and the controlled study characterizes what trained models learn rather than a theoretical bound.
Promising directions include learned halting, streaming variants that reuse the latent state as new views arrive, and extending the recipe to further dense multi-view tasks.
\paper is post-trained from an existing backbone with a limited training budget, and we expect further gains from scaling the training data, the model size, and the training and test-time compute.\looseness=-1


\clearpage
\appendix
\section*{Appendix}

This appendix complements the main text with implementation details, further analyses, evaluation protocols, and full results.
\Cref{sec:supp_loss,sec:supp_training,sec:supp_adaptive_stopping} detail the training loss, the training setup, and the calibration of adaptive stopping.
\Cref{sec:supp_refinement_k,sec:supp_ablation,sec:supp_other_backbones,sec:supp_training_views} analyze how accuracy evolves over iterations, extend the ablation study, apply the recipe to other backbones, and isolate the effect of training on longer image sets.
\Cref{sec:supp_controlled,sec:supp_real_scene,sec:supp_solver_behaviour} give the details of the controlled study and the real-scene analysis of \cref{sec:analysis} and study the behaviour and cost of the looped solver.
\Cref{sec:supp_main_results} details the evaluation setup and reports view-count bands and full-collection results, \cref{sec:supp_benchmark,sec:supp_slam,sec:supp_nvs,sec:supp_paradigms} describe the protocols of the TDX benchmark, SLAM, novel view synthesis, and the SfM paradigm experiments, and \cref{sec:supp_tdx_per_dataset} lists the results for every dataset.

\section{Training Loss}
\label{sec:supp_loss}

The reconstruction loss $\mathcal{L}_{\mathrm{rec}}$ (\cref{sec:random_depth}) retains the geometric supervision of the backbone.
The final endpoint is converted into camera poses, rays, camera-frame point maps, and world-frame point maps, and is trained with
\begin{equation}
\begin{aligned}
    &\mathcal{L}_{\mathrm{rec}} \coloneqq
    \lambda_{\mathrm{point}}\mathcal{L}_{\mathrm{point}}
    + \lambda_{\mathrm{rel}}\mathcal{L}_{\mathrm{relative}}
    + \lambda_{\mathrm{ray}}\mathcal{L}_{\mathrm{ray}} \\
    &\quad + \lambda_{\mathrm{trans}}\mathcal{L}_{\mathrm{trans}}
    + \lambda_{\mathrm{rot}}\mathcal{L}_{\mathrm{rot}}
    + \lambda_{\mathrm{normal}}\mathcal{L}_{\mathrm{normal}}.
\end{aligned}
    \label{eq:supp_loss}
\end{equation}
Losses are masked according to the available ground truth.
Up-to-scale alignment and log-norm geometry penalties support datasets with heterogeneous scale conventions and supervision without imposing metric depth.
Let $\mathbf{X}_i(\mathbf{u})$ and $\mathbf{X}^*_i(\mathbf{u})$ be the predicted and ground-truth camera-frame points of view $i$ at a valid pixel $\mathbf{u}\in\Omega_i$, each divided by its mean point distance over all valid pixels of the sample, with depths $Z_i,Z^*_i$; throughout, $^*$ marks the ground truth.
The prediction is aligned by the median depth ratio $s$, which carries no gradient, and distances are compressed with the log-norm transform~\cite{keetha2026mapanything}:
\begin{equation}
    s \coloneqq \operatorname{sg}\Bigl[\operatorname*{med}_{i,\mathbf{u}}\frac{Z^*_i(\mathbf{u})}{Z_i(\mathbf{u})}\Bigr],
    \quad
    f(\mathbf{v}) \coloneqq \frac{\mathbf{v}}{\|\mathbf{v}\|}\log\bigl(1+\|\mathbf{v}\|\bigr).
\end{equation}
\paragraph{Point maps.}
$\Omega'_i\subseteq\Omega_i$ and $\Omega'_{ij}\subseteq\Omega_i$ drop the 5\% of valid pixels with the largest error of the respective term.
$\mathcal{P}_{\mathrm{rel}}$ is a sampled set of $N$ ordered view pairs $(i,j)$ ($i\neq j$) for an $N$-view sample, with predicted and ground-truth relative poses $(R_{ij},\mathbf{t}_{ij})$ and $(R^*_{ij},\mathbf{t}^*_{ij})$ from view $i$ to view $j$:
\begin{align}
    \mathcal{L}_{\mathrm{point}} &\coloneqq \operatorname*{mean}_{i,\,\mathbf{u}\in\Omega'_i}\bigl\|f\bigl(s\mathbf{X}_i(\mathbf{u})\bigr)-f\bigl(\mathbf{X}^*_i(\mathbf{u})\bigr)\bigr\|,\\
    \mathcal{L}_{\mathrm{relative}} &\coloneqq \operatorname*{mean}_{\substack{(i,j)\in\mathcal{P}_{\mathrm{rel}}\\ \mathbf{u}\in\Omega'_{ij}}}\bigl\|f\bigl(s(R_{ij}\mathbf{X}_i(\mathbf{u})+\mathbf{t}_{ij})\bigr) \notag\\
    &\qquad\qquad\quad -f\bigl(R^*_{ij}\mathbf{X}^*_i(\mathbf{u})+\mathbf{t}^*_{ij}\bigr)\bigr\|.
\end{align}

\paragraph{Cameras.}
With the predicted intrinsics $K_i$, the homogeneous pixel $\tilde{\mathbf{u}}$, and the ground-truth unit rays $\mathbf{r}^*_i$, the ray loss is
\begin{equation}
\begin{aligned}
    \mathcal{L}_{\mathrm{ray}} &\coloneqq \operatorname*{mean}_{i,\,\mathbf{u}\in\Omega_i}\bigl\|\mathbf{r}_i(\mathbf{u})-\mathbf{r}^*_i(\mathbf{u})\bigr\|, \\
    \mathbf{r}_i(\mathbf{u}) &\coloneqq \frac{K_i^{-1}\tilde{\mathbf{u}}}{\|K_i^{-1}\tilde{\mathbf{u}}\|}.
\end{aligned}
\end{equation}
Relative poses are supervised over the set $\mathcal{P}$ of ordered view pairs of the sample (at most 1,024):
\begin{align}
    \mathcal{L}_{\mathrm{trans}} &\coloneqq \operatorname*{mean}_{(i,j)\in\mathcal{P}}\bigl\|f(s\mathbf{t}_{ij})-f(\mathbf{t}^*_{ij})\bigr\|,\\
    \mathcal{L}_{\mathrm{rot}} &\coloneqq \operatorname*{mean}_{(i,j)\in\mathcal{P}}\arccos\frac{\operatorname{tr}(R_{ij}^{\top}R^*_{ij})-1}{2}.
\end{align}

\paragraph{Normals.}
With $\tau$ ranging over the four triangles of every $2\times2$ pixel patch, with predicted and ground-truth normals $\mathbf{n}_\tau,\mathbf{n}^*_\tau$, except patches across depth discontinuities and the 10\% of patches with the most degenerate triangles,
\begin{equation}
    \mathcal{L}_{\mathrm{normal}} \coloneqq \operatorname*{mean}_{\tau}\operatorname{clip}\bigl(\angle(\mathbf{n}_\tau,\mathbf{n}^*_\tau),\,1^\circ,\,90^\circ\bigr).
\end{equation}

\paragraph{Weights.}
We use $\lambda_{\mathrm{point}}=\lambda_{\mathrm{rel}}=10$, $\lambda_{\mathrm{ray}}=\lambda_{\mathrm{trans}}=\lambda_{\mathrm{rot}}=1$, and $\lambda_{\mathrm{normal}}=0.1$.
In addition, the penalty $0.1\max(0,1-\|\mathbf{q}_i\|)^2$ keeps the norm of every predicted camera quaternion $\mathbf{q}_i$ before normalization near one, and view pairs with $\|\mathbf{q}_i\|<0.5$ are left out of $\mathcal{L}_{\mathrm{relative}}$, $\mathcal{L}_{\mathrm{trans}}$, and $\mathcal{L}_{\mathrm{rot}}$.

\section{Training Details}
\label{sec:supp_training}
\paragraph{Data.}
\paper is trained on internal data that mixes synthetic and real collections, indoor and outdoor environments, and static and dynamic scenes, captured with setups that range from free virtual cameras to vehicle and robot rigs.
Over both stages, the training data comprises about 790M unique images of 4.6M scenes, plus views generated from 10.5M panoramas and single images.

Each training sample is a set of $N$ views of one scene, with $N$ drawn uniformly from 2--36 or 2--128 (see \emph{Schedule}).
For collections with a covisibility index, the directed overlap of view $i$ with view $j$ is the fraction of the valid depth pixels of $i$ whose 3D points project into $j$ with a depth consistent with that of $j$ or, for collections whose geometry comes only from an SfM reconstruction, the fraction of the tracks of $i$ that $j$ also observes; two views are covisible when the geometric mean of their two directed overlaps is at least 0.25.
A sample of such a collection is drawn with probability 0.4 from the candidates of the three view-sampling objectives T, D, and X of the TDX benchmark (\cref{sec:main_results}), with probability 0.4 by growing $N$ views from a random start to match a sampled hop radius and edge density of their covisibility graph, and with probability 0.2 by a randomized depth-first walk over covisible views.
Collections without a covisibility index draw their views at random, in coherent or shuffled order with equal probability.
Every collection targets an equal share of the samples, lowered where it would reuse its images more than 20 times on average over the run, and scenes are drawn in proportion to the square root of their number of images.
In the last 16.7K steps of stage~2, scenes are drawn uniformly within each collection with higher sampling weight on a small subset of collections.
Image resolution is sampled per sample between 100K and 255K pixels, with a height-to-width ratio between 0.5 and 2.
All benchmark scenes of the evaluation datasets are held out from training.

\paragraph{Schedule.}
\paper is initialized from the 416-pixel VGGT-$\Omega$ checkpoint recommended by its authors and post-trained in two stages, both with $K_{\mathrm{train}}{=}4$ (\cref{sec:random_depth}).
Stage~1 trains for 70K steps on 2--36 views with up to 36 images per GPU on 128 H100 GPUs.
Stage~2 trains for 54K steps on 2--128 views with up to 128 images per GPU, on 192 H100 GPUs.
The learning rate follows two warmup--stable--decay cycles: it warms up linearly to $3\cdot10^{-5}$ ($5\cdot10^{-6}$ for the patch embedding) over 3.5K steps, stays constant, and decays linearly to zero over the final 14K steps in both stages.

\paragraph{Optimization.}
The weight matrices of all linear layers except the final camera projection are trained with Muon~\cite{jordan2024muon} (momentum 0.95, Nesterov, learning rate matched to the AdamW update RMS), and all other parameters with AdamW~\cite{loshchilov2017decoupled} ($\beta_1{=}0.9$, $\beta_2{=}0.95$); the weight decay is 0.05 and the gradient norm is clipped to 1.
The image encoder and the aggregator run in bfloat16 autocast, while the latent fusion, the camera and dense heads, and the loss run in float32.
Weights, gradients, and optimizer states are kept in float32 and sharded across the 8 GPUs of a node, and replicated across nodes.
Gradient checkpointing is enabled throughout training: activations are recomputed in the backward pass, which keeps samples of up to 128 views at up to 255K pixels each (about 128K patch tokens) within GPU memory.
Each sample supervises camera poses on all ordered view pairs up to 1,024 pairs and relative point maps on one view pair per view.

\paragraph{Compute.}
Post-training takes about 40K H100 GPU-hours, measured as the wall-clock time of the training steps that form the final model, without evaluation and restarted attempts.
It processes 1.36B images (0.94T image tokens), 0.27B in stage~1 and 1.09B in stage~2.
For comparison, VGGT was trained on 0.49B images (160K steps with 48 images on each of 64 GPUs~\cite{wang2025vggt}), and the VGGT-$\Omega$ checkpoint we start from was initialized from VGGT and trained with about 40 images on each of 256 GPUs for 240K steps (2.5B images), so post-training processes about half as many images as both combined.

\section{Adaptive Stopping Threshold Calibration}
\label{sec:supp_adaptive_stopping}

The stopping threshold $\gamma$ and the maximum number of iterations $K_{\max}$ (\cref{sec:adaptive_stopping}) are chosen by offline replay.
A logging run evaluates a checkpoint for all 32 iterations and records, at every iteration, the latent change $\delta_k$ and the decoded prediction, so that any stopping rule can be scored afterwards without running the model again.
The logging run uses an earlier 128-view checkpoint (100K steps) on a stratified random subsample of 3\% of the TDX scenes in every dataset, profile, and view-count cell, 8{,}400 image sets in total.
This subsample is drawn from the benchmark scenes, which remain part of the reported TDX results; only the two parameters of the rule are selected on it, and the plateau below shows that the reported results do not hinge on their exact values.
We split it by scene within each dataset and profile into a training split of 3{,}640 image sets, on which the rule is selected, and a validation split of 4{,}760, on which it is checked; all numbers below are on the validation split.

\begin{figure*}[t]
\centering
\includegraphics[width=\textwidth]{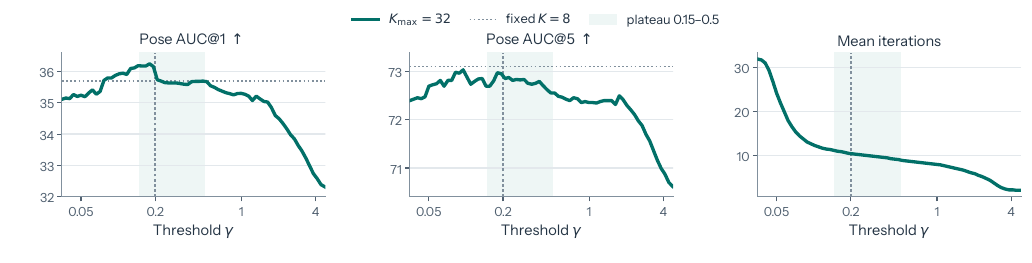}
\caption{\textbf{Calibration of the stopping threshold} on the validation split. Pose AUC and mean iterations versus $\gamma$, with $K_{\max}{=}32$. Dashed line: $\gamma{=}0.2$.}
\label{fig:supp_stopping}
\end{figure*}

The latent change separates into two regimes: transitions are either large (about 3 at the 90th percentile) or close to a floor of about 0.05 (median 0.065).
Every threshold between 0.15 and 0.5 lies in the gap between them, and accuracy is flat across this plateau (\cref{fig:supp_stopping,tab:supp_stopping}): AUC@5 stays within 72.6--73.0 and AUC@1 within 35.6--36.2.
Below the plateau, the rule waits for the floor and runs up to 32 iterations without gain; above it, the rule stops before the large changes have settled and AUC@1 drops by more than 3 points.
The best threshold on the training split is 0.34; since accuracy is flat across the plateau, we use $\gamma{=}0.2$, which errs toward its lower edge, where a too small threshold only costs iterations, rather than toward its upper edge, where accuracy drops.

\begin{table}[t]
\centering
\caption{\textbf{Stopping rules} on the validation split of the calibration subsample.}
\label{tab:supp_stopping}
\setlength{\tabcolsep}{4pt}
\resizebox{\columnwidth}{!}{%
\begin{tabular}{@{}lccc|c@{}}
\toprule
& \multicolumn{3}{c|}{\textbf{Pose AUC} $\uparrow$} & \textbf{Mean} \\
\textbf{Rule} & @1 & @5 & @30 & \textbf{iterations} \\
\midrule
Fixed $K{=}4$ & 35.1 & 72.1 & 91.9 & 4 \\
Fixed $K{=}8$ & 35.7 & 73.1 & 92.3 & 8 \\
Fixed $K{=}12$ & 35.7 & 72.6 & 92.3 & 12 \\
Pose agreement, $K_{\max}{=}32$ & 35.3 & 72.5 & 92.2 & 12.6 \\
\midrule
$\delta_k<0.2$, $K_{\max}{=}32$ (ours) & 35.7 & 72.9 & 92.2 & 10.3 \\
$\delta_k<0.34$, $K_{\max}{=}32$ & 35.6 & 72.7 & 92.2 & 9.6 \\
\bottomrule
\end{tabular}%
}
\end{table}

\section{Refinement over Iterations}
\label{sec:supp_refinement_k}
\begin{figure*}[t]
\centering
\includegraphics[width=\textwidth]{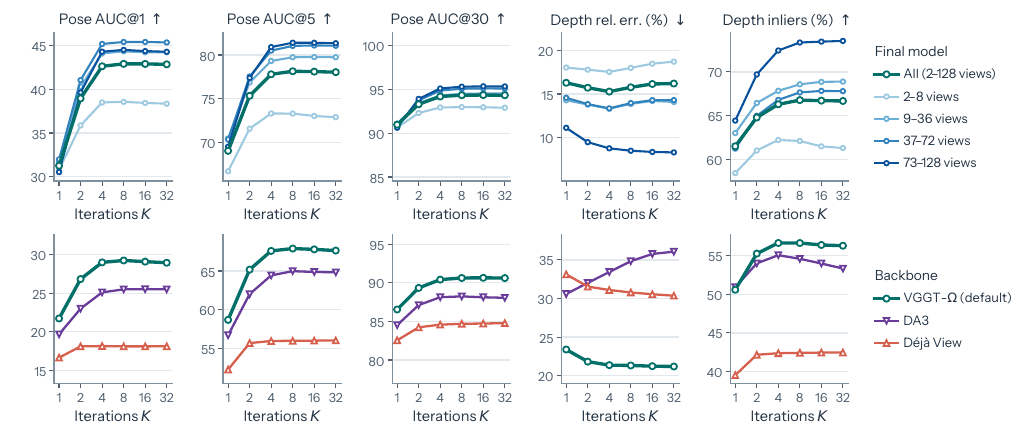}
\caption{\textbf{Refinement over iterations.} Pose AUC and depth relative error and inlier ratio after $K$ iterations. Top: final model on TDX with 2--128 views (thin: per view-count band, over different sets of datasets). Bottom: the recipe on other backbones, in the ablation setting (2--64 views).}
\label{fig:supp_refinement_k}
\end{figure*}

\Cref{fig:supp_refinement_k} shows pose and depth accuracy after $K$ iterations for the final model and for the recipe applied to other backbones (\cref{tab:other_backbones}).

\begin{figure*}[t]
\centering
\includegraphics[width=\textwidth]{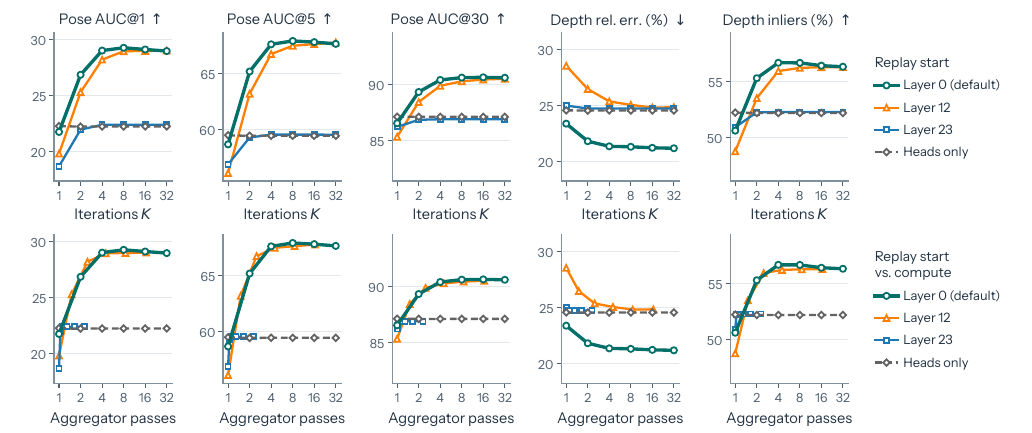}
\caption{\textbf{Refinement by replay start.} The metrics of \cref{fig:supp_refinement_k} versus the iterations $K$ (top) and the aggregator passes (bottom), in the ablation setting. Head-only replay repeats no aggregator layer and is drawn at its $K$.}
\label{fig:supp_replay_start}
\end{figure*}

\paragraph{Final model.}
Pose accuracy improves at every threshold and saturates after about eight iterations, with the largest gain at the strictest threshold (AUC@1 from 31.3 to 42.9, AUC@5 from 69.0 to 78.1).
Larger image sets gain more and keep improving for longer: from 2--8 to 73--128 views, the AUC@5 gain grows from 6.2 to 11.8, whereas 2--8 views peak at $K{=}4$ and then decline slightly.
Depth is best after four iterations and then drifts back (error 15.3\% at $K{=}4$, 16.2\% at $K{=}32$); the drift comes from the two dynamic datasets, Sintel and TUM RGB-D dynamic, while the other datasets level off or improve.
With adaptive stopping, depth stays close to its $K{=}4$ value (15.7\% relative error, 66.8\% inliers in \cref{tab:main}).

\paragraph{Backbones.}
Every backbone converts iterations into pose accuracy (AUC@5 from $K{=}1$ to $K{=}32$: $+9.0$ for VGGT-$\Omega$, $+8.1$ for DA3, $+3.8$ for D{\'e}j{\`a} View, which saturates after two iterations), whereas refining DA3 trades depth accuracy for pose accuracy (depth error from 30.6\% at $K{=}1$ to 36.1\% at $K{=}32$ due to outlier datasets).
These gains are measured within each looped model; \cref{tab:other_backbones} instead compares the looped models with separately trained single-pass models.

\section{Additional Ablations}
\label{sec:supp_ablation}

\cref{tab:supp_ablation} continues the ablation study of \cref{sec:ablation} (\cref{tab:loop3d_ablation}) with the same setup, default configuration and metrics.
It varies the training horizon and the training loss, and this section also details the replay-start and state-fusion ablations of \cref{tab:loop3d_ablation}.
We first detail the setup shared by all ablation models and the single-pass variants of \cref{tab:loop3d_ablation}.

\subsection{Setup and Variants}
\label{sec:supp_ablation_setup}
All ablation models (\cref{tab:loop3d_ablation,tab:other_backbones,tab:supp_ablation}) are post-trained from the same VGGT-$\Omega$ checkpoint as the final model, for 70K steps on one node with eight H200 GPUs.
They train on a fixed subset of the training data, with equal collection weights and uniform scene sampling, on 2--36 views per sample (uniformly), with up to 36 images per GPU and 100K--262K pixels per image (longest side 512).
They use its optimizer (\cref{sec:supp_training}) in float32 and a single warmup--stable--decay cycle: linear warmup to $3\cdot10^{-5}$ ($5\cdot10^{-6}$ for the patch embedding) over 3.5K steps, constant until step 56K, and linear decay to $10^{-6}$ at step 70K.
The iterative ablation models are evaluated with the latent-change stopping rule of the final model (\cref{sec:adaptive_stopping}; $\gamma{=}0.2$, $K_{\max}{=}32$), except for head-only replay (\cref{sec:supp_replay_start}), which uses a pose-agreement rule.

\paragraph{Single-pass variants.}
\emph{Base depth} fine-tunes the pretrained 24-layer aggregator as a single pass with the same data and schedule.
The deeper networks (block \emph{Single pass, fixed depth} of \cref{tab:loop3d_ablation}) have $m{\in}\{2,4\}$ times as many aggregator layers, each initialized from a pretrained layer and with its own weights, so they have $m$ times the aggregator parameters.
\emph{Stacked} places $m$ copies of the whole pretrained aggregator one after another (layers $0,\ldots,23,0,\ldots,23,\ldots$), and \emph{interleaved} repeats every pretrained layer $m$ times in place ($0,0,1,1,\ldots$ for $m{=}2$); the heads read their intermediate activations from the last copy of the corresponding layer.
Both are trained and evaluated as a single pass.
\emph{Shared weights} applies the pretrained 24-layer aggregator four times in sequence, each pass on the output of the previous one without re-injecting the image tokens; it backpropagates through all four passes and is trained and evaluated at this depth.

\paragraph{Training cost.}
The memory and time overheads of the training schedules (\cref{sec:ablation}) are relative to single-pass training of the same model (\emph{base depth}) on the same data and hardware.
Training time is the accumulated active training time of all 70K steps: 46.4\,h for the single pass, 49.0\,h ($+5.7\%$) for random-depth detached training, and 62.5\,h ($+34.7\%$) for full unrolling.

\subsection{Training Horizon}
\label{sec:supp_training_horizon}
Models trained with only two or three iterations do not extrapolate: they peak after four to eight test-time iterations and degrade when run longer.
Four training iterations suffice for refinement that remains stable up to 32 test-time iterations, eight times the training horizon, and a horizon of five brings no further gain.
Better-trained refiners also converge sooner: the default configuration meets the stopping criterion on 74\% of samples, the $K_\mathrm{train}{\le}3$ variants and the deep-detached variant of the main paper on 67--70\%, which raises their compute to 13.8--14.6 passes.

\subsection{Replay Starting Point}
\label{sec:supp_replay_start}
A replay start $s$ runs aggregator layers $0,\ldots,s{-}1$ once and repeats only layers $s,\ldots,23$ in every iteration (\cref{tab:loop3d_ablation}, block \emph{Replay start}); the linear fusion (\cref{eq:supp_fusion_linear}) then takes the prefix output at layer $s$ and $X$ as additional inputs.
For a fair comparison, every variant replays at most 96 layers per training sample and backpropagates through at most 24: full replay uses 0--3 detached iterations and 1 with gradients, replay from layer 12 uses 0--6 and 1--2, and replay from layer 23 uses 0--72 and 1--24.
Head-only replay stops once the poses of two consecutive iterations agree to an AUC@5 above 99.5 ($K_{\max}{=}32$); all other variants use the latent-change rule (\cref{sec:supp_ablation_setup}).

Replaying from mid-network nearly matches full replay (67.5 vs.\ 68.0 AUC@5, \cref{tab:supp_replay_start})
whereas replaying only the last layer or the heads stays at single-pass accuracy.
Against the aggregator compute of the whole trajectory, $(s+K(24-s))/24$ passes for $K$ iterations (\cref{fig:supp_replay_start}, bottom), replay from layer 12 tracks full replay.
This agrees with the analysis of why looping is needed (\cref{sec:analysis}): once the looped block has enough capacity, the compute depth that pose estimation needs is determined by the underlying view graph.

\begin{table}[t]
\centering
\caption{\textbf{Refinement by replay start.} AUC@5 at fixed $K$ and with adaptive stopping, share of samples that meet the stopping criterion, and mean / median stop iteration. Shaded (\colorbox{tabfirst}{first}): best fixed $K$.}
\label{tab:supp_replay_start}
\setlength{\tabcolsep}{3pt}
\resizebox{\columnwidth}{!}{%
\begin{tabular}{@{}lcccccc|c|cc@{}}
\toprule
& \multicolumn{6}{c|}{\textbf{AUC@5 at $K$} $\uparrow$} & & \multicolumn{2}{c}{\textbf{Stopping}} \\
\textbf{Replay start} & 1 & 2 & 4 & 8 & 16 & 32 & \textbf{Adaptive} & Met & $K$ mean / med. \\
\midrule
Layer 0 (default) & 58.7 & 65.2 & 67.6 & \cellcolor{tabfirst}67.9 & 67.8 & 67.7 & 68.0 & 73.6\% & 12.8 / 6 \\
Layer 12 & 56.1 & 63.2 & 66.7 & 67.5 & 67.6 & \cellcolor{tabfirst}67.8 & 67.5 & 74.0\% & 12.9 / 6 \\
Layer 23 & 56.9 & 59.3 & \cellcolor{tabfirst}59.5 & \cellcolor{tabfirst}59.5 & \cellcolor{tabfirst}59.5 & \cellcolor{tabfirst}59.5 & 59.5 & 97.8\% & 4.3 / 3 \\
Heads only & \cellcolor{tabfirst}59.5 & 59.4 & 59.4 & 59.4 & 59.4 & 59.4 & 59.4 & 100\% & 2.4 / 2 \\
\bottomrule
\end{tabular}%
}
\end{table}

\subsection{State Fusion Functions}
\label{sec:supp_fusion}
All fusion functions map the fixed image tokens $X$ and the previous latent state $Z\coloneqq Z^{(k-1)}$ to the aggregator input $A\coloneqq A^{(k)}$, token by token unless stated otherwise, and are initialized so that the first post-training step reproduces the pretrained model, $A\approx X$ (\cref{tab:loop3d_ablation}, block \emph{State fusion}).
Below, $d{=}1024$ is the token dimension, $\mathrm{LN}$ a layer normalization without learned affine parameters, $[\cdot\,;\cdot]$ concatenation along channels, $\odot$ the channel-wise product, and $\phi$ the SiLU activation; hidden layers have $4d$ channels.

\paragraph{Linear (default).}
The fusion of \cref{sec:recurrent_update} is a token-wise linear map,
\begin{equation}
    A = W_X X + W_Z Z + b,
    \label{eq:supp_fusion_linear}
\end{equation}
initialized with $W_X{=}I_d$, $W_Z{=}0$, and $b{=}0$.

\paragraph{Scalar gate.}
A two-layer network predicts one gate per token, which interpolates between the image tokens and the state:
\begin{equation}
\begin{aligned}
    h &= \phi\bigl(W_1\,[\mathrm{LN}(X);\,\mathrm{LN}(Z)]\bigr), \\
    g &= \sigma\bigl(w^\top h + c\bigr) \in (0,1), \\
    A &= (1-g)\,X + g\,Z.
\end{aligned}
\label{eq:supp_fusion_gate}
\end{equation}
With $w{=}0$ and $c{=}\operatorname{logit}(0.01)$ at initialization, the state contributes 1\% at first.

\paragraph{Bounded gated mixture.}
The same network instead predicts three channel-wise coefficient vectors, which scale the two inputs and add a bias:
\begin{equation}
\begin{aligned}
    [\alpha;\,\beta;\,\gamma] &= W_2\,h, \qquad \alpha,\beta,\gamma\in\mathbb{R}^{d}, \\
    A &= (1+\tanh\alpha)\odot X + \tanh\beta\odot Z + 0.1\tanh\gamma.
\end{aligned}
\label{eq:supp_fusion_mixture}
\end{equation}
The scales are bounded to $(0,2)$ for the image tokens and to $(-1,1)$ for the state, and the bias to $(-0.1,0.1)$; with $W_2{=}0$ at initialization, $A{=}X$.

\paragraph{Cross-attention.}
Within each frame, the image tokens query the latent state of the same frame, followed by a feed-forward block:
\begin{equation}
\begin{aligned}
    Q &= \mathrm{LN}(X)\,W_Q, \qquad [K;\,V] = \mathrm{LN}(Z)\,[W_K,\,W_V], \\
    A' &= X + W_O\,\mathrm{MHA}(Q, K, V), \\
    A &= A' + W_2\,\mathrm{GELU}\bigl(W_1\,\mathrm{LN}(A')\bigr).
\end{aligned}
\label{eq:supp_fusion_xattn}
\end{equation}
$\mathrm{MHA}$ is multi-head attention with 16 heads, per-head query and key normalization, and the aggregator's 2D rotary position embedding on the patch tokens; here, the layer normalizations have learned affine parameters.
The output projections $W_O$ and $W_2$ are zero-initialized, so $A{=}X$ at initialization.
Unlike the other functions, it mixes information across the tokens of a frame.

Simple linear state fusion outperforms all learned fusion mechanisms, and all fusion variants retain their accuracy at 32 iterations, eight times the training horizon.

\subsection{Training Loss}
\label{sec:supp_training_loss}
As an alternative, we train with the core objective of VGGT-$\Omega$~\cite{wang2026vggtomega}, reimplemented from its released training code; see the original paper for its exact form.
We use the predicted focal lengths from the first step on instead of the released intrinsics warm-up, and omit its track loss, for which our data provides no supervision.

Replacing our loss with the core loss of VGGT-$\Omega$ (with predicted intrinsics) lowers accuracy throughout: by 2.3 AUC@5 for the single pass and by 4.3 with refinement, with a larger drop at the strict threshold ($-5.5$ AUC@1) and a higher depth error (25.2 vs.\ 20.9).
The refinement dynamics are unchanged, however: the gain from the first iterate to adaptive stopping is similar (8.6 vs.\ 9.3 AUC@5), and accuracy saturates after about eight iterations with either loss.

\begin{table}[t]
\centering
\caption{\textbf{Additional ablations.} Continuation of \cref{tab:loop3d_ablation}; each block varies one design axis of the default. Colors as in \cref{tab:main}.}
\label{tab:supp_ablation}
\setlength{\tabcolsep}{3pt}
\resizebox{\columnwidth}{!}{%
\begin{tabular}{@{}lccccc|c|ccc@{}}
\toprule
& \multicolumn{3}{c}{\textbf{Pose AUC} $\uparrow$} & \multicolumn{2}{c|}{\textbf{Depth}} & \textbf{Compute} & \multicolumn{3}{c}{\textbf{AUC@5 at $K$} $\uparrow$} \\
\cmidrule(lr){2-4} \cmidrule(lr){5-6} \cmidrule(lr){7-7} \cmidrule(l){8-10}
\textbf{Method} & @1 & @5 & @30 & Err$\downarrow$ & Inl$\uparrow$ & Passes & 1 & 4 & 32 \\
\midrule
Default & \cellcolor{tabsecond}29.1 & \cellcolor{tabfirst}68.0 & \cellcolor{tabfirst}90.7 & 20.93 & \cellcolor{tabsecond}56.7 & 12.8 & 58.7 & 67.6 & 67.7 \\
\midrule
\multicolumn{10}{@{}l}{\textit{\underline{Max.\ training iterations} (default: $K_\mathrm{train}{=}4$)}} \\
\quad $K_\mathrm{train}{=}2$ & 25.8 & 65.5 & 90.0 & 21.80 & 53.7 & 13.8 & 60.0 & 66.3 & 63.2 \\
\quad $K_\mathrm{train}{=}3$ & 26.7 & 66.4 & 89.8 & \cellcolor{tabfirst}19.43 & 55.7 & 13.9 & 58.3 & 66.3 & 65.6 \\
\quad $K_\mathrm{train}{=}5$ & \cellcolor{tabfirst}29.2 & \cellcolor{tabsecond}67.9 & \cellcolor{tabsecond}90.5 & \cellcolor{tabsecond}20.48 & \cellcolor{tabfirst}57.3 & 12.8 & 58.4 & 67.3 & 67.8 \\
\addlinespace[2pt]
\multicolumn{10}{@{}l}{\textit{\underline{Training loss: VGGT-$\Omega$} (default: ours)}} \\
\quad Looped & 23.6 & 63.7 & 89.4 & 25.16 & 52.6 & 13.5 & 55.1 & 63.2 & 63.5 \\
\quad Single pass & 19.9 & 57.4 & 86.3 & 29.51 & 47.8 & 1.0 & \multicolumn{3}{c}{--} \\
\bottomrule
\end{tabular}%
}
\end{table}

\section{Recipe on Other Backbones}
\label{sec:supp_other_backbones}

This section details the D{\'e}j{\`a} View~\cite{burzio2026dejaview} and DA3~\cite{lin2025da3} variants of \cref{sec:other_models} (\cref{tab:other_backbones}).
Both start from the released weights, keep the backbone's own loss and input resolution, and otherwise follow the ablation setup (\cref{sec:supp_ablation_setup}): the same data, views, optimizer and schedule for 70K steps, and the same evaluation.
Their single-pass rows are trained in the same way without iterations.

\paragraph{D{\'e}j{\`a} View.}
D{\'e}j{\`a} View already solves recurrently, applying its shared block $k_\mathrm{inner}$ times with time conditioning and output gates.
We keep this solver unchanged as an inner loop and treat one complete solve as the block of our outer loop.
The fixed input $X$ is the solver input, \ie, the camera, register, and image tokens of every view before the first inner step, and $Z$ is the output of the previous complete solve.
Fusion therefore runs once between complete solves.
During training, $k_\mathrm{inner}$ is sampled from 8--16 per sample, and we keep the original D{\'e}j{\`a} View loss; the inputs have a longest side of 518 pixels with patch size 14.

\paragraph{DA3.}
DA3-Giant~1.1 has 40 alternating local and global blocks.
We compute blocks 0--12 once and insert its reference and source camera tokens once; the output of block 12 is the fixed input $X$, and every iteration replays blocks 13--39 (27 of 40), with $Z$ the final tokens of the previous replay.
As the DA3 training code is not released, we reimplement the five L1 terms of its objective~\cite{lin2025da3} (confidence-weighted depth, ray map, reprojected point map, camera encoding, and multiscale depth gradient) with ground truth expressed in the first camera and divided by the mean norm of its valid points, and a confidence regularization weight of 0.2, which the paper does not state.
The inputs have a longest side of 504 pixels with patch size 14.

\section{Effect of Training on Longer Image Sets}
\label{sec:supp_training_views}

\paper is post-trained in two stages, 70K steps on 2--36 views followed by 54K steps on 2--128 views (\cref{sec:main_results,sec:supp_training}).
To see how much the second stage contributes, and where, \cref{tab:supp_training_views} compares the final model with the stage~1 model (both evaluated at $K{=}4$).

The final model is better on every pose metric, and its relative gain grows with the number of views.
On TDX, AUC@1 improves by 5.8\% on 2--8 views but by 20.0\% on 73--128 views, and AUC@5 by 2.8\% and 8.2\%, respectively.
On long sequences the gains are larger still: on 513--1,024 frames, AUC@1 improves by 39.4\%, AUC@5 by 15.8\%, and the point-map inlier ratio by 18.7\%, compared with 12.3\%, 4.8\%, and 1.3\% on TDX as a whole (2--128 views).
On small image sets of 2--8 views, which both stages cover, the point maps are virtually unchanged and the poses improve only slightly, so the second stage mainly adds accuracy on the large image sets that only it trains on, and this benefit carries over to sequences far longer than its 128 training views.

Even so, most of the long-context accuracy is already present after stage~1.
Although it has never seen more than 36 views, the stage-1 model reaches 65.1 AUC@5 on 513--1,024 frames, above every feedforward baseline and COLMAP in \cref{tab:supp_long_context} (at most 48.5 and 60.3), while its AUC@1 of 29.4 remains below that of COLMAP (33.3, and 35.2 at full resolution).
Since the gain from the second stage grows with the number of views and extends far beyond its 128 training views, training on even larger image sets is a promising way to further improve \paper on large-scale inputs.

\begin{table*}[t]
\centering
\caption{\textbf{Effect of the second post-training stage.} The final model (2--128 training views) versus the stage-1 model (2--36 views), both with $K{=}4$, on TDX by view count and on the long-context bands; relative gain in \% of stage~1. The stage-1 model was not evaluated on longer sequences.}
\label{tab:supp_training_views}
\setlength{\tabcolsep}{4pt}
\resizebox{0.85\textwidth}{!}{%
\begin{tabular}{@{}lcccc|cccc|cccc@{}}
\toprule
& \multicolumn{4}{c|}{\textbf{Stage 1 (2--36 views)}} & \multicolumn{4}{c|}{\textbf{Final (2--128 views)}} & \multicolumn{4}{c}{\textbf{Relative gain (\%)}} \\
\textbf{Evaluation set} & @1 & @5 & @30 & Pt Inl & @1 & @5 & @30 & Pt Inl & @1 & @5 & @30 & Pt Inl \\
\midrule
TDX, 2--8 views & 36.4 & 71.3 & 90.7 & 59.6 & 38.5 & 73.3 & 93.0 & 59.2 & +5.8 & +2.8 & +2.4 & -0.6 \\
TDX, 9--36 views & 39.1 & 76.0 & 91.8 & 65.7 & 44.1 & 79.3 & 94.3 & 66.0 & +12.8 & +4.3 & +2.7 & +0.5 \\
TDX, 37--72 views & 39.0 & 75.8 & 91.2 & 63.7 & 45.2 & 80.5 & 94.9 & 65.5 & +16.0 & +6.3 & +4.0 & +2.9 \\
TDX, 73--128 views & 36.9 & 74.8 & 90.9 & 69.7 & 44.3 & 80.9 & 95.1 & 73.2 & +20.0 & +8.2 & +4.7 & +5.0 \\
\addlinespace[2pt]
TDX, all (2--128 views) & 38.0 & 74.3 & 91.4 & 63.5 & 42.6 & 77.8 & 94.2 & 64.3 & +12.3 & +4.8 & +3.0 & +1.3 \\
\midrule
Long context, 2--512 frames & 35.4 & 73.9 & 90.1 & 61.8 & 46.2 & 80.8 & 93.9 & 67.0 & +30.5 & +9.4 & +4.2 & +8.4 \\
Long context, 513--1,024 frames & 29.4 & 65.1 & 83.1 & 62.2 & 41.0 & 75.3 & 89.9 & 73.8 & +39.4 & +15.8 & +8.2 & +18.7 \\
\bottomrule
\end{tabular}%
}
\end{table*}

\section{Controlled Study Details}
\label{sec:supp_controlled}

This section details the controlled study of \cref{sec:depth_vs_diameter}.
We ask how many transformer layers are needed to pose the views of a scene as a function of its covisibility graph.
A view that does not overlap the reference can only be posed by composing relative poses along a path of overlapping views, \eg, $R_0^\top R_3 = (R_0^\top R_1)(R_1^\top R_2)(R_2^\top R_3)$, so a model must propagate poses from the reference through the view graph.
We measure how far it does so by the radius it poses around the reference, \ie, the largest $r$ such that all views within $r$ hops of the reference, \ie, steps between overlapping views, are posed correctly.
In principle, $1+\log_2 r$ layers suffice to pose a radius $r$, since pointer doubling composes paths of length $2^{\ell}$ after $\ell$ layers, and under a standard conjecture from parallel computation, $\Omega(\log r)$ layers are also necessary~\cite{sanford2024transformers}.
    
\begin{figure*}[t]
    \centering
    \includegraphics[width=\textwidth]{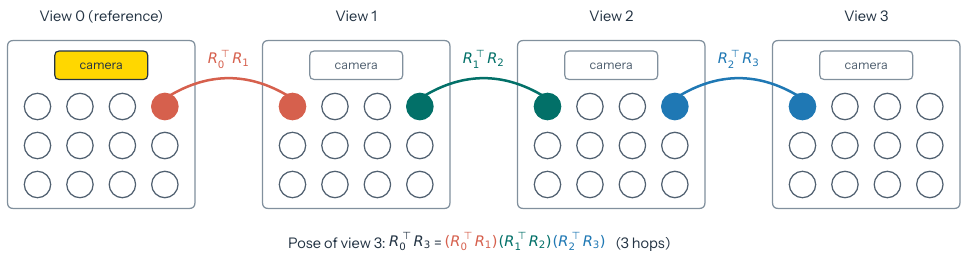}
    \caption{
        \textbf{Controlled setup.} Four views of a ring, each 12 patch tokens and a camera token. Overlapping views share a landmark patch (same colour) that stores their relative rotation; open patches are clutter. Each camera token predicts its rotation relative to the reference (gold), so posing view 3 requires composing rotations along the ring.
    }
    \label{fig:supp_toy_setup}
\end{figure*}

\begin{figure*}[t]
    \centering
    \includegraphics[width=\textwidth]{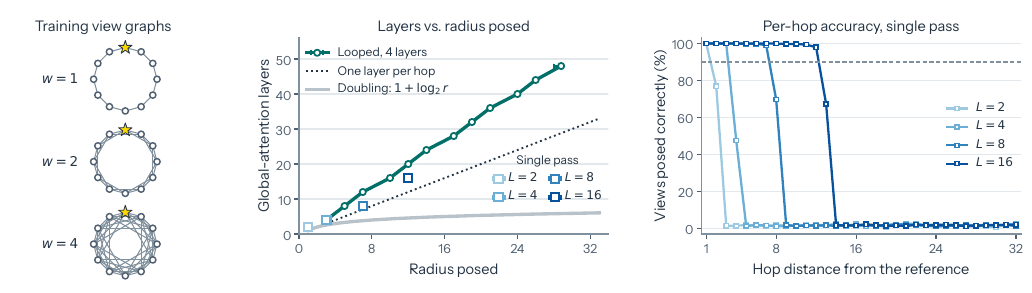}
    \caption{
        \textbf{Controlled study.} Left: training rings (12 views shown), each view overlapping its $w$ nearest views per side. Middle: global-attention layers versus the radius posed on radius-32 rings, for single-pass models with $L$ layers and our looped 4-layer model (one marker per loop; bars: range over five test sets); dotted: one layer per hop; gray: pointer doubling. Right: per-hop accuracy of the single-pass models.
    }
    \label{fig:supp_controlled}
\end{figure*}

\paragraph{Setup.}
To isolate this question from image matching, we use a miniature VGGT without pixels.
Each view has 12 patch tokens and one camera token, from which a linear head predicts its rotation relative to the reference, whose camera token carries a learned embedding; views have no index or order.
Every pair of overlapping views shares one landmark, a patch with the same random 32-dimensional descriptor in both views that also encodes their relative rotation, while all remaining patches are unmatched clutter (\cref{fig:supp_toy_setup}).
Rotations are drawn from the 60-element icosahedral group, so each prediction is either exactly correct or clearly wrong.
The model alternates frame and global attention as in VGGT, and only global-attention layers move information between views.
Training graphs are rings of 3--65 views with the reference on the ring, in which every view overlaps the $w\in\{1,2,3,4\}$ nearest views on each side, resampled at every step (\cref{fig:supp_controlled}, left); for $w{=}1$, they cover every radius up to 32.
Single-pass models with $L\in\{2,4,8,16\}$ global-attention layers (width 256, 8 heads, 3.3M to 25.4M parameters) are trained for 100k steps with AdamW, a cosine schedule, and a peak learning rate of $5\cdot 10^{-4}$.
The looped model starts from the single-pass model with $L{=}4$, adds the zero-initialized fusion of our recipe, and is post-trained for 45k steps with a peak learning rate of $10^{-3}$, $K\in\{1,\ldots,8\}$ loops sampled per step, and a loss on the last loop.
As the toy model is small, we backpropagate through all loops, the full-unrolling variant of \cref{tab:loop3d_ablation} that our main model avoids to save memory.

\paragraph{Measurement.}
We test on five independent test sets of 512 rings of 65 views with $w{=}1$, \ie, with views up to 32 hops from the reference, from the training distribution, and all models also on rings of radius 64, twice the training radius.
The radius posed is the largest $r$ such that every hop $1,\ldots,r$ is posed correctly in at least 90\% of the rings; for the looped model, we record it after every loop.

\paragraph{Results.}
A single pass with $L$ global-attention layers poses a radius of at most one hop per layer: 1, 3, 7, and 12 for $L=2,4,8,16$ (\cref{fig:supp_controlled}, middle), although every test ring belongs to its training distribution.
Every hop within this radius is posed correctly in at least 98\% of the rings, whereas the next hop is posed correctly in at most 77\% and accuracy decays to chance beyond it (\cref{fig:supp_controlled}, right): the models learn the task but do not propagate poses any further, whereas pointer doubling would cover a radius of $2^{L-1}$, \eg, 128 instead of 7 with $L{=}8$.
The looped model extends the radius linearly, by about 2.4 hops per loop, and poses the whole ring of radius 32 after 13 loops and of radius 64 after 26--27 loops (\cref{fig:analysis_a}), with a quarter of the parameters of the single-pass model with 16 layers.

\paragraph{Implications.}
This does not contradict theory: $\Omega(\log r)$ is a lower bound, and reaching it requires a specific doubling algorithm that training does not find.
Instead, trained models propagate pose information locally, about one hop per global-attention layer, so a network of fixed depth covers only a bounded radius, harder view graphs require proportionally more layers, and looping provides them by reusing the same weights.
The study is a controlled toy setting in which pairwise relations are given and models are small, and its linear scaling describes what these models learn rather than a theorem.

\section{Real-Scene Analysis Details}
\label{sec:supp_real_scene}

This section details the real-scene analysis of \cref{sec:difficulty} (\cref{fig:analysis_b,fig:analysis_c,fig:analysis_d,fig:analysis_e}).

\paragraph{View-graph radius and density.}
The view graph of an image set has its distinct views as vertices, a repeated view of a loop counting once, and an edge between two views whose covisibility (\cref{sec:supp_training}) is at least 0.1.
Its radius is the smallest eccentricity of a view in hops, \ie, the number of hops within which the most central view reaches all others, and its density is the number of edges divided by the $\binom{N}{2}$ view pairs.
A fully covisible image set thus has radius 1 and density 1.

\paragraph{Samples.}
We use the TDX image sets with at least five views whose view graph is connected, excluding sets with static cameras and the excluded sets of \cref{sec:supp_benchmark}.
To separate the effect of the view graph from that of the dataset and the number of views, each sample's iterations needed are compared with the mean of its group of image sets with the same dataset, ordering, and number of views, and its pose accuracy with the mean of its dataset; groups whose samples all fall into one bin are left out.
We therefore leave out DTU and OmniWorld-Game: almost all of their image sets have a single radius (radius 1 in 100\% and 92\% of them), so after this normalization they would contribute no meaningful information on the effect of the view graph, while making up about a third of all samples.
This leaves 92{,}261 image sets from 21 datasets for the iterations-needed bars and 92{,}354 common image sets solved by every method for the pose-accuracy curves.

\paragraph{Iterations needed.}
\paper is run once on every image set for 32 iterations, and its cameras are decoded after every iteration.
The iterations needed are the smallest $K$ whose similarity-aligned ATE (\cref{sec:supp_benchmark}) is within $\max(0.05\,e^\ast, 0.001)$ of the best ATE $e^\ast$ over $K{=}1,\ldots,32$.
A bar shows the mean within-group deviation of its bin, offset so that the first bin shows its mean $K$; error bars are 95\% confidence intervals.

\paragraph{Pose accuracy.}
The curves show AUC@5 on the image sets that every method solves, as the mean within-dataset deviation per bin plus the method's overall mean; bins with fewer than 20 samples are left empty.
\paper with adaptive stopping is scored at its stopping iteration and \paper with $K{=}1$ at the first iteration of the same run.
VGGT-$\Omega$, COLMAP, and GLOMAP are the TDX results of \cref{sec:supp_main_results} on the same image sets, using full-resolution images with FlexGlue matching and AnyCalib intrinsics for COLMAP and GLOMAP.
For EuRoC, all methods are scored against the corrected Vicon ground truth.

\section{Solver Behaviour and Cost}
\label{sec:supp_solver_behaviour}

\cref{tab:solver_behaviour} complements the paradigm comparison of \cref{sec:paradigms}.
Both looped solvers remain stable when run for 256 instead of 32 steps.
When the state is perturbed with noise or partially reset, \paper recovers within 2--5 steps, 3--5$\times$ fewer steps than Solv3R, which is in turn about 11$\times$ cheaper per step (0.38\,s vs.\ 4.2\,s at 100 views), with about a tenth of the parameters.

\begin{table}[t]
\centering
\caption{\textbf{Solver behaviour and cost}, with stability and recovery on four sessions; recovered: within 2 AUC@5 of the state after 32 steps. $^a$1 of 12 perturbations not recovered within 32 calls. $^b$Includes scoring.}
\label{tab:solver_behaviour}
\setlength{\tabcolsep}{4pt}
\resizebox{\columnwidth}{!}{%
\begin{tabular}{@{}lcc@{}}
\toprule
& Solv3R~\cite{kwak2026solv3r} & \textbf{\paper} \\
\midrule
Parameters & 117M & 1.15B \\
$\Delta$AUC@5, 32$\rightarrow$256 steps & $+$0.2 & $-$0.1 \\
Steps to recover, state noise & 8--27$^a$ & \cellcolor{tabfirst}2--5 \\
Steps to recover, 25--50\% reset & 6--17 & \cellcolor{tabfirst}2--3 \\
Merges solved reconstructions & join only & \cellcolor{tabfirst}yes \\
Time / step, 100 views (A100) & \cellcolor{tabfirst}0.38\,s & 4.2\,s \\
Peak memory, 100 views & \cellcolor{tabfirst}3.5\,GB & 18.4\,GB$^b$ \\
\bottomrule
\end{tabular}%
}
\end{table}

\section{Extended Main Results}
\label{sec:supp_main_results}

\Cref{tab:main} reports the full TDX and long-context comparisons across all evaluated baselines; this section details the evaluation setup, breaks TDX down by view count (\cref{tab:supp_tdx_bands}), and adds full-collection averages across the 11 datasets whose scenes all have at most 2{,}048 frames (\cref{tab:supp_long_context}).
All methods are evaluated on exactly the same samples.

\paragraph{Baselines.}
All methods run with batch size one and at the floating-point precision of their official evaluation code.
Each receives the frozen views at its own input size: for every dataset, the images are resized to the preset nearest the dataset's dominant aspect ratio, and their native resolution.
COLMAP and GLOMAP use FlexGlue~\cite{lindenberger2026flexglue} matching and AnyCalib~\cite{tiradogarin2025anycalib} intrinsics.
Like the learned methods, they receive the images at the benchmark input size (longest side 518 pixels); the \emph{full resolution} rows instead pass the images at their original resolution, which COLMAP's feature extraction then downscales by its default settings, to at most 1{,}200 pixels for FlexGlue.
At full resolution, both pipelines gain about 3 AUC@1 on TDX (COLMAP 31.3 to 34.5, GLOMAP 35.3 to 38.3) and about 5 AUC@1 on the 2--512-frame band and the full collections, at 12--15\,s more runtime per TDX image set, and remain behind \paper in every pose column.
VGGT-$\Omega$~\cite{wang2026vggtomega} denotes the retrained 416-pixel checkpoint that the authors' reproduction guide designates as the benchmarking reference, run at about $(416/16)^2$ patches per image; \paper is initialized from this checkpoint.
VGGT-$\Omega$ (orig.\ release) is the originally released checkpoint, run at 512 pixels; its training data may overlap with the test data, so it is listed for reference and not ranked, \eg, it reaches 49.1\% depth inliers in \cref{tab:main}.
On TDX, every method receives all views of a sample at once.
Long context uses the full-scene benchmark scenes of each dataset, which can differ slightly from its TDX scenes.
The 2--512-frame band covers the same 23 datasets as TDX.
For SMERF, it evaluates both the full captures and the four test splits of MP-SfM~\cite{pataki2025mpsfm} (minimal, low, medium, and high), which are subsets of the same captures; each split is averaged as its own entry (\cref{sec:supp_tdx_per_dataset}), so the band averages 27 entries, five of them from SMERF.
The 513--1{,}024- and 1{,}025--2{,}048-frame bands average the 16 and 15 TDX datasets with longer scenes.
For the long-context bands, each method has a per-dataset frame cap, the largest frame count whose evaluation fits on the GPU; a sample above the cap counts as a failure and is scored with the worst value of each metric, and an average that includes such a failure is not reported (\emph{Scoring}); \cref{tab:supp_lc_coverage} lists the samples within the caps.
A band holds every scene with at least as many frames as its lower bound: a scene within the band is used whole, and a longer scene is subsampled to the band's maximum along its covisibility graph: within the largest covisibility component, frames are added greedily until every frame of the component is covisible with at least five selected frames, the remaining budget goes to the frames with the fewest selected neighbors, and the frames are presented in time order.
A longer scene whose largest covisibility component has fewer frames than the band's maximum cannot be subsampled and drops out of the band; this removes 34, 8, and 1 CroCoDL sessions from the three bands.
A fragmented scene can therefore be missing from a band while it is used whole in the next one; this is why CroCoDL, with many fragmented sessions, has fewer sequences in the 2--512-frame band than in the 513--1{,}024-frame band (30 vs.\ 45).

\paragraph{Scoring.}
Depth and point-map metrics, including the long-context point-map inlier ratio, are computed on the 12 datasets with dense ground truth.
In the long-context bands, a method is not reported (--) if it runs out of memory or exceeds its frame limit on any sample of the band.
The SfM pipelines can leave views unregistered: we score only their largest reconstructed model and treat every view outside it as a failure.
Each image pair that contains such a view counts as failed at every AUC threshold, the ATE alignment is fitted to the registered views only, and each unregistered view enters the ATE with an error of one ground-truth normalization unit and the ray error with 180$^\circ$.
On TDX, COLMAP, GLOMAP, and GLUEMAP leave 7.9\%, 1.7\%, and 0.1\% of all views unregistered and register no view on 0.5\%, 0.5\%, and 0.2\% of the image sets, which are then scored as entirely unregistered; in the three long-context bands, they leave 4.3/3.1/5.9\%, 0.9/0.7/1.2\%, and 0.2/0.5/4.1\% of the views unregistered.
The BA rows keep a camera for every view.
VGGT-$\Omega$ + BA and \paper + BA refine the predicted cameras with COLMAP bundle adjustment (BA), with focal-length refinement for VGGT-$\Omega$ and without it for \paper, the variant that is better on TDX for each model; their rays come from the refined pinhole cameras, and they predict no depth or point maps.

Among the \paper variants in \cref{tab:main}, adaptive stopping is the best overall: it is ahead of every fixed number of iterations at every pose threshold (43.1 / 78.3 / 94.5 AUC@1/5/30), in ATE (1.76) and ray error (0.50), and in the depth and point-map inlier ratios (66.8 and 64.9), and is within 0.4 of the best fixed $K$ in the depth and point-map relative errors ($K{=}4$), the only columns where a fixed $K$ is ahead.
It thus outperforms both fixed-$K$ variants ($K{=}4$ and $K{=}32$) while running only 7.5 iterations on average (median 4; 91\% of the image sets meet the stopping criterion before $K_{\max}{=}32$).

\cref{tab:supp_tdx_bands} breaks the TDX results down into four view-count bands.
The feedforward baselines degrade on larger image sets (VGGT-$\Omega$: 26.8 to 16.5 AUC@1 from 2--8 to 73--128 views), whereas \paper improves from 38.6 to 45.0 AUC@1 and is best in every pose and point-map column across all four bands.

\begin{table*}[t]
\centering
\caption{\textbf{TDX benchmark by view count.} Pose AUC and point-map inlier ratio ($\times100$) in four bands of 23, 23, 22, and 18 datasets. Rows and colors as in \cref{tab:main}.}
\label{tab:supp_tdx_bands}
\setlength{\tabcolsep}{4pt}
\resizebox{\textwidth}{!}{%
\begin{tabular}{@{}lcccc|cccc|cccc|cccc@{}}
\toprule
& \multicolumn{4}{c|}{\textbf{2--8 views}} & \multicolumn{4}{c|}{\textbf{9--36 views}} & \multicolumn{4}{c|}{\textbf{37--72 views}} & \multicolumn{4}{c}{\textbf{73--128 views}} \\
\textbf{Method} & @1 $\uparrow$ & @5 $\uparrow$ & @30 $\uparrow$ & Pt Inl $\uparrow$ & @1 $\uparrow$ & @5 $\uparrow$ & @30 $\uparrow$ & Pt Inl $\uparrow$ & @1 $\uparrow$ & @5 $\uparrow$ & @30 $\uparrow$ & Pt Inl $\uparrow$ & @1 $\uparrow$ & @5 $\uparrow$ & @30 $\uparrow$ & Pt Inl $\uparrow$ \\
\midrule
COLMAP~\cite{schonberger2016sfm} & 24.2 & 43.8 & 60.0 & -- & 33.2 & 60.3 & 73.8 & -- & 34.6 & 63.1 & 76.7 & -- & 34.7 & 65.9 & 80.7 & -- \\
COLMAP (full res.)~\cite{schonberger2016sfm} & 27.0 & 46.5 & 62.0 & -- & 36.4 & 61.3 & 73.6 & -- & 37.5 & 64.3 & 76.9 & -- & \cellcolor{tabsecond}37.2 & 67.7 & 81.8 & -- \\
GLOMAP~\cite{pan2024glomap} & 29.6 & 56.9 & 77.9 & -- & 38.1 & 69.2 & 85.0 & -- & 37.3 & 68.9 & 84.3 & -- & 33.8 & 67.6 & 84.1 & -- \\
GLOMAP (full res.)~\cite{pan2024glomap} & \cellcolor{tabsecond}32.4 & 58.9 & 78.9 & -- & \cellcolor{tabsecond}41.2 & \cellcolor{tabsecond}70.4 & 85.2 & -- & \cellcolor{tabsecond}40.2 & \cellcolor{tabsecond}69.7 & 84.3 & -- & 36.5 & \cellcolor{tabsecond}68.1 & 83.7 & -- \\
GLUEMAP~\cite{pan2026gluemap} & 25.4 & 53.9 & 80.3 & -- & 26.4 & 60.8 & 83.3 & -- & 27.6 & 62.7 & 83.9 & -- & 26.1 & 62.0 & 83.3 & -- \\
\midrule
HorizonStream~\cite{cheng2026horizonstream} & 14.0 & 36.6 & 70.4 & 25.4 & 4.8 & 23.1 & 57.2 & 14.9 & 3.7 & 18.6 & 50.6 & 11.6 & 2.7 & 16.5 & 45.1 & 12.3 \\
MapAnything~\cite{keetha2026mapanything} & 14.8 & 37.2 & 75.0 & 20.9 & 7.4 & 33.0 & 71.6 & 18.2 & 7.0 & 32.2 & 69.8 & 17.4 & 5.8 & 31.2 & 67.9 & 21.1 \\
LingBot-Map~\cite{chen2026lingbotmap} & 15.3 & 37.5 & 74.5 & 20.9 & 7.9 & 35.6 & 72.6 & 19.3 & 7.7 & 35.5 & 71.6 & 17.9 & 6.6 & 33.6 & 69.4 & 18.4 \\
LingBot-Map 2~\cite{chen2026lingbotmapv2} & 18.0 & 44.5 & 79.6 & 24.7 & 11.0 & 43.4 & 78.3 & 26.5 & 10.7 & 42.4 & 77.0 & 24.5 & 9.5 & 40.1 & 74.4 & 24.1 \\
MUSt3R~\cite{cabon2025must3r} & 15.2 & 38.3 & 75.1 & 24.1 & 8.2 & 39.1 & 75.6 & 28.6 & 7.8 & 38.9 & 74.4 & 28.1 & 7.2 & 37.4 & 72.1 & 31.6 \\
VGGT~\cite{wang2025vggt} & 20.5 & 45.8 & 78.3 & 27.8 & 12.7 & 39.5 & 71.7 & 27.3 & 12.0 & 37.5 & 68.1 & 26.5 & 8.1 & 31.1 & 63.2 & 22.6 \\
Uni3D~\cite{hu2026uni3d} & 15.1 & 43.5 & 79.2 & 33.1 & 7.5 & 42.2 & 79.3 & 37.0 & 6.0 & 38.1 & 75.4 & 34.3 & 4.6 & 33.0 & 70.5 & 33.1 \\
AMB3R~\cite{wang2025amb3r} & 19.1 & 45.9 & 80.0 & 31.9 & 11.2 & 40.7 & 74.3 & 30.7 & 10.5 & 38.7 & 71.2 & 29.2 & 6.9 & 32.2 & 65.9 & 24.7 \\
VGGT-$\mu$~\cite{dillen2026vggtmu} & 16.8 & 43.3 & 75.9 & -- & 11.8 & 43.9 & 74.0 & -- & 11.6 & 43.5 & 72.7 & -- & 11.0 & 42.3 & 69.5 & -- \\
Flow3r~\cite{cong2026flow3r} & 19.1 & 47.9 & 81.9 & 31.1 & 12.3 & 47.5 & 80.0 & 34.5 & 11.9 & 46.4 & 78.1 & 33.4 & 10.1 & 42.4 & 74.4 & 31.5 \\
$\pi^3$~\cite{wang2025pi3} & 20.3 & 49.4 & 82.0 & 33.6 & 15.1 & 49.9 & 80.2 & 38.5 & 14.6 & 48.9 & 78.6 & 38.5 & 12.7 & 45.1 & 75.2 & 38.1 \\
$\pi^3$X~\cite{wang2025pi3} & 21.5 & 51.7 & 82.9 & \cellcolor{tabsecond}35.6 & 16.7 & 52.0 & 80.8 & 39.7 & 16.1 & 51.0 & 79.0 & 38.3 & 14.1 & 47.3 & 75.7 & 37.8 \\
$\pi^4$~\cite{wang2026pi4} & 21.5 & 54.5 & \cellcolor{tabsecond}86.2 & 32.8 & 19.9 & 61.2 & \cellcolor{tabsecond}88.1 & \cellcolor{tabsecond}45.3 & 20.2 & 61.9 & \cellcolor{tabsecond}88.1 & \cellcolor{tabsecond}45.3 & 18.6 & 60.9 & \cellcolor{tabsecond}87.5 & \cellcolor{tabsecond}48.6 \\
D{\'e}j{\`a} View~\cite{burzio2026dejaview} & 23.0 & 54.9 & 83.5 & 34.1 & 18.0 & 54.3 & 81.7 & 40.7 & 17.6 & 53.1 & 80.7 & 38.6 & 14.8 & 48.5 & 77.9 & 38.4 \\
DA3~\cite{lin2025da3} & 24.7 & 56.7 & 84.1 & 33.7 & 18.8 & 53.8 & 81.3 & 34.4 & 17.7 & 52.2 & 79.7 & 31.7 & 14.3 & 46.3 & 75.0 & 28.6 \\
DA3-Nested~\cite{lin2025da3} & 24.8 & 56.9 & 84.1 & 33.3 & 18.9 & 54.4 & 81.7 & 33.4 & 17.9 & 52.6 & 79.7 & 30.7 & 14.2 & 46.2 & 75.1 & 28.1 \\
ARROW~\cite{fradlin2026arrow} & 25.4 & \cellcolor{tabsecond}59.8 & 86.1 & -- & 19.6 & 58.6 & 83.9 & -- & 18.2 & 55.9 & 81.6 & -- & 15.0 & 50.7 & 76.7 & -- \\
Solv3R~\cite{kwak2026solv3r} & 23.7 & 56.4 & 84.3 & 34.5 & 19.4 & 57.5 & 83.7 & 41.8 & 19.1 & 56.6 & 82.9 & 40.5 & 16.7 & 52.2 & 80.2 & 40.6 \\
\textcolor{gray}{VGGT-$\Omega$ (orig.\ release)~\cite{wang2026vggtomega}} & \textcolor{gray}{21.2} & \textcolor{gray}{52.1} & \textcolor{gray}{84.3} & \textcolor{gray}{36.8} & \textcolor{gray}{14.3} & \textcolor{gray}{51.3} & \textcolor{gray}{82.9} & \textcolor{gray}{39.5} & \textcolor{gray}{13.5} & \textcolor{gray}{49.4} & \textcolor{gray}{81.0} & \textcolor{gray}{36.9} & \textcolor{gray}{10.4} & \textcolor{gray}{44.2} & \textcolor{gray}{77.2} & \textcolor{gray}{35.0} \\
VGGT-$\Omega$~\cite{wang2026vggtomega} & 26.8 & 58.8 & 86.0 & 33.1 & 21.9 & 57.5 & 84.0 & 39.5 & 20.8 & 56.2 & 82.5 & 36.6 & 16.5 & 51.4 & 79.3 & 34.2 \\
VGGT-$\Omega$ + BA & 29.0 & 57.4 & 81.8 & -- & 29.4 & 63.9 & 85.6 & -- & 28.0 & 63.0 & 84.6 & -- & 23.4 & 58.4 & 81.6 & -- \\
\midrule
\textcolor{gray}{\textbf{\paper} ($K{=}1$)} & \textcolor{gray}{30.8} & \textcolor{gray}{66.7} & \textcolor{gray}{90.7} & \textcolor{gray}{54.7} & \textcolor{gray}{31.7} & \textcolor{gray}{70.4} & \textcolor{gray}{91.1} & \textcolor{gray}{59.8} & \textcolor{gray}{32.0} & \textcolor{gray}{70.3} & \textcolor{gray}{90.8} & \textcolor{gray}{57.9} & \textcolor{gray}{30.5} & \textcolor{gray}{69.5} & \textcolor{gray}{90.6} & \textcolor{gray}{62.1} \\
\textcolor{gray}{\textbf{\paper} ($K{=}4$)} & \textcolor{gray}{38.5} & \textcolor{gray}{73.3} & \textcolor{gray}{93.0} & \textcolor{gray}{59.2} & \textcolor{gray}{44.1} & \textcolor{gray}{79.3} & \textcolor{gray}{94.3} & \textcolor{gray}{66.0} & \textcolor{gray}{45.2} & \textcolor{gray}{80.5} & \textcolor{gray}{94.9} & \textcolor{gray}{65.5} & \textcolor{gray}{44.3} & \textcolor{gray}{80.9} & \textcolor{gray}{95.1} & \textcolor{gray}{73.2} \\
\textcolor{gray}{\textbf{\paper} ($K{=}32$)} & \textcolor{gray}{38.4} & \textcolor{gray}{72.9} & \textcolor{gray}{92.9} & \textcolor{gray}{57.1} & \textcolor{gray}{44.2} & \textcolor{gray}{79.7} & \textcolor{gray}{94.6} & \textcolor{gray}{67.3} & \textcolor{gray}{45.4} & \textcolor{gray}{81.1} & \textcolor{gray}{95.1} & \textcolor{gray}{66.6} & \textcolor{gray}{44.3} & \textcolor{gray}{81.3} & \textcolor{gray}{95.4} & \textcolor{gray}{74.2} \\
\textbf{\paper} (adaptive) & \cellcolor{tabfirst}38.6 & \cellcolor{tabfirst}73.5 & \cellcolor{tabfirst}93.1 & \cellcolor{tabfirst}59.4 & \cellcolor{tabfirst}44.6 & \cellcolor{tabfirst}80.0 & \cellcolor{tabfirst}94.6 & \cellcolor{tabfirst}66.8 & \cellcolor{tabfirst}45.7 & \cellcolor{tabfirst}81.3 & \cellcolor{tabfirst}95.2 & \cellcolor{tabfirst}66.2 & \cellcolor{tabfirst}45.0 & \cellcolor{tabfirst}81.7 & \cellcolor{tabfirst}95.4 & \cellcolor{tabfirst}74.3 \\
\textcolor{gray}{\textbf{\paper} + BA} & \textcolor{gray}{37.6} & \textcolor{gray}{68.8} & \textcolor{gray}{89.5} & \textcolor{gray}{--} & \textcolor{gray}{42.1} & \textcolor{gray}{77.1} & \textcolor{gray}{93.2} & \textcolor{gray}{--} & \textcolor{gray}{43.3} & \textcolor{gray}{78.7} & \textcolor{gray}{94.1} & \textcolor{gray}{--} & \textcolor{gray}{43.5} & \textcolor{gray}{79.8} & \textcolor{gray}{94.7} & \textcolor{gray}{--} \\
\bottomrule
\end{tabular}%
}
\end{table*}

\begin{figure*}[t]
\centering
\includegraphics[width=\textwidth]{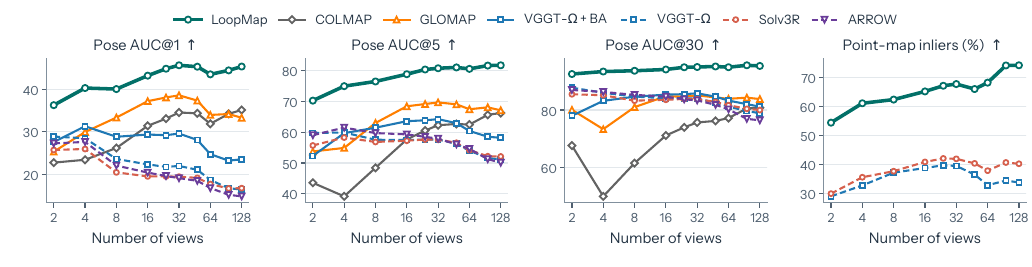}
\caption{\textbf{TDX benchmark by view count.} Pose AUC and point-map inlier ratio per number of views for \paper (adaptive), COLMAP and GLOMAP, the three best feedforward baselines of \cref{tab:supp_tdx_bands}, and VGGT-$\Omega$ + BA. Each point averages the datasets with image sets at that view count; COLMAP, GLOMAP, ARROW, and VGGT-$\Omega$ + BA predict no point maps.}
\label{fig:supp_tdx_view_count}
\end{figure*}

\Cref{fig:supp_tdx_view_count} shows the same trend per view count for \paper, COLMAP and GLOMAP, the three best feedforward baselines of \cref{tab:supp_tdx_bands}, and VGGT-$\Omega$ + BA: the feedforward models peak at 4--32 views and then decline, whereas \paper improves almost monotonically up to 128 views and is ahead of COLMAP and GLOMAP at every view count.

The last block of \cref{tab:supp_long_context} evaluates full collections: every scene of a dataset, processed whole, for the 11 datasets in which every scene has at most 2{,}048 frames (RealEstate10K, DTU, ETH3D, ETH3D test, OmniWorld-Game, 7-Scenes, SMERF, DyCheck, Neural RGB-D, Sintel, and TUM RGB-D dynamic; \cref{sec:supp_tdx_per_dataset}).
The datasets are averaged with equal weight, the point-map inlier ratio over the eight with dense ground truth, and a method is reported only if it completes every scene of these datasets.
\paper with adaptive stopping is best among the ranked methods in every column (52.5 / 83.9 / 96.8 AUC@1/5/30), ahead of the optimization-based pipelines (at most 46.0 AUC@1, COLMAP at full resolution) and the feedforward baselines (at most 67.0 AUC@5, Solv3R).

\begin{table*}[t]
\centering
\caption{\textbf{Long-context reconstruction and full collections.} Pose AUC and point-map inlier ratio ($\times100$) in three view-count bands and on the full collections (every scene whole) of the 11 datasets whose scenes all have at most 2{,}048 frames; --: out of memory, over the frame limit, or no point maps. Rows and colors as in \cref{tab:main}.}
\label{tab:supp_long_context}
\setlength{\tabcolsep}{5pt}
\resizebox{\textwidth}{!}{%
\begin{tabular}{@{}lcccc|cccc|cccc||cccc@{}}
\toprule
& \multicolumn{4}{c|}{\textbf{2--512 frames}} & \multicolumn{4}{c|}{\textbf{513--1,024 frames}} & \multicolumn{4}{c||}{\textbf{1,025--2,048 frames}} & \multicolumn{4}{c}{\textbf{Full collection}} \\
\textbf{Method} & @1 $\uparrow$ & @5 $\uparrow$ & @30 $\uparrow$ & Pt Inl $\uparrow$ & @1 $\uparrow$ & @5 $\uparrow$ & @30 $\uparrow$ & Pt Inl $\uparrow$ & @1 $\uparrow$ & @5 $\uparrow$ & @30 $\uparrow$ & Pt Inl $\uparrow$ & @1 $\uparrow$ & @5 $\uparrow$ & @30 $\uparrow$ & Pt Inl $\uparrow$ \\
\midrule
COLMAP~\cite{schonberger2016sfm} & 35.3 & 60.6 & 73.6 & -- & 33.3 & 59.7 & 73.1 & -- & 33.4 & 58.9 & 72.3 & -- & 40.8 & 65.5 & 79.6 & -- \\
COLMAP (full res.)~\cite{schonberger2016sfm} & \cellcolor{tabsecond}39.9 & \cellcolor{tabsecond}64.0 & 75.8 & -- & \cellcolor{tabsecond}35.2 & \cellcolor{tabsecond}60.3 & 72.7 & -- & \cellcolor{tabsecond}35.0 & \cellcolor{tabsecond}60.6 & \cellcolor{tabsecond}73.9 & -- & \cellcolor{tabsecond}46.0 & 69.7 & 82.3 & -- \\
GLOMAP~\cite{pan2024glomap} & 32.7 & 60.4 & 78.5 & -- & 25.1 & 51.0 & 71.3 & -- & 24.1 & 48.8 & 70.1 & -- & 39.6 & 68.2 & 87.2 & -- \\
GLOMAP (full res.)~\cite{pan2024glomap} & 37.9 & 62.6 & 78.5 & -- & 28.8 & 53.4 & 72.7 & -- & 28.6 & 51.7 & 71.4 & -- & 45.1 & 71.1 & 88.4 & -- \\
GLUEMAP~\cite{pan2026gluemap} & 23.5 & 59.0 & 81.2 & -- & 22.1 & 51.2 & 72.4 & -- & 24.4 & 52.6 & 69.5 & -- & 37.1 & \cellcolor{tabsecond}72.6 & 92.1 & -- \\
\midrule
HorizonStream~\cite{cheng2026horizonstream} & 1.2 & 10.1 & 35.8 & 5.4 & 0.5 & 7.2 & 32.2 & 5.7 & 0.2 & 4.8 & 28.9 & 2.0 & 2.3 & 16.1 & 55.6 & 6.6 \\
MapAnything~\cite{keetha2026mapanything} & 3.3 & 24.8 & 62.0 & 16.8 & -- & -- & -- & -- & -- & -- & -- & -- & -- & -- & -- & -- \\
LingBot-Map~\cite{chen2026lingbotmap} & 3.5 & 25.1 & 62.0 & 14.7 & 2.5 & 22.2 & 56.2 & 17.4 & 1.9 & 20.0 & 53.1 & 15.7 & 7.1 & 39.8 & 79.5 & 22.3 \\
LingBot-Map 2~\cite{chen2026lingbotmapv2} & 5.3 & 32.8 & 68.5 & 21.6 & 3.8 & 28.9 & 61.7 & 23.8 & 3.2 & 26.8 & 59.4 & 22.5 & 10.8 & 49.0 & 84.2 & 30.6 \\
MUSt3R~\cite{cabon2025must3r} & 4.1 & 30.3 & 66.2 & 26.0 & 4.0 & 27.5 & 56.2 & 31.8 & -- & -- & -- & -- & -- & -- & -- & -- \\
VGGT~\cite{wang2025vggt} & 6.2 & 24.0 & 52.2 & 25.0 & 3.2 & 17.3 & 37.7 & 21.6 & -- & -- & -- & -- & 12.6 & 41.9 & 74.4 & 36.9 \\
Uni3D~\cite{hu2026uni3d} & 2.7 & 23.9 & 55.0 & 30.7 & 2.1 & 20.5 & 44.7 & 27.2 & 1.6 & 17.2 & 39.6 & 22.9 & 6.5 & 41.7 & 79.3 & 40.7 \\
VGGT-$\mu$~\cite{dillen2026vggtmu} & 6.1 & 31.1 & 58.7 & -- & 5.3 & 27.2 & 48.6 & -- & 5.2 & 25.8 & 45.3 & -- & 11.1 & 47.2 & 80.6 & -- \\
Flow3r~\cite{cong2026flow3r} & 6.5 & 32.2 & 65.1 & 32.5 & 4.6 & 27.4 & 54.9 & 27.7 & -- & -- & -- & -- & 12.8 & 49.0 & 83.4 & 41.0 \\
$\pi^3$~\cite{wang2025pi3} & 8.3 & 35.5 & 67.5 & 36.3 & 6.4 & 30.0 & 56.7 & 34.6 & -- & -- & -- & -- & 15.1 & 53.1 & 85.8 & 47.0 \\
$\pi^3$X~\cite{wang2025pi3} & -- & -- & -- & -- & -- & -- & -- & -- & -- & -- & -- & -- & -- & -- & -- & -- \\
$\pi^4$~\cite{wang2026pi4} & 13.6 & 55.3 & \cellcolor{tabsecond}83.3 & \cellcolor{tabsecond}44.5 & 12.4 & 48.5 & \cellcolor{tabsecond}74.5 & \cellcolor{tabsecond}43.0 & 12.0 & 47.3 & 72.3 & 41.7 & 22.1 & 66.7 & 92.1 & 51.5 \\
D{\'e}j{\`a} View~\cite{burzio2026dejaview} & 11.0 & 46.2 & 77.2 & 37.6 & 9.8 & 40.2 & 66.9 & 41.3 & 8.8 & 37.0 & 63.0 & 39.9 & 19.1 & 61.8 & 90.3 & 46.9 \\
DA3~\cite{lin2025da3} & 10.9 & 38.0 & 65.4 & 32.7 & -- & -- & -- & -- & -- & -- & -- & -- & -- & -- & -- & -- \\
DA3-Nested~\cite{lin2025da3} & 10.9 & 37.4 & 63.6 & 31.6 & -- & -- & -- & -- & -- & -- & -- & -- & -- & -- & -- & -- \\
ARROW~\cite{fradlin2026arrow} & 9.4 & 39.8 & 69.8 & -- & -- & -- & -- & -- & -- & -- & -- & -- & -- & -- & -- & -- \\
Solv3R~\cite{kwak2026solv3r} & 12.9 & 51.1 & 79.3 & 39.2 & 11.6 & 43.7 & 68.9 & 42.8 & 11.1 & 41.8 & 66.7 & \cellcolor{tabsecond}42.9 & 22.0 & 67.0 & \cellcolor{tabsecond}92.3 & 47.7 \\
\textcolor{gray}{VGGT-$\Omega$ (orig.\ release)~\cite{wang2026vggtomega}} & \textcolor{gray}{8.1} & \textcolor{gray}{39.0} & \textcolor{gray}{72.9} & \textcolor{gray}{39.4} & \textcolor{gray}{4.1} & \textcolor{gray}{27.4} & \textcolor{gray}{58.4} & \textcolor{gray}{27.8} & \textcolor{gray}{--} & \textcolor{gray}{--} & \textcolor{gray}{--} & \textcolor{gray}{--} & \textcolor{gray}{--} & \textcolor{gray}{--} & \textcolor{gray}{--} & \textcolor{gray}{--} \\
VGGT-$\Omega$~\cite{wang2026vggtomega} & 11.8 & 44.2 & 74.4 & 37.8 & 6.6 & 30.7 & 59.7 & 27.8 & 5.3 & 25.9 & 54.4 & 29.0 & 22.3 & 65.1 & 91.3 & \cellcolor{tabsecond}53.0 \\
VGGT-$\Omega$ + BA & 20.5 & 52.8 & 76.7 & -- & 11.6 & 38.5 & 62.5 & -- & 10.5 & 34.7 & 57.9 & -- & 34.0 & 70.9 & 91.9 & -- \\
\midrule
\textcolor{gray}{\textbf{\paper} ($K{=}1$)} & \textcolor{gray}{26.5} & \textcolor{gray}{65.9} & \textcolor{gray}{87.9} & \textcolor{gray}{56.8} & \textcolor{gray}{23.3} & \textcolor{gray}{57.4} & \textcolor{gray}{80.7} & \textcolor{gray}{56.9} & \textcolor{gray}{22.4} & \textcolor{gray}{55.8} & \textcolor{gray}{78.2} & \textcolor{gray}{56.5} & \textcolor{gray}{37.6} & \textcolor{gray}{77.3} & \textcolor{gray}{94.9} & \textcolor{gray}{59.8} \\
\textcolor{gray}{\textbf{\paper} ($K{=}4$)} & \textcolor{gray}{46.2} & \textcolor{gray}{80.8} & \textcolor{gray}{93.9} & \textcolor{gray}{67.0} & \textcolor{gray}{41.0} & \textcolor{gray}{75.3} & \textcolor{gray}{89.9} & \textcolor{gray}{73.8} & \textcolor{gray}{41.5} & \textcolor{gray}{75.3} & \textcolor{gray}{89.0} & \textcolor{gray}{77.2} & \textcolor{gray}{52.1} & \textcolor{gray}{83.6} & \textcolor{gray}{96.7} & \textcolor{gray}{61.1} \\
\textcolor{gray}{\textbf{\paper} ($K{=}32$)} & \textcolor{gray}{47.3} & \textcolor{gray}{82.1} & \textcolor{gray}{94.7} & \textcolor{gray}{68.0} & \textcolor{gray}{42.1} & \textcolor{gray}{77.1} & \textcolor{gray}{91.3} & \textcolor{gray}{75.7} & \textcolor{gray}{42.5} & \textcolor{gray}{78.1} & \textcolor{gray}{91.8} & \textcolor{gray}{81.0} & \textcolor{gray}{52.3} & \textcolor{gray}{83.8} & \textcolor{gray}{96.7} & \textcolor{gray}{61.5} \\
\textbf{\paper} (adaptive) & \cellcolor{tabfirst}47.5 & \cellcolor{tabfirst}82.2 & \cellcolor{tabfirst}94.8 & \cellcolor{tabfirst}67.9 & \cellcolor{tabfirst}42.4 & \cellcolor{tabfirst}77.3 & \cellcolor{tabfirst}91.3 & \cellcolor{tabfirst}76.1 & \cellcolor{tabfirst}43.1 & \cellcolor{tabfirst}78.3 & \cellcolor{tabfirst}91.9 & \cellcolor{tabfirst}81.1 & \cellcolor{tabfirst}52.5 & \cellcolor{tabfirst}83.9 & \cellcolor{tabfirst}96.8 & \cellcolor{tabfirst}61.2 \\
\textcolor{gray}{\textbf{\paper} + BA} & \textcolor{gray}{47.6} & \textcolor{gray}{81.2} & \textcolor{gray}{94.4} & \textcolor{gray}{--} & \textcolor{gray}{44.8} & \textcolor{gray}{77.9} & \textcolor{gray}{91.3} & \textcolor{gray}{--} & \textcolor{gray}{46.4} & \textcolor{gray}{79.5} & \textcolor{gray}{92.1} & \textcolor{gray}{--} & \textcolor{gray}{49.4} & \textcolor{gray}{81.6} & \textcolor{gray}{96.0} & \textcolor{gray}{--} \\
\bottomrule
\end{tabular}%
}
\end{table*}

\begin{table}[t]
\centering
\caption{\textbf{Long-context samples within the frame caps}, per band; the rest are over the cap and count as failures. All other methods evaluate every sample.}
\label{tab:supp_lc_coverage}
\setlength{\tabcolsep}{4pt}
\resizebox{\columnwidth}{!}{%
\begin{tabular}{@{}lccc@{}}
\toprule
\textbf{Method} & 2--512 & 513--1{,}024 & 1{,}025--2{,}048 \\
\midrule
Samples & 961 & 438 & 304 \\
\midrule
MapAnything~\cite{keetha2026mapanything} & 961 & 242 & 45 \\
MUSt3R~\cite{cabon2025must3r} & 961 & 438 & not run \\
VGGT~\cite{wang2025vggt} & 961 & 438 & 165 \\
Flow3r~\cite{cong2026flow3r} & 961 & 438 & 166 \\
$\pi^3$~\cite{wang2025pi3} & 961 & 438 & 165 \\
$\pi^3$X~\cite{wang2025pi3} & 484 & 1 & 0 \\
DA3~\cite{lin2025da3} & 961 & 52 & 1 \\
DA3-Nested~\cite{lin2025da3} & 961 & 49 & 1 \\
ARROW~\cite{fradlin2026arrow} & 961 & 306 & 85 \\
VGGT-$\Omega$ (orig.\ release)~\cite{wang2026vggtomega} & 961 & 438 & 288 \\
\bottomrule
\end{tabular}%
}
\end{table}

\paragraph{Teaser (\cref{fig:teaser}).}
In the middle summary panels, the strongest baselines are:
GLOMAP (full res.) and $\pi^4$ on TDX;
COLMAP (full res.) and $\pi^4$ on the 1{,}025--2{,}048-frame long-context band;
$\pi^4$ on dense geometry (sparse optimization-based pipelines do not predict dense point maps and are left empty);
and Xtream (\emph{best optimization-based}), $\pi^4$ (\emph{best feedforward}), and AMB3R-SLAM with the VGGT-$\Omega$ backbone on SLAM (mean rank across the 12 complete methods in \cref{tab:slam}).

In the bottom bar chart, each of the 23 datasets shows its Pose AUC@5 averaged equally between TDX (2--128 views) and its available long-context bands, excluding the four MP-SfM splits of SMERF.
\emph{Best feedforward} is, per dataset, the best of AMB3R, DA3, DA3-Nested, D{\'e}j{\`a} View, Flow3r, HorizonStream, LingBot-Map, LingBot-Map 2, MapAnything, MUSt3R, $\pi^3$, $\pi^3$X, $\pi^4$, Solv3R, Uni3D, VGGT, VGGT-$\mu$, and both VGGT-$\Omega$ checkpoints among those completing all bands of that dataset (the original release of VGGT-$\Omega$ leads on DyCheck, Sintel, and TUM RGB-D dynamic);
\emph{Best optimization-based} is the best of COLMAP, GLOMAP, and GLUEMAP.

\section{TDX Benchmark Protocol}
\label{sec:supp_benchmark}

\paragraph{Datasets.}
TDX comprises 23 datasets with static and dynamic, indoor and outdoor scenes, captured as unordered image collections, videos, or multi-camera rigs (\cref{tab:supp_tdx_datasets}).
Every benchmark scene is held out from the training data of \paper.
A dataset contributes up to four source profiles, which determine the frames a sample may be drawn from: unordered views of the whole scene (U), views of one camera's video (S), synchronized views of a camera rig over time (M), and a single rig snapshot (R).
The unordered profile is primary, except for TartanAir~v2 and Panoptic Studio, whose primary profile is the rig video.
The view counts are 2, 4, 8, 16, 24, 32, 48, 64, 96, and 128; a profile uses every count at which at least a third of the dataset's benchmark scenes have enough frames for a valid image set, so short scenes (ETH3D, DTU, Sintel, OmniWorld-Game) and rig snapshots stop earlier.

\paragraph{View selection.}
For every scene, profile, and view count, candidate view sets are generated offline and scored by three objectives computed on the covisibility graph of the selected views.
T (traversal) favors chain-like view graphs with a large radius~\cite{pan2026gluemap}, D (density) favors views that observe a compact region densely and repeatedly, and X (extent) favors broad coverage of the scene.
Candidates are connected sets of covisible views, found by a seeded, guided random search.
For a candidate set $S$, the objectives are computed on its covisibility graph and on the scene's 3D points binned into voxel cells.
T is the radius of the graph, with edge costs that decrease with the covisibility weight, multiplied by the smallest weight on its maximum spanning tree, so that it rewards long chains whose links remain covisible.
D is $(2r_2+r_4)^2/(9\,|C_S|\,|C|)\cdot\frac{1+c}{2}\cdot\frac{1+\nu}{2}$, where $C_S$ and $C$ are the cells observed by $S$ and by all frames available to the profile, $r_2$ and $r_4$ count the cells of $C_S$ observed by at least two and four views, $c\coloneqq 1-\min(s_S^2/s^2,1)$ compares the diameters $s_S$ and $s$ of the camera centers of $S$ and of all frames, and $\nu$ is the fraction of cell-sharing view pairs that are not near-duplicates (camera centers within 5\,cm and viewing directions within 5$^\circ$).
X is the number of cells $|C_S|$.
Each objective is normalized by its best value in the scene's candidate pool, and the benchmark fixes the top-ranked candidate for each of the seven objective profiles T, D, X, TD, TX, DX, and TDX; a combined profile ranks candidates by the minimum and then the mean of its normalized objectives.
Each selected set is presented in two orderings: a coherent, covisibility-based order and a loop that returns to its start.
A scene thus contributes 14 image sets per profile and view count.
The selections, frame orders, and seeds are frozen, and every method is evaluated on exactly the same inputs.
We exclude the 543 image sets whose input images are all black in the source data (542 from TartanGround's downward camera, one from TartanAir~v2), for every method alike.

\paragraph{Aggregation.}
Within a dataset, each profile is averaged over its view counts and the profiles are averaged with equal weight; the datasets are then averaged with equal weight.
Depth and point-map metrics average the 12 datasets with dense ground truth.
A sample on which a method returns no prediction, \eg, because it runs out of memory, is scored with the worst value of each metric.
On TDX, this applies to a single image set of GLUEMAP; every other method returns a prediction for every image set.
SfM reconstructions that register few or no views are a different outcome: they return a prediction and are scored by the unregistered-view rule of \cref{sec:supp_main_results}.

\begin{table}[t]
\centering
\caption{\textbf{TDX datasets.} Scenes, source profiles (U: unordered, S: video, M: rig video, R: rig snapshot), dense GT, largest view count, and image sets.}
\label{tab:supp_tdx_datasets}
\setlength{\tabcolsep}{3pt}
\resizebox{\columnwidth}{!}{%
\begin{tabular}{@{}lccccr@{}}
\toprule
\textbf{Dataset} & \textbf{Scenes} & \textbf{Profiles} & \textbf{Dense} & \textbf{Max.\ $N$} & \textbf{Image sets} \\
\midrule
7-Scenes~\cite{shotton2013scene} & 46 & U & \checkmark & 128 & 6,440 \\
CroCoDL~\cite{blum2025crocodl} & 64 & US &  & 128 & 17,640 \\
CroCoDL multi~\cite{blum2025crocodl} & 4 & U &  & 128 & 560 \\
DL3DV~\cite{ling2024dl3dv} & 127 & US &  & 128 & 35,560 \\
DTU~\cite{jensen2014dtu} & 124 & U & \checkmark & 48 & 12,152 \\
DyCheck~\cite{gao2022dycheck} & 12 & U & \checkmark & 128 & 1,680 \\
ETH3D~\cite{schops2017eth3d} & 13 & U & \checkmark & 32 & 924 \\
ETH3D test~\cite{schops2017eth3d} & 12 & U &  & 48 & 756 \\
EuRoC~\cite{burri2016euroc} & 11 & USMR &  & 128 & 4,774 \\
KITTI~\cite{geiger2012kitti} & 11 & USMR &  & 128 & 4,774 \\
LaMAR~\cite{sarlin2022lamar} & 3 & U &  & 128 & 420 \\
Neural RGB-D~\cite{azinovic2022neural} & 9 & U & \checkmark & 128 & 1,260 \\
OmniWorld-Game~\cite{zhou2025omniworld} & 236 & US & \checkmark & 64 & 52,864 \\
Panoptic Studio~\cite{joo2015panoptic} & 6 & USMR &  & 128 & 2,940 \\
RealEstate10K test~\cite{zhou2018stereo} & 10 & U &  & 128 & 1,330 \\
ScanNet++ v2~\cite{yeshwanth2023scannetpp} & 30 & U & \checkmark & 128 & 4,200 \\
Sintel~\cite{butler2012sintel} & 23 & U & \checkmark & 48 & 2,142 \\
SMERF~\cite{duckworth2024smerf} & 4 & U &  & 128 & 560 \\
TartanAir v2~\cite{wang2020tartanair} & 71 & USMR & \checkmark & 128 & 32,773 \\
TartanAir v2 WB~\cite{wang2020tartanair} & 4 & U & \checkmark & 128 & 560 \\
TartanGround~\cite{patel2025tartanground} & 59 & U & \checkmark & 128 & 7,718 \\
TUM RGB-D dynamic~\cite{sturm2012benchmark} & 8 & U & \checkmark & 128 & 1,120 \\
VBR~\cite{brizi2024vbr} & 7 & U &  & 128 & 980 \\
\midrule
Total & & & 12 & & 194{,}127 \\
\bottomrule
\end{tabular}%
}
\end{table}

\paragraph{Pose metrics.}
Pose AUC and the ray error are defined in \cref{sec:experiments}.
For Pose AUC, a pair's translation direction is ill-conditioned when two views sit nearly at the same position (e.g., stationary or purely rotating cameras).
We therefore score a pair on relative rotation alone whenever its ground-truth baseline is below $d_{\mathrm{scene}}\tan(0.5^\circ)$ (its translation direction error is set to $0$ when the predicted translation is finite), where $d_{\mathrm{scene}}$ is the scene's characteristic depth, defined as the median of per-frame median ground-truth depths (or the median camera-to-centroid distance on datasets without dense depth).
The ATE is the mean camera-center distance after aligning the predicted centers to the ground truth with a similarity transform (Umeyama, with scale), expressed in units of the mean distance of the valid ground-truth points from the reference camera, so that it is independent of the scene's scale and of the prediction's scale.
For datasets without ground-truth depth, the unit is the mean camera distance to the reference camera instead.
With two views, the ATE is zero by construction, and a view without a predicted camera scores one unit.

\paragraph{Depth and point-map metrics.}
Predicted and ground-truth point maps are expressed in the frame of a reference camera, the predicted points in the frame of the predicted reference camera.
Each is then divided by its own mean distance from that camera over the valid pixels of all views, which removes the global scale without further alignment.
The relative error is the mean over valid pixels of $\lVert\mathbf{p}-\mathbf{p}^*\rVert/\lVert\mathbf{p}^*\rVert$ for the predicted and ground-truth points $\mathbf{p},\mathbf{p}^*$, and the inlier ratio is the fraction of valid pixels whose relative error is below 3\%; depth uses the $z$ coordinates of the same normalized camera-frame points.
Both are averaged over the views of a sample, and every metric is averaged over all input views as reference.

\section{SLAM Protocol}
\label{sec:supp_slam}

\begin{table*}[t]
\centering
\caption{\textbf{SLAM (keyframes only, no linear interpolation).} Variant of \cref{tab:slam} evaluating each method strictly on its directly estimated frames without linear interpolation: VidMap (keyframes) on its registered keyframes (23.3\% of GT frames overall; 100\% on LaMAR, where GT frames are forced keyframes), VidMap (every-frame) with every frame forced as a keyframe (100\% of GT frames registered), $\pi^4$ on its processed strided frames (52.0\% of GT frames; strided on 36/226 sequences above 2,048 frames), \paper variants on their processed strided frames (73.2\% of GT frames; stride-2 on 23/226 sequences above 2.0M patches), and all remaining methods on 100\% of GT frames (every frame directly estimated without linear interpolation). Trajectory alignment is fitted on each method's evaluated frame subset. Mean rank averages across the 12 ranked complete methods; grey variants are unranked, with swap-in mean ranks in parentheses. Row groups and colors as in \cref{tab:slam}.}
\label{tab:supp_slam_keyframes}
\setlength{\tabcolsep}{2.5pt}
\renewcommand{\arraystretch}{0.84}
\resizebox{\textwidth}{!}{%
\begin{tabular}{@{}l|*{3}{>{\centering\arraybackslash}p{66pt}}|*{2}{>{\centering\arraybackslash}p{66pt}}|*{2}{>{\centering\arraybackslash}p{66pt}}|*{2}{>{\centering\arraybackslash}p{66pt}}||>{\centering\arraybackslash}p{48pt}}
\toprule
& \multicolumn{3}{c|}{ATE [m] $\downarrow$} & \multicolumn{2}{c|}{ATE [cm] $\downarrow$} & \multicolumn{2}{c|}{W-AUC@10\,m $\uparrow$} & \multicolumn{2}{c||}{AUC@5\,cm $\uparrow$} & \textbf{Mean} \\
\textbf{Method} & KITTI & Oxford Spires & VBR & TUM RGB-D & Bonn & LaMAR & CroCoDL & ETH3D-SLAM & EuRoC & \textbf{Rank}\makebox[0pt][l]{\,$\downarrow$} \\
\midrule
VGGT-$\mu$~\cite{dillen2026vggtmu} & 127.59 & 11.22 & 28.82 & 12.70 & 5.71 & 43.3 & 36.2 & 13.6 & 2.8 & 10.89 \\
MetricTrail~\cite{gao2026metrictrail} & 14.27 & 2.25 & 33.70 & 8.75 & 9.81 & 89.2 & 81.4 & 24.4 & 0.6 & 8.22 \\
Map2SLAM~\cite{gao2026map2slam} & \cellcolor{tabsecond}7.47 & 2.54 & 4.55 & 3.82 & 3.87 & 64.9 & 67.5 & 22.0 & 6.9 & 6.22 \\
AMB3R-SLAM~\cite{wang2026amb3rslam} (VGGT-$\Omega$) & 19.24 & 1.97 & 9.22 & 4.16 & 2.08 & 88.9 & 88.3 & 31.7 & 14.7 & 5.67 \\
AMB3R-SLAM~\cite{wang2026amb3rslam} (DA3) & 13.44 & 2.43 & 7.26 & \cellcolor{tabsecond}2.29 & \cellcolor{tabfirst}1.28 & 88.2 & 90.8 & 43.9 & 20.4 & 4.00 \\
VidMap~\cite{pataki2026vidmap} (keyframes) & 30.99 & \cellcolor{tabfirst}0.11 & \cellcolor{tabfirst}1.21 & 2.85 & 4.57 & \cellcolor{tabfirst}92.9 & \cellcolor{tabsecond}95.7 & \cellcolor{tabfirst}75.2 & \cellcolor{tabfirst}61.9 & \cellcolor{tabsecond}3.22 \\
\textcolor{gray}{VidMap~\cite{pataki2026vidmap} (every-frame)} & \textcolor{gray}{21.69} & \textcolor{gray}{2.37} & \textcolor{gray}{5.67} & \textcolor{gray}{2.36} & \textcolor{gray}{3.15} & \textcolor{gray}{92.7} & \textcolor{gray}{95.6} & \textcolor{gray}{75.5} & \textcolor{gray}{42.3} & \textcolor{gray}{(3.44)} \\
Xtream~\cite{lozano2026xtream} & 9.98 & 1.23 & 5.39 & 2.41 & 1.47 & 90.3 & 84.5 & 48.0 & 14.0 & 3.89 \\
\midrule
HorizonStream~\cite{cheng2026horizonstream} & 17.78 & 15.33 & 25.33 & 3.76 & 6.20 & 65.9 & 64.4 & 5.7 & 0.3 & 9.33 \\
LingBot-Map~\cite{chen2026lingbotmap} & 28.49 & 8.28 & 28.66 & 4.41 & 4.59 & 30.5 & 35.4 & 18.9 & 3.5 & 10.11 \\
LingBot-Map 2~\cite{chen2026lingbotmapv2} & 18.77 & 3.58 & 16.54 & 3.69 & 3.75 & 55.3 & 65.3 & 21.4 & 5.9 & 7.67 \\
$\pi^4$~\cite{wang2026pi4} & 153.45 & 3.27 & 27.12 & 4.03 & 4.20 & 64.3 & 86.3 & 51.0 & 24.5 & 7.11 \\
Solv3R~\cite{kwak2026solv3r} & 113.70 & -- & -- & 2.49 & 1.46 & -- & 65.4 & -- & -- & -- \\
\midrule
\textcolor{gray}{\textbf{\paper} ($K{=}1$)} & \textcolor{gray}{42.31} & \textcolor{gray}{3.05} & \textcolor{gray}{12.24} & \textcolor{gray}{1.90} & \textcolor{gray}{1.61} & \textcolor{gray}{50.6} & \textcolor{gray}{81.7} & \textcolor{gray}{52.8} & \textcolor{gray}{33.9} & \textcolor{gray}{(5.22)} \\
\textcolor{gray}{\textbf{\paper} ($K{=}4$)} & \textcolor{gray}{4.67} & \textcolor{gray}{0.33} & \textcolor{gray}{2.75} & \textcolor{gray}{1.43} & \textcolor{gray}{1.27} & \textcolor{gray}{88.3} & \textcolor{gray}{95.9} & \textcolor{gray}{59.7} & \textcolor{gray}{41.1} & \textcolor{gray}{(1.89)} \\
\textbf{\paper} (adaptive) & \cellcolor{tabfirst}3.85 & \cellcolor{tabsecond}0.24 & \cellcolor{tabsecond}2.90 & \cellcolor{tabfirst}1.47 & \cellcolor{tabsecond}1.31 & \cellcolor{tabsecond}90.4 & \cellcolor{tabfirst}96.1 & \cellcolor{tabsecond}59.5 & \cellcolor{tabsecond}40.6 & \cellcolor{tabfirst}1.67 \\
\textcolor{gray}{\textbf{\paper} + BA} & \textcolor{gray}{4.41} & \textcolor{gray}{0.15} & \textcolor{gray}{2.90} & \textcolor{gray}{2.22} & \textcolor{gray}{1.76} & \textcolor{gray}{92.7} & \textcolor{gray}{96.7} & \textcolor{gray}{56.3} & \textcolor{gray}{24.9} & \textcolor{gray}{(1.78)} \\
\bottomrule
\end{tabular}%
}
\end{table*}

We follow the protocol of AMB3R-SLAM~\cite{wang2026amb3rslam} on its nine SLAM benchmarks with monocular, uncalibrated RGB input: KITTI~\cite{geiger2012kitti}, Oxford Spires~\cite{tao2025spires}, VBR~\cite{brizi2024vbr}, LaMAR~\cite{sarlin2022lamar}, CroCoDL~\cite{blum2025crocodl}, TUM RGB-D~\cite{sturm2012benchmark}, ETH3D-SLAM~\cite{schops2019bad}, EuRoC~\cite{burri2016euroc}, and Bonn~\cite{palazzolo2019refusion}.
We report its metrics: the Sim(3)-aligned ATE, the AUC of the translation error, and the AUC of the windowed ATE (W-AUC), on the sequences that every method completed.
\paper processes each sequence offline as a single image set, with the same adaptive stopping as in all other experiments.
Frames are resized to a width of 512 pixels, as in AMB3R-SLAM, and the whole sequence is processed with memory-efficient inference, which applies global attention in chunks of 65{,}536 query tokens and keeps the image tokens and the latent state in host memory above 1M patches.
The 23 sequences with more than 2.0M image patches, the number of frames times the 16-pixel patches per frame (\eg, about 2{,}600 frames at $512{\times}384$ pixels), are subsampled to every second frame; this halves their tokens but can leave them above 2.0M patches, which host offloading accommodates.
The poses of the skipped frames are interpolated between their neighbors (rotation by slerp, translation linearly), and every frame is scored; the longest sequence, of about 18K frames, is thus processed as about 9K frames.
The frame stride and the memory-efficient schedule are the only settings specific to this benchmark; the model and the stopping rule are unchanged.
The common sequences are those that every method in \cref{tab:slam} completes except Solv3R: these methods (including the recently released MetricTrail~\cite{gao2026metrictrail}, Map2SLAM~\cite{gao2026map2slam}, LingBot-Map 2~\cite{chen2026lingbotmapv2}, VGGT-$\mu$~\cite{dillen2026vggtmu}, and $\pi^4$~\cite{wang2026pi4}, evaluated from their official checkpoints under the same monocular uncalibrated RGB protocol; Map2SLAM runs in its recommended dual-GPU mode with one run of record per sequence, as its asynchronous loop-closure back end is non-deterministic) complete all 226 sequences (KITTI 11, Oxford Spires 11, VBR 7, LaMAR 50, CroCoDL 64, TUM RGB-D 9, ETH3D-SLAM 55, EuRoC 11, Bonn 8).
Solv3R completes 204 of them and is reported only on the datasets where it completes every sequence (KITTI, TUM RGB-D, Bonn, and CroCoDL).
\paper + BA refines the predicted cameras with the same fixed-focal COLMAP bundle adjustment as in \cref{sec:supp_main_results}, improving static large-scale benchmarks (Oxford Spires, LaMAR, CroCoDL) while degrading dynamic or fast-motion sequences (TUM RGB-D, Bonn, EuRoC).
\paper therefore sees the whole sequence, unlike the streaming baselines.

\paragraph{Keyframes-only evaluation (no interpolation).}
In the default protocol (\cref{tab:slam}), every ground-truth frame is scored so that all methods are evaluated on identical frame sets; methods that do not estimate every frame directly (VidMap on non-keyframes, and \paper and $\pi^4$ on temporally strided long sequences) fill intermediate poses by linear interpolation (rotation by slerp, translation linearly).
To separate keyframe pose accuracy from interpolation error, \cref{tab:supp_slam_keyframes} reports a second variant in which each method is evaluated strictly on its directly estimated keyframes without linear interpolation: VidMap on its registered keyframes (23.3\% of ground-truth frames overall, and 100\% on LaMAR where ground-truth frames are forced keyframes), $\pi^4$ on its processed frames across the 36/226 strided sequences above 2,048 frames (52.0\% of ground-truth frames), \paper on its processed frames across the 23/226 stride-2 sequences above 2.0M patches (73.2\% of ground-truth frames), and all remaining baselines---including methods that maintain internal pose-graph, submap, or KV-cache anchors (VGGT-$\mu$, Map2SLAM, AMB3R-SLAM, LingBot-Map, LingBot-Map 2) while directly tracking or predicting a pose for every input frame---on 100\% of ground-truth frames.
Removing interpolation substantially improves VidMap (keyframes) on fast-motion benchmarks (ETH3D-SLAM $35.9 \to 75.2$, EuRoC $42.7 \to 61.9$, TUM RGB-D $3.63 \to 2.85$\,cm, Bonn $5.76 \to 4.57$\,cm, CroCoDL $93.5 \to 95.7$), lifting its mean rank from 3.89 to 3.22 (second overall), while \paper changes only slightly on its strided long sequences (VBR $2.83 \to 2.90$\,m, LaMAR $90.5 \to 90.4$) and retains top-two accuracy on all nine benchmarks with the best overall mean rank (1.67 vs.\ 3.22).
For completeness, both tables also include an unranked \emph{VidMap (every-frame)} reference row that forces every input frame to be a keyframe via VidMap's forced-keyframe option (\texttt{uncalib/gtkf-base}), registering 100\% of ground-truth frames (on the 3/226 sequences where view-graph focal-length calibration fails---KITTI~07, VBR \texttt{campus\_train0}, and VBR \texttt{ciampino\_train1}---mapping falls back to fixed intrinsics from the standard keyframe run; long sequences were mapped without a 24\,h time limit on large-memory CPU hosts).
Forcing every frame eliminates interpolation error on fast-motion indoor datasets (ETH3D-SLAM 75.5, TUM RGB-D 2.36\,cm, Bonn 3.15\,cm, CroCoDL 95.6), but degrades long outdoor sequences (Oxford Spires $0.11 \to 2.37$\,m, VBR $1.25 \to 5.67$\,m) and EuRoC ($61.9 \to 42.3$), yielding a swap-in mean rank of 3.44.

\section{Novel View Synthesis Protocol and SMERF Results}
\label{sec:supp_nvs}

\Cref{tab:nvs} and \cref{tab:supp_nvs_smerf} evaluate novel view synthesis on all nine scenes of Mip-NeRF~360~\cite{barron2022mipnerf360} (standard every-eighth-image test split, 16--39 test images per scene, downsampled $4\times$ outdoor and $2\times$ indoor) and the four large multi-room scenes of SMERF~\cite{duckworth2024smerf} (Alameda, Berlin, London, NYC; 124--235 test images per scene).
Each method estimates the poses and intrinsics of all images of a scene, training and test images, in one reconstruction; COLMAP denotes the cameras released with each dataset.
\paper and VGGT-$\Omega$ use their predicted cameras directly, without bundle adjustment.

We train 3DGS-MCMC~\cite{kheradmand2024mcmc} with the authors' implementation and rasterizer for 30K iterations on Mip-NeRF~360 and 60K iterations on SMERF with a single seed (with per-image exposure compensation on Alameda).
It is initialized either with 100K random points or with each method's geometry: the points of the predicted point maps from the training views, subsampled to the number of points of the scene's COLMAP reconstruction, and COLMAP's own sparse points.
With camera optimization, the training cameras are optimized jointly with the Gaussians, and each test camera is then fitted to the frozen reconstruction for 1{,}800 steps before rendering, so that test views are rendered from cameras consistent with the reconstruction for every method.
Without camera optimization, the training and test cameras stay fixed.
PSNR, SSIM, and LPIPS are averaged over the test images of each scene and then equally across the scenes of each dataset.

\begin{table}[t]
\centering
\caption{\textbf{Novel view synthesis on SMERF}~\cite{duckworth2024smerf} (4 large multi-room scenes: Alameda, Berlin, London, NYC) with 3DGS-MCMC~\cite{kheradmand2024mcmc} (60K iterations), initialized with each method's cameras.
Setup, initializations, and column colors as in \cref{tab:nvs}.}
\label{tab:supp_nvs_smerf}
\setlength{\tabcolsep}{3.5pt}
\resizebox{\columnwidth}{!}{%
\begin{tabular}{@{}llcccccc@{}}
\toprule
& & \multicolumn{3}{c}{Cam.\ opt.\ on} & \multicolumn{3}{c}{Cam.\ opt.\ off} \\
\cmidrule(lr){3-5} \cmidrule(l){6-8}
Init. & Method & PSNR$\uparrow$ & SSIM$\uparrow$ & LPIPS$\downarrow$ & PSNR$\uparrow$ & SSIM$\uparrow$ & LPIPS$\downarrow$ \\
\midrule
\multirow{3}{*}{Random} & VGGT-$\Omega$~\cite{wang2026vggtomega} & 18.33 & 0.649 & 0.533 & 17.24 & 0.629 & 0.543 \\
 & COLMAP~\cite{schonberger2016sfm} & \cellcolor{tabfirst}26.20 & \cellcolor{tabfirst}0.826 & \cellcolor{tabfirst}0.333 & \cellcolor{tabfirst}26.14 & \cellcolor{tabfirst}0.825 & \cellcolor{tabfirst}0.332 \\
 & \textbf{\paper} & \cellcolor{tabsecond}25.62 & \cellcolor{tabsecond}0.805 & \cellcolor{tabsecond}0.352 & \cellcolor{tabsecond}24.51 & \cellcolor{tabsecond}0.772 & \cellcolor{tabsecond}0.371 \\
\midrule
\multirow{3}{*}{Geometry} & VGGT-$\Omega$~\cite{wang2026vggtomega} & 18.79 & 0.652 & 0.524 & 17.47 & 0.627 & 0.538 \\
 & COLMAP~\cite{schonberger2016sfm} & \cellcolor{tabfirst}26.87 & \cellcolor{tabfirst}0.849 & \cellcolor{tabfirst}0.297 & \cellcolor{tabfirst}26.77 & \cellcolor{tabfirst}0.847 & \cellcolor{tabfirst}0.298 \\
 & \textbf{\paper} & \cellcolor{tabsecond}26.23 & \cellcolor{tabsecond}0.828 & \cellcolor{tabsecond}0.315 & \cellcolor{tabsecond}24.77 & \cellcolor{tabsecond}0.781 & \cellcolor{tabsecond}0.343 \\
\bottomrule
\end{tabular}%
}
\end{table}

\section{SfM Paradigm Protocols}
\label{sec:supp_paradigms}

This section details the paradigm experiments of \cref{sec:paradigms} and adds TUM RGB-D, VBR, and datasets with SfM-based ground truth.
\paper uses one trained model and the stopping rule of the global setting ($\gamma=0.2$, $K_{\max}=32$) in every paradigm.

\paragraph{Data.}
Views are chained by ground-truth covisibility, computed from depth maps or, without depth, from shared reconstruction points: from the first frame, we move to the furthest of the next 40 frames with covisibility at least 0.3 (otherwise to the most covisible one, if at least 0.1) and keep the longest connected chain.
CroCoDL~\cite{blum2025crocodl} has 64 iPhone sessions (14--226 views) at four locations, each location in one ground-truth frame; eight sessions, two per location, are development data for all choices of both methods, and the other 56 are reported; the multi-session experiments use five sessions per location (278--500 views).
7-Scenes~\cite{shotton2013scene} contributes 40 sequences (14--31 views) scored against the SfM pseudo ground truth of~\cite{brachmann2021limits}, without the Stairs scene, whose sessions are not consistently registered.
EuRoC~\cite{burri2016euroc} contributes the left camera of its 11 sequences (68--225 views), with the Vicon-room ground truth corrected by vicon2gt~\cite{geneva2020vicon2gt}; Cambridge Landmarks~\cite{kendall2015posenet} its 46 sequences with the released SfM poses, undistorted, without five inconsistent frames.
TUM RGB-D~\cite{sturm2012benchmark} contributes the seven fr1 sequences whose motion-capture ground truth agrees with the images to about 1$^\circ$ (19--55 views), ETH3D SLAM~\cite{schops2019bad} 47 of its 50 training sequences (1,219 views), Oxford Spires~\cite{tao2025spires} 11 sequences of five sites with LiDAR-SLAM ground truth registered to a laser scan, from one fisheye camera undistorted to a 90$^\circ$ pinhole view (20--80 views), and VBR~\cite{brizi2024vbr} the three sequences whose ground truth agrees with the images, cut to 200 views.
We check that the sessions of a scene share one ground-truth frame by comparing the epipolar consistency of cross- and within-session pairs: the three multi-session sites of Oxford Spires and ten groups of ETH3D SLAM pass, the einstein sequences of ETH3D SLAM form two groups offset by 1.1--1.8$^\circ$, the two TUM RGB-D groups are borderline, and VBR is evaluated per sequence.
None of these datasets is in the training data of \paper; Oxford Spires is in the training data of Solv3R.

\paragraph{Paradigms.}
\emph{Global} reconstruction solves all views jointly.
\emph{Incremental} reconstruction adds views in capture order in chunks of ten: each chunk is appended to the latent state from its image encodings, all views so far are refined jointly until the stopping rule fires, and every third chunk is followed by one extra iteration; keeping earlier views fixed was considerably worse on the development sessions.
\emph{Hierarchical} reconstruction splits a sequence recursively into disjoint clusters of at most ten views, at the boundary in the middle 30--70\% across which the encoder tokens of the six neighboring views share the most mutual nearest-neighbor matches.
Leaves are solved globally, and siblings are merged by concatenating their latent states and refining the union; if the latent change $\delta_k$ never exceeds 1.2, the merge has not realigned the right cluster, which is then re-registered from its image encodings, and a merge that does not converge keeps whichever candidate best preserves the relative poses within each cluster.
\emph{Multi-session} reconstruction concatenates the global solutions of all sessions of a scene and refines the union, against a joint solve from the image encodings; only cross-session pairs are scored.

\paragraph{Baselines.}
Solv3R~\cite{kwak2026solv3r} runs its released code and weights in FP32 and reads cameras from its ray maps; this reproduces its published offline ETH3D results (65.4 AUC@3 with 16 calls, 70.5 vs.\ 70.4 with adaptive stopping).
Its settings were selected among 51 configurations on the CroCoDL development sessions: 504-pixel square inputs; 128 calls for global reconstruction; 8 initial views and groups of 16 views with 32 calls each for incremental reconstruction; adaptive stopping on the merge trees of \paper for hierarchical reconstruction, with the right cluster joining from its image encodings, since Solv3R cannot merge two solved states; and, for multi-session, the best of its variants, selected on the evaluation data.
COLMAP runs its global (GLOMAP~\cite{pan2024glomap}), incremental~\cite{schonberger2016sfm}, and hierarchical mappers on the same frames with the FlexGlue matching and AnyCalib intrinsics of the main benchmark; the hierarchical mapper uses leaves of at most ten images, the leaf size of \paper, but, unlike the disjoint clusters of \paper, consecutive leaves overlap by five images, which COLMAP needs to align them when merging.
Only its largest model is scored, every pair with an unregistered view counts as failed (\cref{tab:colmap_registration}), and it has no multi-session merge.

\begin{table}[t]
\centering
\caption{\textbf{COLMAP registration.} Registered views (\%) and sessions without a model or with partial registration.}
\label{tab:colmap_registration}
\setlength{\tabcolsep}{3pt}
\resizebox{\columnwidth}{!}{%
\begin{tabular}{@{}lcccccc@{}}
\toprule
& \multicolumn{3}{c}{Registered views (\%)} & \multicolumn{3}{c}{Sessions without model / partial} \\
\cmidrule(lr){2-4}\cmidrule(lr){5-7}
Dataset & Global & Incr. & Hier. & Global & Incr. & Hier. \\
\midrule
CroCoDL & 99.7 & 94.9 & 58.4 & 0 / 3 & 0 / 26 & 0 / 56 \\
EuRoC & 100.0 & 100.0 & 99.6 & 0 / 0 & 0 / 0 & 0 / 2 \\
ETH3D SLAM & 98.9 & 95.4 & 87.5 & 0 / 6 & 0 / 10 & 1 / 17 \\
Oxford Spires & 99.8 & 95.4 & 80.3 & 0 / 1 & 0 / 5 & 0 / 10 \\
TUM RGB-D & 100.0 & 93.5 & 82.7 & 0 / 0 & 0 / 2 & 0 / 2 \\
VBR & 100.0 & 100.0 & 20.3 & 0 / 0 & 0 / 0 & 0 / 3 \\
7-Scenes & 100.0 & 100.0 & 100.0 & 0 / 0 & 0 / 0 & 0 / 0 \\
Cambridge & 100.0 & 99.9 & 78.0 & 0 / 0 & 0 / 1 & 0 / 9 \\
\bottomrule
\end{tabular}%
}
\end{table}

\paragraph{Further results.}
On TUM RGB-D and VBR (\cref{tab:paradigms_tum_vbr}), \paper leads at AUC@5 in every paradigm and at AUC@1 on VBR; on TUM RGB-D, all methods stay below 3.5 AUC@1, limited by the 1$^\circ$ ground truth.
On 7-Scenes and Cambridge Landmarks, whose SfM ground truth favors SfM-like methods~\cite{brachmann2021limits} (\cref{tab:paradigms_sfmref}), COLMAP is mostly the most accurate method on 7-Scenes, \paper leads at AUC@5 on Cambridge Landmarks, and \paper outperforms Solv3R in every entry.
\paper also has the highest AUC@30 in most settings (\cref{tab:supp_metrics}); mean ATEs are dominated by individual failures, so the table also reports medians, \eg, incremental reconstruction on EuRoC has a mean ATE of 0.326\,m but a median of 0.014\,m, close to COLMAP (0.013\,m).

\begin{table}[t]
\centering
\caption{\textbf{Paradigms on TUM RGB-D and VBR.} Pose AUC (\%); rows as in \cref{tab:paradigms}; \colorbox{tabfirst}{best} per block.}
\label{tab:paradigms_tum_vbr}
\setlength{\tabcolsep}{4pt}
\footnotesize
\begin{tabular}{@{}llcccc@{}}
\toprule
& & \multicolumn{2}{c}{TUM RGB-D} & \multicolumn{2}{c}{VBR} \\
\cmidrule(lr){3-4} \cmidrule(l){5-6}
Paradigm & Method & @1 & @5 & @1 & @5 \\
\midrule
\multirow{3}{*}{Global} & COLMAP & 1.5 & 49.7 & 2.9 & 35.1 \\
& Solv3R & \cellcolor{tabfirst}3.2 & 55.6 & 0.2 & 28.6 \\
& \textbf{\paper} & 2.1 & \cellcolor{tabfirst}59.3 & \cellcolor{tabfirst}7.3 & \cellcolor{tabfirst}62.6 \\
\midrule
\multirow{3}{*}{Incremental} & COLMAP & 1.5 & 48.2 & 6.2 & 39.6 \\
& Solv3R & \cellcolor{tabfirst}3.2 & 55.5 & 0.2 & 28.4 \\
& \textbf{\paper} & 2.1 & \cellcolor{tabfirst}59.2 & \cellcolor{tabfirst}7.0 & \cellcolor{tabfirst}65.1 \\
\midrule
\multirow{3}{*}{Hierarchical} & COLMAP & 1.0 & 38.9 & 0.2 & 2.2 \\
& Solv3R & \cellcolor{tabfirst}3.2 & 55.7 & 0.2 & 26.1 \\
& \textbf{\paper} & 2.1 & \cellcolor{tabfirst}59.1 & \cellcolor{tabfirst}7.2 & \cellcolor{tabfirst}62.0 \\
\midrule
\multirow{4}{*}{Multi-session} & Solv3R merge & \cellcolor{tabfirst}3.0 & 60.3 & -- & -- \\
& {\color{gray}Solv3R joint} & {\color{gray}3.1} & {\color{gray}60.2} & -- & -- \\
& \textbf{\paper} merge & 2.0 & \cellcolor{tabfirst}60.6 & -- & -- \\
& {\color{gray}\textbf{\paper} joint} & {\color{gray}1.8} & {\color{gray}60.3} & -- & -- \\
\bottomrule
\end{tabular}
\end{table}

\begin{table}[t]
\centering
\caption{\textbf{Paradigms on datasets with SfM ground truth.} Pose AUC (\%) on 7-Scenes and Cambridge Landmarks; rows as in \cref{tab:paradigms}; \colorbox{tabfirst}{best} per block.}
\label{tab:paradigms_sfmref}
\setlength{\tabcolsep}{4pt}
\footnotesize
\begin{tabular}{@{}llcccc@{}}
\toprule
& & \multicolumn{2}{c}{7-Scenes} & \multicolumn{2}{c}{Cambridge} \\
\cmidrule(lr){3-4} \cmidrule(l){5-6}
Paradigm & Method & @1 & @5 & @1 & @5 \\
\midrule
\multirow{3}{*}{Global} & COLMAP & \cellcolor{tabfirst}37.9 & \cellcolor{tabfirst}82.1 & \cellcolor{tabfirst}26.1 & 71.2 \\
& Solv3R & 15.6 & 70.5 & 10.6 & 57.5 \\
& \textbf{\paper} & 24.5 & 76.9 & 25.7 & \cellcolor{tabfirst}72.0 \\
\midrule
\multirow{3}{*}{Incremental} & COLMAP & \cellcolor{tabfirst}37.7 & \cellcolor{tabfirst}82.2 & \cellcolor{tabfirst}26.1 & 71.2 \\
& Solv3R & 15.4 & 70.5 & 10.5 & 56.5 \\
& \textbf{\paper} & 24.4 & 76.8 & 25.3 & \cellcolor{tabfirst}71.9 \\
\midrule
\multirow{3}{*}{Hierarchical} & COLMAP & \cellcolor{tabfirst}26.3 & 74.5 & 17.3 & 58.6 \\
& Solv3R & 15.5 & 70.5 & 10.2 & 57.6 \\
& \textbf{\paper} & 23.7 & \cellcolor{tabfirst}75.4 & \cellcolor{tabfirst}25.1 & \cellcolor{tabfirst}71.4 \\
\midrule
\multirow{4}{*}{Multi-session} & Solv3R merge & 20.2 & 77.3 & 15.8 & 62.4 \\
& {\color{gray}Solv3R joint} & {\color{gray}20.1} & {\color{gray}77.2} & {\color{gray}15.1} & {\color{gray}62.2} \\
& \textbf{\paper} merge & \cellcolor{tabfirst}31.2 & \cellcolor{tabfirst}81.6 & \cellcolor{tabfirst}34.2 & \cellcolor{tabfirst}78.2 \\
& {\color{gray}\textbf{\paper} joint} & {\color{gray}31.9} & {\color{gray}81.7} & {\color{gray}34.0} & {\color{gray}77.6} \\
\bottomrule
\end{tabular}
\end{table}

\begin{table*}[t]
\centering
\caption{\textbf{Further paradigm metrics.} AUC@30 and mean / median ATE (m) on the sessions of the paradigm tables; the ATE of COLMAP covers its registered views only. \colorbox{tabfirst}{Best} per metric and row.}
\label{tab:supp_metrics}
\setlength{\tabcolsep}{3pt}
\resizebox{0.8\textwidth}{!}{%
\begin{tabular}{@{}llccccccccc@{}}
\toprule
& & \multicolumn{3}{c}{AUC@30 $\uparrow$} & \multicolumn{3}{c}{Mean ATE $\downarrow$} & \multicolumn{3}{c}{Median ATE $\downarrow$} \\
\cmidrule(lr){3-5} \cmidrule(lr){6-8} \cmidrule(l){9-11}
Dataset & Paradigm & COLMAP & Solv3R & \textbf{\paper} & COLMAP & Solv3R & \textbf{\paper} & COLMAP & Solv3R & \textbf{\paper} \\
\midrule
\multirow{3}{*}{CroCoDL} & Global & 87.3 & 84.7 & \cellcolor{tabfirst}96.8 & 2.08 & 0.437 & \cellcolor{tabfirst}0.153 & 0.689 & 0.242 & \cellcolor{tabfirst}0.036 \\
 & Incremental & 75.1 & 80.8 & \cellcolor{tabfirst}96.0 & 2.67 & 0.608 & \cellcolor{tabfirst}0.193 & 0.183 & 0.296 & \cellcolor{tabfirst}0.034 \\
 & Hierarchical & 39.4 & 84.2 & \cellcolor{tabfirst}95.2 & 1.59 & 0.472 & \cellcolor{tabfirst}0.298 & 0.075 & 0.258 & \cellcolor{tabfirst}0.035 \\
\midrule
\multirow{3}{*}{EuRoC} & Global & \cellcolor{tabfirst}96.8 & 92.3 & 96.5 & \cellcolor{tabfirst}0.021 & 0.076 & 0.022 & 0.013 & 0.062 & \cellcolor{tabfirst}0.012 \\
 & Incremental & \cellcolor{tabfirst}96.8 & 92.2 & 92.4 & \cellcolor{tabfirst}0.021 & 0.077 & 0.326 & \cellcolor{tabfirst}0.013 & 0.063 & 0.014 \\
 & Hierarchical & 93.1 & 92.3 & \cellcolor{tabfirst}96.3 & 0.297 & 0.077 & \cellcolor{tabfirst}0.023 & 0.026 & 0.063 & \cellcolor{tabfirst}0.014 \\
\midrule
\multirow{3}{*}{ETH3D SLAM} & Global & 79.8 & 75.2 & \cellcolor{tabfirst}95.1 & 0.196 & 0.120 & \cellcolor{tabfirst}0.029 & 0.007 & 0.024 & \cellcolor{tabfirst}0.005 \\
 & Incremental & 79.5 & 71.4 & \cellcolor{tabfirst}94.7 & 0.112 & 0.154 & \cellcolor{tabfirst}0.024 & 0.007 & 0.026 & \cellcolor{tabfirst}0.006 \\
 & Hierarchical & 74.0 & 71.1 & \cellcolor{tabfirst}91.6 & \cellcolor{tabfirst}0.061 & 0.177 & 0.075 & 0.010 & 0.025 & \cellcolor{tabfirst}0.006 \\
\midrule
\multirow{3}{*}{Oxford Spires} & Global & 90.3 & 80.7 & \cellcolor{tabfirst}98.2 & 10.57 & 5.22 & \cellcolor{tabfirst}0.247 & 0.301 & 0.885 & \cellcolor{tabfirst}0.147 \\
 & Incremental & 79.2 & 68.9 & \cellcolor{tabfirst}96.1 & 9.41 & 8.90 & \cellcolor{tabfirst}2.10 & \cellcolor{tabfirst}0.131 & 7.07 & 0.167 \\
 & Hierarchical & 64.4 & 75.2 & \cellcolor{tabfirst}98.1 & 3.39 & 9.96 & \cellcolor{tabfirst}0.255 & 0.330 & 0.949 & \cellcolor{tabfirst}0.167 \\
\midrule
\multirow{3}{*}{TUM RGB-D} & Global & 90.2 & 91.7 & \cellcolor{tabfirst}92.9 & 0.025 & 0.018 & \cellcolor{tabfirst}0.012 & 0.019 & 0.018 & \cellcolor{tabfirst}0.013 \\
 & Incremental & 83.5 & 91.7 & \cellcolor{tabfirst}92.8 & 0.058 & 0.018 & \cellcolor{tabfirst}0.013 & 0.018 & 0.018 & \cellcolor{tabfirst}0.013 \\
 & Hierarchical & 71.7 & 91.8 & \cellcolor{tabfirst}92.8 & 0.081 & 0.017 & \cellcolor{tabfirst}0.013 & 0.022 & 0.019 & \cellcolor{tabfirst}0.014 \\
\midrule
\multirow{3}{*}{VBR} & Global & 63.3 & 79.8 & \cellcolor{tabfirst}93.7 & 63.79 & 7.69 & \cellcolor{tabfirst}1.64 & 68.92 & 8.18 & \cellcolor{tabfirst}0.900 \\
 & Incremental & 53.9 & 80.5 & \cellcolor{tabfirst}94.1 & 70.05 & 7.49 & \cellcolor{tabfirst}1.42 & 71.32 & 8.72 & \cellcolor{tabfirst}1.41 \\
 & Hierarchical & 3.9 & 74.9 & \cellcolor{tabfirst}93.6 & \cellcolor{tabfirst}1.32 & 14.02 & 1.66 & 1.24 & 9.38 & \cellcolor{tabfirst}0.976 \\
\midrule
\multirow{3}{*}{7-Scenes} & Global & \cellcolor{tabfirst}96.8 & 94.7 & 95.9 & \cellcolor{tabfirst}0.010 & 0.013 & 0.011 & \cellcolor{tabfirst}0.010 & 0.012 & \cellcolor{tabfirst}0.010 \\
 & Incremental & \cellcolor{tabfirst}96.8 & 94.7 & 95.9 & \cellcolor{tabfirst}0.010 & 0.013 & 0.011 & \cellcolor{tabfirst}0.010 & 0.012 & \cellcolor{tabfirst}0.010 \\
 & Hierarchical & 93.9 & \cellcolor{tabfirst}94.7 & 94.1 & 0.035 & \cellcolor{tabfirst}0.013 & 0.035 & 0.012 & 0.012 & \cellcolor{tabfirst}0.011 \\
\midrule
\multirow{3}{*}{Cambridge} & Global & 92.8 & 88.6 & \cellcolor{tabfirst}93.3 & 3.25 & 1.57 & \cellcolor{tabfirst}0.486 & \cellcolor{tabfirst}0.220 & 0.397 & 0.244 \\
 & Incremental & 92.8 & 88.0 & \cellcolor{tabfirst}93.3 & 2.12 & 3.33 & \cellcolor{tabfirst}0.645 & \cellcolor{tabfirst}0.231 & 0.378 & 0.248 \\
 & Hierarchical & 80.0 & 88.6 & \cellcolor{tabfirst}92.3 & 4.07 & \cellcolor{tabfirst}1.60 & 3.07 & 0.277 & 0.372 & \cellcolor{tabfirst}0.262 \\
\bottomrule
\end{tabular}%
}
\end{table*}

Including the eight CroCoDL development sessions changes every result by at most 1.2 AUC@5 (\cref{tab:paradigms_croco64}), and merging the separately solved sessions of a whole location (14--21 sessions, 574--2{,}052 views) matches solving them jointly (\cref{tab:paradigms_wholelocation}).
From 50 to 1{,}600 frames, global reconstruction stays within 0.8 AUC@5 on EuRoC and improves from 75.6 to 87.7 AUC@5 on CroCoDL (\cref{tab:paradigms_scaling}); a 1{,}600-frame solve takes 4.7--7.8\,h on one A100 with host offloading, whereas Solv3R runs out of memory at 3{,}072 frames.
\paper is also more accurate than Solv3R in each of Solv3R's own inference schemes, streaming and 32-view subset updates (\cref{tab:paradigms_schemes}), and denser frames do not close the gap of 37--40 AUC@5 (\cref{tab:paradigms_density}).

\begin{table}[t]
\centering
\caption{\textbf{All 64 CroCoDL sessions}, including the eight development sessions: pose AUC (\%).}
\label{tab:paradigms_croco64}
\setlength{\tabcolsep}{3pt}
\resizebox{\columnwidth}{!}{%
\begin{tabular}{@{}lcccccc@{}}
\toprule
& \multicolumn{2}{c}{COLMAP} & \multicolumn{2}{c}{Solv3R} & \multicolumn{2}{c}{\textbf{\paper}} \\
\cmidrule(lr){2-3}\cmidrule(lr){4-5}\cmidrule(lr){6-7}
Paradigm & AUC@1 & AUC@5 & AUC@1 & AUC@5 & AUC@1 & AUC@5 \\
\midrule
Global & 37.3 & 71.5 & 3.6 & 45.5 & 38.3 & 83.5 \\
Incremental & 32.8 & 64.2 & 3.5 & 43.2 & 37.9 & 82.8 \\
Hierarchical & 9.9 & 29.6 & 3.6 & 45.0 & 37.5 & 82.2 \\
\bottomrule
\end{tabular}%
}
\end{table}

\begin{table}[t]
\centering
\caption{\textbf{Multi-session reconstruction of whole CroCoDL locations.} Cross-session pose AUC (\%) when merging all sessions of a location, compared with solving them jointly.}
\label{tab:paradigms_wholelocation}
\setlength{\tabcolsep}{3pt}
\resizebox{\columnwidth}{!}{%
\begin{tabular}{@{}lrrcccc@{}}
\toprule
& & & \multicolumn{2}{c}{\textbf{\paper} merge} & \multicolumn{2}{c}{\textbf{\paper} joint} \\
\cmidrule(lr){4-5}\cmidrule(lr){6-7}
Location & Sessions & Views & AUC@1 & AUC@5 & AUC@1 & AUC@5 \\
\midrule
B3 & 14 & 702 & 52.9 & 89.7 & 55.7 & 90.2 \\
B5 & 15 & 775 & 49.1 & 87.0 & 48.4 & 86.9 \\
D2 & 14 & 574 & 48.5 & 87.4 & 47.2 & 87.1 \\
GRANDE & 21 & 2{,}052 & 51.3 & 88.2 & 51.2 & 87.5 \\
\bottomrule
\end{tabular}%
}
\end{table}

\begin{table}[t]
\centering
\caption{\textbf{Scaling of global reconstruction} on one A100 (80\,GB): pose AUC@5 (\%), time, and peak GPU memory versus the number of frames; offload keeps activations in host memory. Solv3R runs out of memory at 3{,}072 frames.}
\label{tab:paradigms_scaling}
\setlength{\tabcolsep}{3pt}
\resizebox{\columnwidth}{!}{%
\begin{tabular}{@{}lrcccccc@{}}
\toprule
& & \multicolumn{4}{c}{\textbf{\paper}} & \multicolumn{2}{c}{Solv3R} \\
\cmidrule(lr){3-6}\cmidrule(lr){7-8}
Sequence & Frames & AUC@5 & Time (h) & Peak (GiB) & Offload & AUC@5 & Peak (GiB) \\
\midrule
EuRoC MH01 & 50 & 66.3 & 0.01 & 8.2 & no & 53.2 & 3.1 \\
 & 100 & 66.3 & 0.03 & 12.1 & no & 55.0 & 4.5 \\
 & 200 & 67.0 & 0.08 & 20.0 & no & 55.3 & 8.5 \\
 & 400 & 67.0 & 0.30 & 36.6 & no & 55.1 & 16.5 \\
 & 800 & 67.1 & 1.47 & 49.7 & no & 54.7 & 32.5 \\
 & 1{,}600 & 67.1 & 4.65 & 50.2 & yes & 54.0 & 64.6 \\
\midrule
EuRoC V1\_01 & 50 & 73.9 & 0.01 & 8.2 & no & 62.4 & 3.1 \\
 & 100 & 73.7 & 0.03 & 12.1 & no & 63.0 & 4.5 \\
 & 200 & 73.8 & 0.08 & 20.0 & no & 63.8 & 8.5 \\
 & 400 & 73.6 & 0.30 & 36.6 & no & 64.5 & 16.5 \\
 & 800 & 73.4 & 1.53 & 49.7 & no & 64.7 & 32.5 \\
 & 1{,}600 & 73.3 & 4.65 & 50.2 & yes & 64.6 & 64.6 \\
\midrule
CroCoDL GRANDE & 50 & 75.6 & 0.01 & 9.5 & no & 36.2 & 3.1 \\
 & 100 & 77.9 & 0.04 & 14.7 & no & 39.3 & 4.5 \\
 & 200 & 83.3 & 0.14 & 25.2 & no & 46.8 & 8.5 \\
 & 400 & 87.1 & 0.51 & 47.3 & no & 47.6 & 16.5 \\
 & 800 & 87.8 & 2.40 & 42.4 & no & 47.4 & 32.5 \\
 & 1{,}600 & 87.7 & 7.75 & 65.5 & yes & 47.8 & 64.6 \\
\bottomrule
\end{tabular}%
}
\end{table}

\begin{table}[t]
\centering
\caption{\textbf{Inference schemes of Solv3R run with both solvers.} Pose AUC@5 (\%) on the 12 held-out sessions of the 20-session CroCoDL set.}
\label{tab:paradigms_schemes}
\setlength{\tabcolsep}{3pt}
\resizebox{\columnwidth}{!}{%
\begin{tabular}{@{}lcc@{}}
\toprule
Scheme & Solv3R & \textbf{\paper} \\
\midrule
Global reconstruction (reference) & 51.1 & 87.7 \\
Streaming, settings of Solv3R (arrival / exit) & 8.2 / 9.1 & 44.8 / 44.5 \\
Streaming, best setting (arrival / exit) & 12.5 / 20.9 & 71.3 / 76.0 \\
Subset updates, 32 views per call & 49.4 & 84.7 \\
Random insertion order (3 seeds) & 41.5--45.4 & 77.4--79.0 \\
\bottomrule
\end{tabular}%
}
\end{table}

\begin{table}[t]
\centering
\caption{\textbf{Frame density.} Pose AUC@5 (\%) on the 20-session CroCoDL set for consecutive frames and for chains with a target covisibility of 0.5 and 0.3 (ours).}
\label{tab:paradigms_density}
\setlength{\tabcolsep}{3pt}
\resizebox{0.8\columnwidth}{!}{%
\begin{tabular}{@{}lcccccc@{}}
\toprule
& \multicolumn{3}{c}{Solv3R} & \multicolumn{3}{c}{\textbf{\paper}} \\
\cmidrule(lr){2-4}\cmidrule(lr){5-7}
Frames & Global & Incr. & Hier. & Global & Incr. & Hier. \\
\midrule
Consecutive frames & 46.0 & 45.6 & 45.2 & 84.3 & 84.1 & 82.3 \\
Covisibility 0.5 & 47.9 & 45.8 & 46.7 & 85.7 & 85.5 & 85.8 \\
Covisibility 0.3 & 48.9 & 46.8 & 46.4 & 86.6 & 86.5 & 86.1 \\
\bottomrule
\end{tabular}%
}
\end{table}

\section{Per-Dataset Results}
\label{sec:supp_tdx_per_dataset}
The following tables break \cref{tab:main,tab:supp_long_context} down by dataset, with the TDX benchmark and the three long-context bands side by side as in \cref{tab:main}; columns a dataset provides no data for (dense metrics without dense ground truth, bands without sequences) are omitted. Each dataset averages its source profiles and view counts (TDX) or its sequences (long context), so that averaging the tables over the datasets gives \cref{tab:main,tab:supp_long_context}. For the 11 datasets whose scenes all have at most 2{,}048 frames, a \emph{full collection} block adds every scene of the dataset, each processed whole, averaged over the scenes; a method that fails on any scene (over its frame cap or out of memory) is not reported (--). On the seven datasets whose scenes all have at most 512 frames, it equals the 2--512-frame band and replaces it. Entries can differ between the bands and the full collection: MUSt3R is not run on the 1{,}025--2{,}048-frame band, and methods with small frame caps fit the subsampled scenes of a band but not every whole scene (\cref{tab:supp_lc_coverage}). The four MP-SfM test splits of SMERF~\cite{pataki2025mpsfm} are subsets of the same SMERF captures; they enter only the 2--512-frame band, as separate entries next to the full captures.


\begin{table}[t]
\centering
\caption{\textbf{ETH3D test}~\cite{schops2017eth3d}. TDX: 12 scenes, 756 image sets of 2--48 views; full collection: 12 scenes. Rows and colors as in \cref{tab:main}.}
\label{tab:supp_per_dataset_eth3d_test}
\setlength{\tabcolsep}{3pt}
{%
\resizebox{\ifdim\width>\columnwidth\columnwidth\else\width\fi}{!}{%
\begin{tabular}{@{}lccc|cc||ccc@{}}
\toprule
& \multicolumn{5}{c||}{\textbf{TDX} (2--128 views)} & \multicolumn{3}{c}{\textbf{Long context}} \\
& \multicolumn{3}{c|}{Pose AUC $\uparrow$} &  & \multicolumn{1}{c||}{} & \multicolumn{3}{c}{Full collection} \\
\textbf{Method} & @1 & @5 & @30 & ATE $\downarrow$ & Ray $\downarrow$ & @1 $\uparrow$ & @5 $\uparrow$ & @30 $\uparrow$ \\
\midrule
COLMAP~\cite{schonberger2016sfm} & 55.9 & 82.0 & 91.3 & 3.87 & 3.83 & 68.9 & 92.6 & 98.7 \\
COLMAP (full res.)~\cite{schonberger2016sfm} & \cellcolor{tabsecond}68.8 & 88.2 & 94.3 & 3.25 & 5.30 & \cellcolor{tabfirst}83.8 & \cellcolor{tabfirst}96.5 & \cellcolor{tabfirst}99.4 \\
GLOMAP~\cite{pan2024glomap} & 60.7 & 87.0 & 96.3 & \cellcolor{tabsecond}1.73 & 1.37 & 72.9 & 92.5 & 98.2 \\
GLOMAP (full res.)~\cite{pan2024glomap} & \cellcolor{tabfirst}70.1 & \cellcolor{tabfirst}90.2 & \cellcolor{tabsecond}96.8 & 2.19 & 1.24 & \cellcolor{tabsecond}81.1 & \cellcolor{tabsecond}95.8 & \cellcolor{tabsecond}99.3 \\
GLUEMAP~\cite{pan2026gluemap} & 27.0 & 70.7 & 93.1 & 2.00 & 0.62 & 28.0 & 74.8 & 95.2 \\
\bottomrule
\end{tabular}%
}%
}
\end{table}

\begin{table}[t]
\centering
\caption{\textbf{RealEstate10K}~\cite{zhou2018stereo}. TDX: 10 scenes, 1,330 image sets of 2--128 views; full collection: 10 scenes. Rows and colors as in \cref{tab:main}.}
\label{tab:supp_per_dataset_realestate10k_test}
\setlength{\tabcolsep}{3pt}
{%
\resizebox{\ifdim\width>\columnwidth\columnwidth\else\width\fi}{!}{%
\begin{tabular}{@{}lccc|cc||ccc@{}}
\toprule
& \multicolumn{5}{c||}{\textbf{TDX} (2--128 views)} & \multicolumn{3}{c}{\textbf{Long context}} \\
& \multicolumn{3}{c|}{Pose AUC $\uparrow$} &  & \multicolumn{1}{c||}{} & \multicolumn{3}{c}{Full collection} \\
\textbf{Method} & @1 & @5 & @30 & ATE $\downarrow$ & Ray $\downarrow$ & @1 $\uparrow$ & @5 $\uparrow$ & @30 $\uparrow$ \\
\midrule
COLMAP~\cite{schonberger2016sfm} & 15.1 & 42.9 & 60.9 & 21.34 & 37.51 & 17.9 & 50.5 & 74.8 \\
COLMAP (full res.)~\cite{schonberger2016sfm} & 15.3 & 42.4 & 58.8 & 26.93 & 48.02 & 17.6 & 60.5 & 79.1 \\
GLOMAP~\cite{pan2024glomap} & 26.0 & 71.0 & 93.4 & 1.89 & 3.31 & 19.4 & 69.9 & 94.7 \\
GLOMAP (full res.)~\cite{pan2024glomap} & 28.7 & 73.0 & 94.1 & 1.63 & 3.02 & 23.9 & 71.3 & 92.1 \\
GLUEMAP~\cite{pan2026gluemap} & 32.4 & 72.2 & 94.1 & \cellcolor{tabsecond}1.15 & 3.22 & \cellcolor{tabsecond}37.0 & 77.0 & 95.0 \\
\bottomrule
\end{tabular}%
}%
}
\end{table}

\begin{table*}[t]
\centering
\caption{\textbf{7-Scenes}~\cite{shotton2013scene}. TDX: 46 scenes, 6,440 image sets of 2--128 views; long context: 46 / 40 sequences; full collection: 46 scenes. Rows and colors as in \cref{tab:main}.}
\label{tab:supp_per_dataset_seven_scenes}
\setlength{\tabcolsep}{3pt}
\resizebox*{!}{\ifdim\totalheight>0.42\textheight0.42\textheight\else\totalheight\fi}{%
\resizebox{\ifdim\width>\textwidth\textwidth\else\width\fi}{!}{%
\begin{tabular}{@{}lccc|cc|cc|cc||cccc|cccc|cccc@{}}
\toprule
& \multicolumn{9}{c||}{\textbf{TDX} (2--128 views)} & \multicolumn{12}{c}{\textbf{Long context}} \\
& \multicolumn{3}{c|}{Pose AUC $\uparrow$} &  & \multicolumn{1}{c|}{} & \multicolumn{2}{c|}{Depth} & \multicolumn{2}{c||}{Point map} & \multicolumn{4}{c|}{2--512 frames} & \multicolumn{4}{c|}{513--1,024 frames} & \multicolumn{4}{c}{Full collection} \\
\textbf{Method} & @1 & @5 & @30 & ATE $\downarrow$ & Ray $\downarrow$ & Rel $\downarrow$ & Inl $\uparrow$ & Rel $\downarrow$ & Inl $\uparrow$ & @1 $\uparrow$ & @5 $\uparrow$ & @30 $\uparrow$ & Pt Inl $\uparrow$ & @1 $\uparrow$ & @5 $\uparrow$ & @30 $\uparrow$ & Pt Inl $\uparrow$ & @1 $\uparrow$ & @5 $\uparrow$ & @30 $\uparrow$ & Pt Inl $\uparrow$ \\
\midrule
COLMAP~\cite{schonberger2016sfm} & 25.0 & 61.2 & 84.3 & 4.92 & 8.84 & -- & -- & -- & -- & \cellcolor{tabsecond}25.5 & \cellcolor{tabsecond}72.4 & 93.3 & -- & \cellcolor{tabsecond}33.9 & \cellcolor{tabfirst}79.4 & \cellcolor{tabfirst}96.1 & -- & \cellcolor{tabsecond}30.9 & \cellcolor{tabsecond}76.3 & \cellcolor{tabfirst}95.5 & -- \\
COLMAP (full res.)~\cite{schonberger2016sfm} & \cellcolor{tabsecond}25.5 & 61.7 & 84.7 & 4.85 & 8.74 & -- & -- & -- & -- & \cellcolor{tabfirst}26.3 & \cellcolor{tabfirst}73.3 & \cellcolor{tabsecond}93.5 & -- & \cellcolor{tabfirst}34.4 & \cellcolor{tabsecond}79.0 & \cellcolor{tabsecond}95.8 & -- & \cellcolor{tabfirst}31.5 & \cellcolor{tabfirst}76.6 & \cellcolor{tabsecond}95.3 & -- \\
GLOMAP~\cite{pan2024glomap} & 25.3 & 63.4 & 89.2 & 1.31 & 2.17 & -- & -- & -- & -- & 20.6 & 67.5 & 91.2 & -- & 23.8 & 73.4 & 94.6 & -- & 21.3 & 68.8 & 92.5 & -- \\
GLOMAP (full res.)~\cite{pan2024glomap} & \cellcolor{tabfirst}25.6 & \cellcolor{tabsecond}63.6 & 89.3 & 1.25 & 2.03 & -- & -- & -- & -- & 21.7 & 69.1 & 92.2 & -- & 25.6 & 75.2 & 95.2 & -- & 23.1 & 71.3 & 93.9 & -- \\
\bottomrule
\end{tabular}%
}%
}
\vspace{1.2em}
\caption{\textbf{CroCoDL}~\cite{blum2025crocodl}. TDX: 64 scenes, 17,640 image sets of 2--128 views; long context: 30 / 45 / 10 sequences. Rows and colors as in \cref{tab:main}.}
\label{tab:supp_per_dataset_croco_dl}
\setlength{\tabcolsep}{3pt}
\resizebox*{!}{\ifdim\totalheight>0.42\textheight0.42\textheight\else\totalheight\fi}{%
\resizebox{\ifdim\width>\textwidth\textwidth\else\width\fi}{!}{%
\begin{tabular}{@{}lccc|cc||ccc|ccc|ccc@{}}
\toprule
& \multicolumn{5}{c||}{\textbf{TDX} (2--128 views)} & \multicolumn{9}{c}{\textbf{Long context}} \\
& \multicolumn{3}{c|}{Pose AUC $\uparrow$} &  & \multicolumn{1}{c||}{} & \multicolumn{3}{c|}{2--512 frames} & \multicolumn{3}{c|}{513--1,024 frames} & \multicolumn{3}{c}{1,025--2,048 frames} \\
\textbf{Method} & @1 & @5 & @30 & ATE $\downarrow$ & Ray $\downarrow$ & @1 $\uparrow$ & @5 $\uparrow$ & @30 $\uparrow$ & @1 $\uparrow$ & @5 $\uparrow$ & @30 $\uparrow$ & @1 $\uparrow$ & @5 $\uparrow$ & @30 $\uparrow$ \\
\midrule
COLMAP~\cite{schonberger2016sfm} & 26.5 & 59.0 & 73.9 & 11.54 & 7.20 & 43.2 & 78.0 & 89.9 & 45.1 & 79.9 & 90.0 & 46.5 & 83.9 & 94.3 \\
COLMAP (full res.)~\cite{schonberger2016sfm} & 29.1 & 64.9 & 80.8 & 9.49 & 12.76 & \cellcolor{tabfirst}47.2 & \cellcolor{tabsecond}83.3 & \cellcolor{tabsecond}95.7 & \cellcolor{tabfirst}46.5 & \cellcolor{tabsecond}83.8 & \cellcolor{tabsecond}95.4 & 47.1 & \cellcolor{tabsecond}86.8 & \cellcolor{tabfirst}97.7 \\
GLOMAP~\cite{pan2024glomap} & \cellcolor{tabsecond}32.3 & \cellcolor{tabsecond}73.3 & 91.9 & 3.40 & 1.02 & 42.9 & 77.4 & 91.9 & 44.6 & 81.2 & 93.9 & \cellcolor{tabfirst}49.0 & \cellcolor{tabfirst}87.3 & \cellcolor{tabfirst}97.7 \\
GLOMAP (full res.)~\cite{pan2024glomap} & 31.3 & 72.5 & 91.8 & 3.46 & 1.07 & \cellcolor{tabsecond}47.0 & 83.0 & 95.6 & \cellcolor{tabsecond}45.7 & 81.6 & 93.1 & \cellcolor{tabsecond}48.0 & 86.3 & \cellcolor{tabsecond}97.3 \\
GLUEMAP~\cite{pan2026gluemap} & 20.7 & 67.1 & 92.1 & 2.33 & 0.76 & 17.5 & 66.8 & 93.5 & 15.0 & 63.2 & 91.9 & 15.9 & 70.6 & 94.4 \\
\bottomrule
\end{tabular}%
}%
}
\end{table*}

\begin{table*}[t]
\centering
\caption{\textbf{CroCoDL multi-session}~\cite{blum2025crocodl}. TDX: 4 scenes, 560 image sets of 2--128 views; long context: 4 / 4 / 4 sequences. Rows and colors as in \cref{tab:main}.}
\label{tab:supp_per_dataset_crocodl_multi}
\setlength{\tabcolsep}{3pt}
\resizebox*{!}{\ifdim\totalheight>0.42\textheight0.42\textheight\else\totalheight\fi}{%
\resizebox{\ifdim\width>\textwidth\textwidth\else\width\fi}{!}{%
\begin{tabular}{@{}lccc|cc||ccc|ccc|ccc@{}}
\toprule
& \multicolumn{5}{c||}{\textbf{TDX} (2--128 views)} & \multicolumn{9}{c}{\textbf{Long context}} \\
& \multicolumn{3}{c|}{Pose AUC $\uparrow$} &  & \multicolumn{1}{c||}{} & \multicolumn{3}{c|}{2--512 frames} & \multicolumn{3}{c|}{513--1,024 frames} & \multicolumn{3}{c}{1,025--2,048 frames} \\
\textbf{Method} & @1 & @5 & @30 & ATE $\downarrow$ & Ray $\downarrow$ & @1 $\uparrow$ & @5 $\uparrow$ & @30 $\uparrow$ & @1 $\uparrow$ & @5 $\uparrow$ & @30 $\uparrow$ & @1 $\uparrow$ & @5 $\uparrow$ & @30 $\uparrow$ \\
\midrule
COLMAP~\cite{schonberger2016sfm} & 16.8 & 51.5 & 68.4 & 25.02 & 26.39 & \cellcolor{tabsecond}50.5 & \cellcolor{tabsecond}84.3 & 93.2 & \cellcolor{tabfirst}55.4 & \cellcolor{tabfirst}86.7 & \cellcolor{tabfirst}95.0 & \cellcolor{tabsecond}63.8 & \cellcolor{tabsecond}89.9 & \cellcolor{tabsecond}96.7 \\
COLMAP (full res.)~\cite{schonberger2016sfm} & 16.6 & 50.6 & 67.2 & 24.92 & 29.90 & \cellcolor{tabfirst}50.8 & \cellcolor{tabfirst}86.0 & \cellcolor{tabfirst}95.2 & \cellcolor{tabsecond}55.3 & \cellcolor{tabsecond}86.5 & \cellcolor{tabsecond}94.7 & \cellcolor{tabfirst}64.0 & \cellcolor{tabfirst}90.5 & \cellcolor{tabfirst}97.1 \\
GLOMAP~\cite{pan2024glomap} & \cellcolor{tabsecond}16.9 & \cellcolor{tabsecond}52.0 & 70.9 & 26.57 & 17.93 & 43.2 & 79.0 & 92.5 & 47.0 & 78.4 & 91.0 & 49.9 & 70.6 & 83.7 \\
GLOMAP (full res.)~\cite{pan2024glomap} & 15.9 & 49.6 & 68.3 & 28.98 & 21.13 & 44.7 & 80.1 & 91.5 & 45.5 & 74.5 & 88.8 & 58.5 & 85.8 & 94.2 \\
GLUEMAP~\cite{pan2026gluemap} & 7.6 & 22.8 & 50.7 & 40.63 & 3.80 & 7.2 & 39.8 & 68.3 & 15.5 & 51.2 & 77.4 & 34.0 & 65.9 & 82.0 \\
\bottomrule
\end{tabular}%
}%
}
\vspace{1.2em}
\caption{\textbf{DL3DV}~\cite{ling2024dl3dv}. TDX: 127 scenes, 35,560 image sets of 2--128 views; long context: 127 / 127 / 89 sequences. Rows and colors as in \cref{tab:main}.}
\label{tab:supp_per_dataset_dl3dv_2026}
\setlength{\tabcolsep}{3pt}
\resizebox*{!}{\ifdim\totalheight>0.42\textheight0.42\textheight\else\totalheight\fi}{%
\resizebox{\ifdim\width>\textwidth\textwidth\else\width\fi}{!}{%
\begin{tabular}{@{}lccc|cc||ccc|ccc|ccc@{}}
\toprule
& \multicolumn{5}{c||}{\textbf{TDX} (2--128 views)} & \multicolumn{9}{c}{\textbf{Long context}} \\
& \multicolumn{3}{c|}{Pose AUC $\uparrow$} &  & \multicolumn{1}{c||}{} & \multicolumn{3}{c|}{2--512 frames} & \multicolumn{3}{c|}{513--1,024 frames} & \multicolumn{3}{c}{1,025--2,048 frames} \\
\textbf{Method} & @1 & @5 & @30 & ATE $\downarrow$ & Ray $\downarrow$ & @1 $\uparrow$ & @5 $\uparrow$ & @30 $\uparrow$ & @1 $\uparrow$ & @5 $\uparrow$ & @30 $\uparrow$ & @1 $\uparrow$ & @5 $\uparrow$ & @30 $\uparrow$ \\
\midrule
COLMAP~\cite{schonberger2016sfm} & 55.3 & 78.9 & 87.8 & 6.00 & 9.98 & 67.8 & 90.8 & 97.2 & 69.0 & 91.5 & 97.7 & 67.2 & 89.5 & 96.3 \\
COLMAP (full res.)~\cite{schonberger2016sfm} & \cellcolor{tabsecond}62.6 & 83.7 & 90.1 & 6.45 & 10.85 & \cellcolor{tabfirst}73.8 & \cellcolor{tabfirst}92.4 & \cellcolor{tabsecond}97.8 & \cellcolor{tabfirst}75.5 & \cellcolor{tabfirst}93.4 & \cellcolor{tabfirst}98.5 & \cellcolor{tabfirst}75.5 & \cellcolor{tabfirst}92.9 & \cellcolor{tabfirst}98.1 \\
GLOMAP~\cite{pan2024glomap} & 59.4 & 87.3 & 97.0 & 1.10 & 1.05 & 59.9 & 87.4 & 96.3 & 61.6 & 89.2 & 97.6 & 60.7 & 88.4 & 97.2 \\
GLOMAP (full res.)~\cite{pan2024glomap} & \cellcolor{tabfirst}66.0 & \cellcolor{tabfirst}90.0 & \cellcolor{tabsecond}97.7 & 0.84 & 0.92 & \cellcolor{tabsecond}71.4 & \cellcolor{tabsecond}91.6 & 97.6 & \cellcolor{tabsecond}73.1 & \cellcolor{tabsecond}92.6 & \cellcolor{tabsecond}98.3 & \cellcolor{tabsecond}72.8 & \cellcolor{tabsecond}92.2 & \cellcolor{tabsecond}98.0 \\
GLUEMAP~\cite{pan2026gluemap} & 55.9 & 85.6 & 96.8 & \cellcolor{tabsecond}0.66 & 0.83 & 65.8 & 90.2 & 97.1 & 66.8 & 90.6 & 97.4 & 66.1 & 89.7 & 96.8 \\
\bottomrule
\end{tabular}%
}%
}
\end{table*}

\begin{table*}[t]
\centering
\caption{\textbf{DTU}~\cite{jensen2014dtu}. TDX: 124 scenes, 12,152 image sets of 2--48 views; full collection: 124 scenes. Rows and colors as in \cref{tab:main}.}
\label{tab:supp_per_dataset_dtu}
\setlength{\tabcolsep}{3pt}
\resizebox*{!}{\ifdim\totalheight>0.42\textheight0.42\textheight\else\totalheight\fi}{%
\resizebox{\ifdim\width>\textwidth\textwidth\else\width\fi}{!}{%
\begin{tabular}{@{}lccc|cc|cc|cc||cccc@{}}
\toprule
& \multicolumn{9}{c||}{\textbf{TDX} (2--128 views)} & \multicolumn{4}{c}{\textbf{Long context}} \\
& \multicolumn{3}{c|}{Pose AUC $\uparrow$} &  & \multicolumn{1}{c|}{} & \multicolumn{2}{c|}{Depth} & \multicolumn{2}{c||}{Point map} & \multicolumn{4}{c}{Full collection} \\
\textbf{Method} & @1 & @5 & @30 & ATE $\downarrow$ & Ray $\downarrow$ & Rel $\downarrow$ & Inl $\uparrow$ & Rel $\downarrow$ & Inl $\uparrow$ & @1 $\uparrow$ & @5 $\uparrow$ & @30 $\uparrow$ & Pt Inl $\uparrow$ \\
\midrule
COLMAP~\cite{schonberger2016sfm} & 65.0 & 87.0 & 97.2 & 0.28 & 0.77 & -- & -- & -- & -- & 78.3 & \cellcolor{tabsecond}95.6 & \cellcolor{tabsecond}99.3 & -- \\
COLMAP (full res.)~\cite{schonberger2016sfm} & \cellcolor{tabsecond}68.8 & 87.8 & 97.3 & 0.26 & 0.73 & -- & -- & -- & -- & \cellcolor{tabsecond}83.0 & \cellcolor{tabfirst}96.6 & \cellcolor{tabfirst}99.4 & -- \\
GLOMAP~\cite{pan2024glomap} & 66.2 & 87.3 & 97.3 & 0.30 & 0.73 & -- & -- & -- & -- & 77.2 & 94.9 & 98.9 & -- \\
GLOMAP (full res.)~\cite{pan2024glomap} & \cellcolor{tabfirst}69.4 & 87.9 & 97.3 & 0.28 & 0.74 & -- & -- & -- & -- & \cellcolor{tabfirst}83.2 & \cellcolor{tabfirst}96.6 & \cellcolor{tabfirst}99.4 & -- \\
GLUEMAP~\cite{pan2026gluemap} & 52.4 & 78.6 & 94.4 & 0.57 & 0.99 & -- & -- & -- & -- & 75.5 & 94.6 & 99.0 & -- \\
\bottomrule
\end{tabular}%
}%
}
\vspace{1.2em}
\caption{\textbf{DyCheck}~\cite{gao2022dycheck}. TDX: 12 scenes, 1,680 image sets of 2--128 views; full collection: 12 scenes. Rows and colors as in \cref{tab:main}.}
\label{tab:supp_per_dataset_vo_dycheck}
\setlength{\tabcolsep}{3pt}
\resizebox*{!}{\ifdim\totalheight>0.42\textheight0.42\textheight\else\totalheight\fi}{%
\resizebox{\ifdim\width>\textwidth\textwidth\else\width\fi}{!}{%
\begin{tabular}{@{}lccc|cc|cc|cc||cccc@{}}
\toprule
& \multicolumn{9}{c||}{\textbf{TDX} (2--128 views)} & \multicolumn{4}{c}{\textbf{Long context}} \\
& \multicolumn{3}{c|}{Pose AUC $\uparrow$} &  & \multicolumn{1}{c|}{} & \multicolumn{2}{c|}{Depth} & \multicolumn{2}{c||}{Point map} & \multicolumn{4}{c}{Full collection} \\
\textbf{Method} & @1 & @5 & @30 & ATE $\downarrow$ & Ray $\downarrow$ & Rel $\downarrow$ & Inl $\uparrow$ & Rel $\downarrow$ & Inl $\uparrow$ & @1 $\uparrow$ & @5 $\uparrow$ & @30 $\uparrow$ & Pt Inl $\uparrow$ \\
\midrule
COLMAP~\cite{schonberger2016sfm} & 17.3 & 47.5 & 80.0 & 2.74 & 5.23 & -- & -- & -- & -- & 14.8 & 48.0 & 80.2 & -- \\
COLMAP (full res.)~\cite{schonberger2016sfm} & 21.4 & 53.4 & 82.8 & 2.64 & 4.97 & -- & -- & -- & -- & 20.3 & 53.7 & 83.0 & -- \\
GLOMAP~\cite{pan2024glomap} & 22.1 & 57.1 & 86.3 & 1.35 & 2.71 & -- & -- & -- & -- & 17.7 & 57.8 & 88.5 & -- \\
GLOMAP (full res.)~\cite{pan2024glomap} & \cellcolor{tabsecond}22.8 & 56.0 & 83.4 & 1.87 & 3.12 & -- & -- & -- & -- & 22.9 & 60.9 & 89.2 & -- \\
GLUEMAP~\cite{pan2026gluemap} & 22.3 & \cellcolor{tabsecond}59.6 & 88.7 & 0.34 & 1.13 & -- & -- & -- & -- & \cellcolor{tabsecond}25.3 & \cellcolor{tabsecond}68.4 & \cellcolor{tabsecond}93.2 & -- \\
\bottomrule
\end{tabular}%
}%
}
\end{table*}

\begin{table*}[t]
\centering
\caption{\textbf{ETH3D}~\cite{schops2017eth3d}. TDX: 13 scenes, 924 image sets of 2--32 views; full collection: 13 scenes. Rows and colors as in \cref{tab:main}.}
\label{tab:supp_per_dataset_eth3d}
\setlength{\tabcolsep}{3pt}
\resizebox*{!}{\ifdim\totalheight>0.42\textheight0.42\textheight\else\totalheight\fi}{%
\resizebox{\ifdim\width>\textwidth\textwidth\else\width\fi}{!}{%
\begin{tabular}{@{}lccc|cc|cc|cc||cccc@{}}
\toprule
& \multicolumn{9}{c||}{\textbf{TDX} (2--128 views)} & \multicolumn{4}{c}{\textbf{Long context}} \\
& \multicolumn{3}{c|}{Pose AUC $\uparrow$} &  & \multicolumn{1}{c|}{} & \multicolumn{2}{c|}{Depth} & \multicolumn{2}{c||}{Point map} & \multicolumn{4}{c}{Full collection} \\
\textbf{Method} & @1 & @5 & @30 & ATE $\downarrow$ & Ray $\downarrow$ & Rel $\downarrow$ & Inl $\uparrow$ & Rel $\downarrow$ & Inl $\uparrow$ & @1 $\uparrow$ & @5 $\uparrow$ & @30 $\uparrow$ & Pt Inl $\uparrow$ \\
\midrule
COLMAP~\cite{schonberger2016sfm} & 58.2 & 83.3 & 93.8 & 1.77 & 3.14 & -- & -- & -- & -- & 72.4 & 93.3 & \cellcolor{tabsecond}98.8 & -- \\
COLMAP (full res.)~\cite{schonberger2016sfm} & \cellcolor{tabfirst}71.4 & \cellcolor{tabsecond}88.4 & 94.9 & 2.14 & 3.95 & -- & -- & -- & -- & \cellcolor{tabfirst}84.3 & \cellcolor{tabfirst}96.5 & \cellcolor{tabfirst}99.4 & -- \\
GLOMAP~\cite{pan2024glomap} & 62.6 & 86.1 & \cellcolor{tabsecond}95.9 & 0.96 & 0.65 & -- & -- & -- & -- & 71.0 & 89.2 & 94.6 & -- \\
GLOMAP (full res.)~\cite{pan2024glomap} & \cellcolor{tabsecond}70.3 & 88.1 & 95.6 & 1.99 & 2.30 & -- & -- & -- & -- & \cellcolor{tabsecond}83.2 & \cellcolor{tabsecond}96.3 & \cellcolor{tabfirst}99.4 & -- \\
GLUEMAP~\cite{pan2026gluemap} & 28.4 & 64.7 & 87.0 & 1.66 & 2.01 & -- & -- & -- & -- & 25.3 & 63.9 & 87.4 & -- \\
\bottomrule
\end{tabular}%
}%
}
\vspace{1.2em}
\caption{\textbf{EuRoC}~\cite{burri2016euroc}. TDX: 11 scenes, 4,774 image sets of 2--128 views; long context: 11 / 11 / 11 sequences. Rows and colors as in \cref{tab:main}.}
\label{tab:supp_per_dataset_euroc}
\setlength{\tabcolsep}{3pt}
\resizebox*{!}{\ifdim\totalheight>0.42\textheight0.42\textheight\else\totalheight\fi}{%
\resizebox{\ifdim\width>\textwidth\textwidth\else\width\fi}{!}{%
\begin{tabular}{@{}lccc|cc||ccc|ccc|ccc@{}}
\toprule
& \multicolumn{5}{c||}{\textbf{TDX} (2--128 views)} & \multicolumn{9}{c}{\textbf{Long context}} \\
& \multicolumn{3}{c|}{Pose AUC $\uparrow$} &  & \multicolumn{1}{c||}{} & \multicolumn{3}{c|}{2--512 frames} & \multicolumn{3}{c|}{513--1,024 frames} & \multicolumn{3}{c}{1,025--2,048 frames} \\
\textbf{Method} & @1 & @5 & @30 & ATE $\downarrow$ & Ray $\downarrow$ & @1 $\uparrow$ & @5 $\uparrow$ & @30 $\uparrow$ & @1 $\uparrow$ & @5 $\uparrow$ & @30 $\uparrow$ & @1 $\uparrow$ & @5 $\uparrow$ & @30 $\uparrow$ \\
\midrule
COLMAP~\cite{schonberger2016sfm} & 18.5 & 52.0 & 69.3 & 5.21 & 7.20 & \cellcolor{tabsecond}26.2 & \cellcolor{tabfirst}80.7 & \cellcolor{tabfirst}96.7 & \cellcolor{tabsecond}26.4 & \cellcolor{tabfirst}80.8 & \cellcolor{tabfirst}96.8 & \cellcolor{tabfirst}27.2 & \cellcolor{tabfirst}81.2 & \cellcolor{tabfirst}96.8 \\
COLMAP (full res.)~\cite{schonberger2016sfm} & 18.4 & 52.0 & 69.4 & 5.17 & 7.29 & \cellcolor{tabfirst}26.5 & \cellcolor{tabfirst}80.7 & \cellcolor{tabfirst}96.7 & \cellcolor{tabfirst}26.6 & \cellcolor{tabfirst}80.8 & \cellcolor{tabsecond}96.7 & \cellcolor{tabsecond}27.1 & \cellcolor{tabsecond}81.1 & \cellcolor{tabfirst}96.8 \\
GLOMAP~\cite{pan2024glomap} & \cellcolor{tabsecond}20.2 & 59.6 & 81.6 & 1.78 & 1.28 & 23.7 & 79.3 & 96.5 & 22.1 & 77.0 & 95.6 & 22.9 & 77.0 & 95.4 \\
GLOMAP (full res.)~\cite{pan2024glomap} & 20.1 & 60.7 & 83.5 & 1.73 & 1.34 & 25.4 & \cellcolor{tabsecond}80.1 & \cellcolor{tabsecond}96.6 & 24.6 & \cellcolor{tabsecond}79.3 & 96.4 & 25.2 & 79.7 & \cellcolor{tabsecond}96.4 \\
GLUEMAP~\cite{pan2026gluemap} & 14.8 & 58.5 & 86.8 & 1.35 & 1.36 & 17.7 & 75.5 & 95.7 & 18.8 & 75.6 & 95.6 & 18.2 & 75.7 & 95.7 \\
\bottomrule
\end{tabular}%
}%
}
\end{table*}

\begin{table*}[t]
\centering
\caption{\textbf{KITTI}~\cite{geiger2012kitti}. TDX: 11 scenes, 4,774 image sets of 2--128 views; long context: 11 / 11 / 10 sequences. Rows and colors as in \cref{tab:main}.}
\label{tab:supp_per_dataset_kitti}
\setlength{\tabcolsep}{3pt}
\resizebox*{!}{\ifdim\totalheight>0.42\textheight0.42\textheight\else\totalheight\fi}{%
\resizebox{\ifdim\width>\textwidth\textwidth\else\width\fi}{!}{%
\begin{tabular}{@{}lccc|cc||ccc|ccc|ccc@{}}
\toprule
& \multicolumn{5}{c||}{\textbf{TDX} (2--128 views)} & \multicolumn{9}{c}{\textbf{Long context}} \\
& \multicolumn{3}{c|}{Pose AUC $\uparrow$} &  & \multicolumn{1}{c||}{} & \multicolumn{3}{c|}{2--512 frames} & \multicolumn{3}{c|}{513--1,024 frames} & \multicolumn{3}{c}{1,025--2,048 frames} \\
\textbf{Method} & @1 & @5 & @30 & ATE $\downarrow$ & Ray $\downarrow$ & @1 $\uparrow$ & @5 $\uparrow$ & @30 $\uparrow$ & @1 $\uparrow$ & @5 $\uparrow$ & @30 $\uparrow$ & @1 $\uparrow$ & @5 $\uparrow$ & @30 $\uparrow$ \\
\midrule
COLMAP~\cite{schonberger2016sfm} & 28.7 & 59.8 & 72.4 & 16.78 & 25.86 & \cellcolor{tabsecond}15.3 & 48.9 & 82.7 & \cellcolor{tabsecond}15.8 & 48.4 & 80.1 & 9.4 & 41.7 & 79.8 \\
COLMAP (full res.)~\cite{schonberger2016sfm} & 34.6 & 62.1 & 70.9 & 22.69 & 37.78 & \cellcolor{tabfirst}23.5 & \cellcolor{tabsecond}61.4 & 86.7 & \cellcolor{tabfirst}28.6 & \cellcolor{tabsecond}63.7 & \cellcolor{tabsecond}88.4 & \cellcolor{tabfirst}15.5 & \cellcolor{tabsecond}50.9 & \cellcolor{tabsecond}85.0 \\
GLOMAP~\cite{pan2024glomap} & \cellcolor{tabsecond}41.1 & \cellcolor{tabsecond}80.1 & 94.3 & 3.57 & 2.29 & 10.0 & 31.8 & 65.4 & 8.5 & 24.5 & 51.7 & 5.3 & 25.1 & 56.1 \\
GLOMAP (full res.)~\cite{pan2024glomap} & \cellcolor{tabfirst}45.2 & \cellcolor{tabfirst}82.0 & \cellcolor{tabfirst}94.7 & 3.19 & 2.15 & 14.5 & 37.6 & 65.4 & 12.3 & 31.1 & 56.1 & 7.8 & 29.2 & 53.2 \\
GLUEMAP~\cite{pan2026gluemap} & 24.3 & 71.9 & 93.9 & \cellcolor{tabsecond}1.46 & 5.26 & 10.9 & 51.0 & \cellcolor{tabsecond}86.8 & 11.1 & 41.1 & 81.4 & \cellcolor{tabsecond}9.7 & 42.0 & 78.9 \\
\bottomrule
\end{tabular}%
}%
}
\vspace{1.2em}
\caption{\textbf{LaMAR}~\cite{sarlin2022lamar}. TDX: 3 scenes, 420 image sets of 2--128 views; long context: 3 / 3 / 3 sequences. Rows and colors as in \cref{tab:main}.}
\label{tab:supp_per_dataset_lamar}
\setlength{\tabcolsep}{3pt}
\resizebox*{!}{\ifdim\totalheight>0.42\textheight0.42\textheight\else\totalheight\fi}{%
\resizebox{\ifdim\width>\textwidth\textwidth\else\width\fi}{!}{%
\begin{tabular}{@{}lccc|cc||ccc|ccc|ccc@{}}
\toprule
& \multicolumn{5}{c||}{\textbf{TDX} (2--128 views)} & \multicolumn{9}{c}{\textbf{Long context}} \\
& \multicolumn{3}{c|}{Pose AUC $\uparrow$} &  & \multicolumn{1}{c||}{} & \multicolumn{3}{c|}{2--512 frames} & \multicolumn{3}{c|}{513--1,024 frames} & \multicolumn{3}{c}{1,025--2,048 frames} \\
\textbf{Method} & @1 & @5 & @30 & ATE $\downarrow$ & Ray $\downarrow$ & @1 $\uparrow$ & @5 $\uparrow$ & @30 $\uparrow$ & @1 $\uparrow$ & @5 $\uparrow$ & @30 $\uparrow$ & @1 $\uparrow$ & @5 $\uparrow$ & @30 $\uparrow$ \\
\midrule
COLMAP~\cite{schonberger2016sfm} & 15.9 & 40.7 & 57.3 & 29.20 & 36.86 & 7.0 & 18.1 & 28.9 & 4.3 & 13.2 & 22.3 & 11.3 & 26.8 & 34.9 \\
COLMAP (full res.)~\cite{schonberger2016sfm} & 15.3 & 40.9 & 59.1 & 28.31 & 37.90 & 9.2 & 24.3 & 37.8 & 6.0 & 16.2 & 24.2 & 10.0 & 27.8 & 36.9 \\
GLOMAP~\cite{pan2024glomap} & \cellcolor{tabsecond}16.3 & \cellcolor{tabsecond}42.9 & 62.6 & 26.78 & 26.68 & \cellcolor{tabfirst}10.8 & \cellcolor{tabfirst}34.1 & \cellcolor{tabfirst}47.4 & \cellcolor{tabsecond}9.2 & \cellcolor{tabsecond}27.0 & \cellcolor{tabfirst}38.2 & \cellcolor{tabfirst}13.1 & \cellcolor{tabfirst}36.8 & \cellcolor{tabfirst}49.3 \\
GLOMAP (full res.)~\cite{pan2024glomap} & 15.1 & 41.8 & 62.0 & 26.99 & 29.96 & \cellcolor{tabsecond}9.4 & \cellcolor{tabsecond}28.1 & \cellcolor{tabsecond}46.7 & \cellcolor{tabfirst}9.7 & \cellcolor{tabfirst}27.2 & \cellcolor{tabsecond}38.0 & \cellcolor{tabsecond}12.3 & \cellcolor{tabsecond}34.9 & \cellcolor{tabsecond}47.7 \\
GLUEMAP~\cite{pan2026gluemap} & 6.7 & 26.4 & 53.6 & 38.52 & 2.61 & 0.2 & 2.5 & 7.7 & 0.1 & 1.4 & 4.7 & 0.2 & 3.6 & 11.0 \\
\bottomrule
\end{tabular}%
}%
}
\end{table*}

\begin{table*}[t]
\centering
\caption{\textbf{Neural RGB-D}~\cite{azinovic2022neural}. TDX: 9 scenes, 1,260 image sets of 2--128 views; long context: 9 / 8 / 7 sequences; full collection: 9 scenes. Rows and colors as in \cref{tab:main}.}
\label{tab:supp_per_dataset_vo_nrgbd}
\setlength{\tabcolsep}{3pt}
\resizebox*{!}{\ifdim\totalheight>0.42\textheight0.42\textheight\else\totalheight\fi}{%
\resizebox{\ifdim\width>\textwidth\textwidth\else\width\fi}{!}{%
\begin{tabular}{@{}lccc|cc|cc|cc||cccc|cccc|cccc|cccc@{}}
\toprule
& \multicolumn{9}{c||}{\textbf{TDX} (2--128 views)} & \multicolumn{16}{c}{\textbf{Long context}} \\
& \multicolumn{3}{c|}{Pose AUC $\uparrow$} &  & \multicolumn{1}{c|}{} & \multicolumn{2}{c|}{Depth} & \multicolumn{2}{c||}{Point map} & \multicolumn{4}{c|}{2--512 frames} & \multicolumn{4}{c|}{513--1,024 frames} & \multicolumn{4}{c|}{1,025--2,048 frames} & \multicolumn{4}{c}{Full collection} \\
\textbf{Method} & @1 & @5 & @30 & ATE $\downarrow$ & Ray $\downarrow$ & Rel $\downarrow$ & Inl $\uparrow$ & Rel $\downarrow$ & Inl $\uparrow$ & @1 $\uparrow$ & @5 $\uparrow$ & @30 $\uparrow$ & Pt Inl $\uparrow$ & @1 $\uparrow$ & @5 $\uparrow$ & @30 $\uparrow$ & Pt Inl $\uparrow$ & @1 $\uparrow$ & @5 $\uparrow$ & @30 $\uparrow$ & Pt Inl $\uparrow$ & @1 $\uparrow$ & @5 $\uparrow$ & @30 $\uparrow$ & Pt Inl $\uparrow$ \\
\midrule
COLMAP~\cite{schonberger2016sfm} & 43.2 & 69.2 & 82.5 & 6.46 & 11.66 & -- & -- & -- & -- & 22.2 & 53.4 & 72.3 & -- & 32.5 & 61.4 & 78.0 & -- & 43.2 & 65.0 & 80.7 & -- & 42.2 & 69.0 & 84.3 & -- \\
COLMAP (full res.)~\cite{schonberger2016sfm} & 46.8 & 71.0 & 83.2 & 6.46 & 11.53 & -- & -- & -- & -- & 32.2 & 64.6 & 80.3 & -- & 40.4 & 67.5 & 78.8 & -- & 50.2 & 79.3 & 93.3 & -- & 48.2 & 80.7 & 94.2 & -- \\
GLOMAP~\cite{pan2024glomap} & 46.4 & 72.5 & 87.1 & 5.47 & 7.96 & -- & -- & -- & -- & 13.0 & 40.4 & 70.7 & -- & 22.9 & 52.6 & 77.4 & -- & 24.5 & 54.7 & 85.6 & -- & 20.4 & 51.4 & 85.6 & -- \\
GLOMAP (full res.)~\cite{pan2024glomap} & 49.5 & 74.5 & 88.4 & 4.94 & 6.87 & -- & -- & -- & -- & 14.5 & 43.8 & 69.8 & -- & 24.0 & 53.0 & 76.8 & -- & 23.9 & 48.6 & 80.6 & -- & 20.4 & 51.1 & 83.0 & -- \\
\bottomrule
\end{tabular}%
}%
}
\vspace{1.2em}
\caption{\textbf{OmniWorld-Game}~\cite{zhou2025omniworld}. TDX: 236 scenes, 52,864 image sets of 2--64 views; full collection: 236 scenes. Rows and colors as in \cref{tab:main}.}
\label{tab:supp_per_dataset_omniworld_game_benchmark}
\setlength{\tabcolsep}{3pt}
\resizebox*{!}{\ifdim\totalheight>0.42\textheight0.42\textheight\else\totalheight\fi}{%
\resizebox{\ifdim\width>\textwidth\textwidth\else\width\fi}{!}{%
\begin{tabular}{@{}lccc|cc|cc|cc||cccc@{}}
\toprule
& \multicolumn{9}{c||}{\textbf{TDX} (2--128 views)} & \multicolumn{4}{c}{\textbf{Long context}} \\
& \multicolumn{3}{c|}{Pose AUC $\uparrow$} &  & \multicolumn{1}{c|}{} & \multicolumn{2}{c|}{Depth} & \multicolumn{2}{c||}{Point map} & \multicolumn{4}{c}{Full collection} \\
\textbf{Method} & @1 & @5 & @30 & ATE $\downarrow$ & Ray $\downarrow$ & Rel $\downarrow$ & Inl $\uparrow$ & Rel $\downarrow$ & Inl $\uparrow$ & @1 $\uparrow$ & @5 $\uparrow$ & @30 $\uparrow$ & Pt Inl $\uparrow$ \\
\midrule
COLMAP~\cite{schonberger2016sfm} & 15.5 & 29.5 & 38.4 & 27.08 & 53.02 & -- & -- & -- & -- & 23.8 & 44.7 & 55.9 & -- \\
COLMAP (full res.)~\cite{schonberger2016sfm} & 16.3 & 29.6 & 37.3 & 37.95 & 71.16 & -- & -- & -- & -- & 28.7 & 49.6 & 59.5 & -- \\
GLOMAP~\cite{pan2024glomap} & 31.4 & 64.1 & 84.9 & 2.76 & 8.77 & -- & -- & -- & -- & 37.1 & 70.6 & 88.6 & -- \\
GLOMAP (full res.)~\cite{pan2024glomap} & 37.0 & 70.2 & 88.7 & 2.40 & 7.69 & -- & -- & -- & -- & 42.3 & 73.4 & 89.2 & -- \\
GLUEMAP~\cite{pan2026gluemap} & 30.4 & 62.3 & 86.0 & 0.43 & 7.29 & -- & -- & -- & -- & 40.7 & 74.7 & 90.9 & -- \\
\bottomrule
\end{tabular}%
}%
}
\end{table*}

\begin{table*}[t]
\centering
\caption{\textbf{Panoptic Studio}~\cite{joo2015panoptic}. TDX: 6 scenes, 2,940 image sets of 2--128 views; long context: 6 / 6 / 6 sequences. Rows and colors as in \cref{tab:main}.}
\label{tab:supp_per_dataset_panoptic_multiview}
\setlength{\tabcolsep}{3pt}
\resizebox*{!}{\ifdim\totalheight>0.42\textheight0.42\textheight\else\totalheight\fi}{%
\resizebox{\ifdim\width>\textwidth\textwidth\else\width\fi}{!}{%
\begin{tabular}{@{}lccc|cc||ccc|ccc|ccc@{}}
\toprule
& \multicolumn{5}{c||}{\textbf{TDX} (2--128 views)} & \multicolumn{9}{c}{\textbf{Long context}} \\
& \multicolumn{3}{c|}{Pose AUC $\uparrow$} &  & \multicolumn{1}{c||}{} & \multicolumn{3}{c|}{2--512 frames} & \multicolumn{3}{c|}{513--1,024 frames} & \multicolumn{3}{c}{1,025--2,048 frames} \\
\textbf{Method} & @1 & @5 & @30 & ATE $\downarrow$ & Ray $\downarrow$ & @1 $\uparrow$ & @5 $\uparrow$ & @30 $\uparrow$ & @1 $\uparrow$ & @5 $\uparrow$ & @30 $\uparrow$ & @1 $\uparrow$ & @5 $\uparrow$ & @30 $\uparrow$ \\
\midrule
COLMAP~\cite{schonberger2016sfm} & 28.0 & 50.9 & 66.8 & 6.09 & 40.05 & \cellcolor{tabsecond}36.1 & 73.0 & 87.5 & \cellcolor{tabsecond}33.3 & 66.8 & 78.5 & 27.9 & 59.6 & 74.1 \\
COLMAP (full res.)~\cite{schonberger2016sfm} & 25.3 & 48.4 & 65.6 & 7.68 & 39.94 & 30.1 & 64.9 & 78.7 & 17.4 & 45.5 & 58.8 & 20.1 & 49.4 & 65.5 \\
GLOMAP~\cite{pan2024glomap} & 32.2 & 58.4 & 75.5 & 3.10 & 31.27 & 5.3 & 35.6 & 81.9 & 2.5 & 14.8 & 71.6 & 1.7 & 6.6 & 56.0 \\
GLOMAP (full res.)~\cite{pan2024glomap} & 30.1 & 57.1 & 75.4 & 3.27 & 30.62 & 6.4 & 36.3 & 80.7 & 2.8 & 16.9 & 70.7 & 2.1 & 6.5 & 59.0 \\
GLUEMAP~\cite{pan2026gluemap} & 34.8 & 63.9 & 86.9 & 11.18 & 4.66 & 6.9 & 38.1 & 78.2 & 2.8 & 13.6 & 48.9 & 2.2 & 5.9 & 16.8 \\
\bottomrule
\end{tabular}%
}%
}
\vspace{1.2em}
\caption{\textbf{ScanNet++ v2}~\cite{yeshwanth2023scannetpp}. TDX: 30 scenes, 4,200 image sets of 2--128 views; long context: 30 / 30 / 20 sequences. Rows and colors as in \cref{tab:main}.}
\label{tab:supp_per_dataset_scannetppv2}
\setlength{\tabcolsep}{3pt}
\resizebox*{!}{\ifdim\totalheight>0.42\textheight0.42\textheight\else\totalheight\fi}{%
\resizebox{\ifdim\width>\textwidth\textwidth\else\width\fi}{!}{%
\begin{tabular}{@{}lccc|cc|cc|cc||cccc|cccc|cccc@{}}
\toprule
& \multicolumn{9}{c||}{\textbf{TDX} (2--128 views)} & \multicolumn{12}{c}{\textbf{Long context}} \\
& \multicolumn{3}{c|}{Pose AUC $\uparrow$} &  & \multicolumn{1}{c|}{} & \multicolumn{2}{c|}{Depth} & \multicolumn{2}{c||}{Point map} & \multicolumn{4}{c|}{2--512 frames} & \multicolumn{4}{c|}{513--1,024 frames} & \multicolumn{4}{c}{1,025--2,048 frames} \\
\textbf{Method} & @1 & @5 & @30 & ATE $\downarrow$ & Ray $\downarrow$ & Rel $\downarrow$ & Inl $\uparrow$ & Rel $\downarrow$ & Inl $\uparrow$ & @1 $\uparrow$ & @5 $\uparrow$ & @30 $\uparrow$ & Pt Inl $\uparrow$ & @1 $\uparrow$ & @5 $\uparrow$ & @30 $\uparrow$ & Pt Inl $\uparrow$ & @1 $\uparrow$ & @5 $\uparrow$ & @30 $\uparrow$ & Pt Inl $\uparrow$ \\
\midrule
COLMAP~\cite{schonberger2016sfm} & 44.4 & 72.4 & 84.3 & 4.56 & 8.92 & -- & -- & -- & -- & 63.2 & \cellcolor{tabsecond}91.2 & \cellcolor{tabsecond}98.5 & -- & 64.3 & 91.8 & 98.5 & -- & 63.9 & 91.1 & 98.2 & -- \\
COLMAP (full res.)~\cite{schonberger2016sfm} & \cellcolor{tabsecond}50.3 & \cellcolor{tabsecond}74.9 & 85.0 & 5.22 & 10.15 & -- & -- & -- & -- & \cellcolor{tabsecond}69.0 & \cellcolor{tabfirst}92.8 & \cellcolor{tabfirst}98.7 & -- & \cellcolor{tabsecond}70.9 & \cellcolor{tabsecond}93.5 & \cellcolor{tabsecond}98.8 & -- & \cellcolor{tabsecond}69.6 & \cellcolor{tabsecond}92.7 & \cellcolor{tabsecond}98.5 & -- \\
GLOMAP~\cite{pan2024glomap} & 35.6 & 69.5 & 86.5 & 2.68 & 4.04 & -- & -- & -- & -- & 33.0 & 76.8 & 95.2 & -- & 33.9 & 76.1 & 94.2 & -- & 30.9 & 73.4 & 93.6 & -- \\
GLOMAP (full res.)~\cite{pan2024glomap} & 48.1 & 74.3 & 87.2 & 3.18 & 4.48 & -- & -- & -- & -- & 59.5 & 89.0 & 97.8 & -- & 58.5 & 88.3 & 97.5 & -- & 58.7 & 85.9 & 95.5 & -- \\
GLUEMAP~\cite{pan2026gluemap} & 35.0 & 74.2 & 93.1 & 0.76 & 0.62 & -- & -- & -- & -- & 41.1 & 83.0 & 96.0 & -- & 49.4 & 86.1 & 96.7 & -- & 53.0 & 85.1 & 94.1 & -- \\
\bottomrule
\end{tabular}%
}%
}
\end{table*}

\begin{table*}[t]
\centering
\caption{\textbf{Sintel}~\cite{butler2012sintel}. TDX: 23 scenes, 2,142 image sets of 2--48 views; full collection: 23 scenes. Rows and colors as in \cref{tab:main}.}
\label{tab:supp_per_dataset_vo_sintel}
\setlength{\tabcolsep}{3pt}
\resizebox*{!}{\ifdim\totalheight>0.42\textheight0.42\textheight\else\totalheight\fi}{%
\resizebox{\ifdim\width>\textwidth\textwidth\else\width\fi}{!}{%
\begin{tabular}{@{}lccc|cc|cc|cc||cccc@{}}
\toprule
& \multicolumn{9}{c||}{\textbf{TDX} (2--128 views)} & \multicolumn{4}{c}{\textbf{Long context}} \\
& \multicolumn{3}{c|}{Pose AUC $\uparrow$} &  & \multicolumn{1}{c|}{} & \multicolumn{2}{c|}{Depth} & \multicolumn{2}{c||}{Point map} & \multicolumn{4}{c}{Full collection} \\
\textbf{Method} & @1 & @5 & @30 & ATE $\downarrow$ & Ray $\downarrow$ & Rel $\downarrow$ & Inl $\uparrow$ & Rel $\downarrow$ & Inl $\uparrow$ & @1 $\uparrow$ & @5 $\uparrow$ & @30 $\uparrow$ & Pt Inl $\uparrow$ \\
\midrule
COLMAP~\cite{schonberger2016sfm} & 15.0 & 25.2 & 35.4 & 29.52 & 56.03 & -- & -- & -- & -- & 11.4 & 23.8 & 36.4 & -- \\
COLMAP (full res.)~\cite{schonberger2016sfm} & 17.8 & 28.0 & 38.3 & 32.83 & 61.59 & -- & -- & -- & -- & 16.2 & 27.7 & 43.7 & -- \\
GLOMAP~\cite{pan2024glomap} & 24.1 & 42.8 & 61.7 & 18.46 & 37.20 & -- & -- & -- & -- & 19.9 & 41.7 & 63.5 & -- \\
GLOMAP (full res.)~\cite{pan2024glomap} & 29.4 & 48.1 & 65.7 & 16.96 & 34.22 & -- & -- & -- & -- & 25.3 & 44.6 & 65.5 & -- \\
GLUEMAP~\cite{pan2026gluemap} & 32.4 & 54.7 & 79.3 & \cellcolor{tabsecond}0.14 & 5.05 & -- & -- & -- & -- & 28.1 & 58.1 & 85.8 & -- \\
\bottomrule
\end{tabular}%
}%
}
\vspace{1.2em}
\caption{\textbf{SMERF}~\cite{duckworth2024smerf}. TDX: 4 scenes, 560 image sets of 2--128 views; long context: 4 / 4 / 3 sequences; full collection: 4 scenes. Rows and colors as in \cref{tab:main}.}
\label{tab:supp_per_dataset_smerf}
\setlength{\tabcolsep}{3pt}
\resizebox*{!}{\ifdim\totalheight>0.42\textheight0.42\textheight\else\totalheight\fi}{%
\resizebox{\ifdim\width>\textwidth\textwidth\else\width\fi}{!}{%
\begin{tabular}{@{}lccc|cc||ccc|ccc|ccc|ccc@{}}
\toprule
& \multicolumn{5}{c||}{\textbf{TDX} (2--128 views)} & \multicolumn{12}{c}{\textbf{Long context}} \\
& \multicolumn{3}{c|}{Pose AUC $\uparrow$} &  & \multicolumn{1}{c||}{} & \multicolumn{3}{c|}{2--512 frames} & \multicolumn{3}{c|}{513--1,024 frames} & \multicolumn{3}{c|}{1,025--2,048 frames} & \multicolumn{3}{c}{Full collection} \\
\textbf{Method} & @1 & @5 & @30 & ATE $\downarrow$ & Ray $\downarrow$ & @1 $\uparrow$ & @5 $\uparrow$ & @30 $\uparrow$ & @1 $\uparrow$ & @5 $\uparrow$ & @30 $\uparrow$ & @1 $\uparrow$ & @5 $\uparrow$ & @30 $\uparrow$ & @1 $\uparrow$ & @5 $\uparrow$ & @30 $\uparrow$ \\
\midrule
COLMAP~\cite{schonberger2016sfm} & 60.5 & 84.4 & 91.9 & 4.33 & 4.52 & 79.8 & 94.8 & 98.0 & 81.7 & 96.3 & \cellcolor{tabsecond}99.4 & 83.6 & \cellcolor{tabsecond}96.7 & \cellcolor{tabsecond}99.5 & 83.6 & \cellcolor{tabsecond}96.7 & \cellcolor{tabsecond}99.4 \\
COLMAP (full res.)~\cite{schonberger2016sfm} & \cellcolor{tabsecond}69.2 & 88.0 & 93.6 & 3.53 & 5.14 & \cellcolor{tabfirst}86.8 & \cellcolor{tabfirst}97.3 & \cellcolor{tabfirst}99.6 & \cellcolor{tabfirst}87.4 & \cellcolor{tabfirst}97.5 & \cellcolor{tabfirst}99.6 & \cellcolor{tabfirst}87.5 & \cellcolor{tabfirst}97.5 & \cellcolor{tabfirst}99.6 & \cellcolor{tabfirst}87.9 & \cellcolor{tabfirst}97.6 & \cellcolor{tabfirst}99.6 \\
GLOMAP~\cite{pan2024glomap} & 64.5 & 88.6 & 95.9 & 2.91 & 1.46 & 79.6 & 95.3 & 98.8 & 78.5 & 95.0 & 99.0 & 72.5 & 92.4 & 98.2 & 74.7 & 93.4 & 98.5 \\
GLOMAP (full res.)~\cite{pan2024glomap} & \cellcolor{tabfirst}72.0 & \cellcolor{tabsecond}90.9 & 96.5 & 2.71 & 1.24 & \cellcolor{tabsecond}86.5 & \cellcolor{tabsecond}96.7 & 99.0 & \cellcolor{tabsecond}86.0 & \cellcolor{tabsecond}97.0 & \cellcolor{tabsecond}99.4 & \cellcolor{tabsecond}84.7 & 96.4 & 99.3 & \cellcolor{tabsecond}85.7 & \cellcolor{tabsecond}96.7 & \cellcolor{tabsecond}99.4 \\
\bottomrule
\end{tabular}%
}%
}
\end{table*}

\begin{table*}[t]
\centering
\caption{\textbf{SMERF, MP-SfM tiers}~\cite{duckworth2024smerf,pataki2025mpsfm}. Long context, 2--512 frames: 40 / 20 / 20 / 20 sequences of the minimal, low, medium, and high tiers. Rows and colors as in \cref{tab:main}.}
\label{tab:supp_per_dataset_smerf_mpsfm}
\setlength{\tabcolsep}{3pt}
\resizebox*{!}{\ifdim\totalheight>0.42\textheight0.42\textheight\else\totalheight\fi}{%
\resizebox{\ifdim\width>\textwidth\textwidth\else\width\fi}{!}{%
\begin{tabular}{@{}lccc|ccc|ccc|ccc@{}}
\toprule
& \multicolumn{12}{c}{\textbf{Long context} (2--512 frames)} \\
& \multicolumn{3}{c|}{Minimal} & \multicolumn{3}{c|}{Low} & \multicolumn{3}{c|}{Medium} & \multicolumn{3}{c}{High} \\
\textbf{Method} & @1 $\uparrow$ & @5 $\uparrow$ & @30 $\uparrow$ & @1 $\uparrow$ & @5 $\uparrow$ & @30 $\uparrow$ & @1 $\uparrow$ & @5 $\uparrow$ & @30 $\uparrow$ & @1 $\uparrow$ & @5 $\uparrow$ & @30 $\uparrow$ \\
\midrule
COLMAP~\cite{schonberger2016sfm} & 2.6 & 6.8 & 8.6 & 33.8 & 63.0 & 72.5 & 51.7 & 79.2 & 87.6 & 70.0 & 92.4 & 98.0 \\
COLMAP (full res.)~\cite{schonberger2016sfm} & 4.2 & 7.7 & 9.3 & 45.8 & 67.1 & 73.7 & \cellcolor{tabfirst}68.0 & \cellcolor{tabsecond}90.6 & \cellcolor{tabsecond}96.2 & \cellcolor{tabsecond}78.5 & \cellcolor{tabfirst}95.2 & \cellcolor{tabsecond}98.9 \\
GLOMAP~\cite{pan2024glomap} & 6.3 & 21.8 & 41.1 & 39.3 & 71.7 & 86.9 & 56.6 & 85.1 & 94.7 & 73.0 & \cellcolor{tabsecond}93.8 & 98.8 \\
GLOMAP (full res.)~\cite{pan2024glomap} & \cellcolor{tabsecond}7.5 & 18.4 & 32.5 & \cellcolor{tabsecond}49.0 & \cellcolor{tabsecond}76.3 & 87.3 & \cellcolor{tabsecond}65.5 & 86.5 & 93.6 & \cellcolor{tabfirst}79.8 & \cellcolor{tabfirst}95.2 & \cellcolor{tabfirst}99.0 \\
GLUEMAP~\cite{pan2026gluemap} & 4.7 & \cellcolor{tabsecond}46.7 & 82.5 & 9.9 & 65.4 & \cellcolor{tabsecond}93.5 & 16.8 & 73.1 & 95.1 & 31.5 & 81.9 & 96.9 \\
\bottomrule
\end{tabular}%
}%
}
\vspace{1.2em}
\caption{\textbf{TartanAir v2}~\cite{wang2020tartanair}. TDX: 71 scenes, 32,773 image sets of 2--128 views; long context: 71 / 71 / 71 sequences. Rows and colors as in \cref{tab:main}.}
\label{tab:supp_per_dataset_tartanair_v2}
\setlength{\tabcolsep}{3pt}
\resizebox*{!}{\ifdim\totalheight>0.42\textheight0.42\textheight\else\totalheight\fi}{%
\resizebox{\ifdim\width>\textwidth\textwidth\else\width\fi}{!}{%
\begin{tabular}{@{}lccc|cc|cc|cc||cccc|cccc|cccc@{}}
\toprule
& \multicolumn{9}{c||}{\textbf{TDX} (2--128 views)} & \multicolumn{12}{c}{\textbf{Long context}} \\
& \multicolumn{3}{c|}{Pose AUC $\uparrow$} &  & \multicolumn{1}{c|}{} & \multicolumn{2}{c|}{Depth} & \multicolumn{2}{c||}{Point map} & \multicolumn{4}{c|}{2--512 frames} & \multicolumn{4}{c|}{513--1,024 frames} & \multicolumn{4}{c}{1,025--2,048 frames} \\
\textbf{Method} & @1 & @5 & @30 & ATE $\downarrow$ & Ray $\downarrow$ & Rel $\downarrow$ & Inl $\uparrow$ & Rel $\downarrow$ & Inl $\uparrow$ & @1 $\uparrow$ & @5 $\uparrow$ & @30 $\uparrow$ & Pt Inl $\uparrow$ & @1 $\uparrow$ & @5 $\uparrow$ & @30 $\uparrow$ & Pt Inl $\uparrow$ & @1 $\uparrow$ & @5 $\uparrow$ & @30 $\uparrow$ & Pt Inl $\uparrow$ \\
\midrule
COLMAP~\cite{schonberger2016sfm} & 35.8 & 51.3 & 61.5 & 25.05 & 24.22 & -- & -- & -- & -- & 17.4 & 23.9 & 30.0 & -- & 19.0 & 24.9 & 31.1 & -- & 21.4 & 27.0 & 32.8 & -- \\
COLMAP (full res.)~\cite{schonberger2016sfm} & 38.0 & 52.6 & 61.9 & 24.98 & 24.32 & -- & -- & -- & -- & \cellcolor{tabsecond}19.0 & 25.1 & 31.3 & -- & \cellcolor{tabsecond}20.4 & 25.6 & 31.8 & -- & \cellcolor{tabsecond}22.3 & 26.9 & 32.7 & -- \\
GLOMAP~\cite{pan2024glomap} & 40.5 & 56.4 & 66.8 & 22.87 & 15.18 & -- & -- & -- & -- & 14.6 & 24.7 & 38.5 & -- & 16.4 & 26.3 & 40.3 & -- & 19.3 & \cellcolor{tabsecond}28.6 & 41.1 & -- \\
GLOMAP (full res.)~\cite{pan2024glomap} & \cellcolor{tabsecond}42.4 & \cellcolor{tabsecond}56.9 & 66.7 & 23.10 & 15.61 & -- & -- & -- & -- & 15.8 & 24.6 & 38.4 & -- & 18.6 & \cellcolor{tabsecond}26.8 & 40.0 & -- & 20.1 & 27.4 & 39.2 & -- \\
GLUEMAP~\cite{pan2026gluemap} & 25.4 & 38.9 & 56.7 & 22.31 & 7.59 & -- & -- & -- & -- & 1.7 & 10.7 & 32.5 & -- & 3.9 & 12.6 & 31.4 & -- & 5.9 & 17.1 & 35.7 & -- \\
\bottomrule
\end{tabular}%
}%
}
\end{table*}

\begin{table*}[t]
\centering
\caption{\textbf{TartanAir v2 WB}~\cite{wang2020tartanair}. TDX: 4 scenes, 560 image sets of 2--128 views; long context: 5 / 4 / 2 sequences. Rows and colors as in \cref{tab:main}.}
\label{tab:supp_per_dataset_tav2_wb}
\setlength{\tabcolsep}{3pt}
\resizebox*{!}{\ifdim\totalheight>0.42\textheight0.42\textheight\else\totalheight\fi}{%
\resizebox{\ifdim\width>\textwidth\textwidth\else\width\fi}{!}{%
\begin{tabular}{@{}lccc|cc|cc|cc||cccc|cccc|cccc@{}}
\toprule
& \multicolumn{9}{c||}{\textbf{TDX} (2--128 views)} & \multicolumn{12}{c}{\textbf{Long context}} \\
& \multicolumn{3}{c|}{Pose AUC $\uparrow$} &  & \multicolumn{1}{c|}{} & \multicolumn{2}{c|}{Depth} & \multicolumn{2}{c||}{Point map} & \multicolumn{4}{c|}{2--512 frames} & \multicolumn{4}{c|}{513--1,024 frames} & \multicolumn{4}{c}{1,025--2,048 frames} \\
\textbf{Method} & @1 & @5 & @30 & ATE $\downarrow$ & Ray $\downarrow$ & Rel $\downarrow$ & Inl $\uparrow$ & Rel $\downarrow$ & Inl $\uparrow$ & @1 $\uparrow$ & @5 $\uparrow$ & @30 $\uparrow$ & Pt Inl $\uparrow$ & @1 $\uparrow$ & @5 $\uparrow$ & @30 $\uparrow$ & Pt Inl $\uparrow$ & @1 $\uparrow$ & @5 $\uparrow$ & @30 $\uparrow$ & Pt Inl $\uparrow$ \\
\midrule
COLMAP~\cite{schonberger2016sfm} & 35.2 & 55.9 & 67.0 & 22.71 & 14.49 & -- & -- & -- & -- & 28.2 & 36.6 & 41.1 & -- & \cellcolor{tabsecond}30.4 & 39.4 & 43.7 & -- & 11.0 & 13.9 & 18.1 & -- \\
COLMAP (full res.)~\cite{schonberger2016sfm} & \cellcolor{tabsecond}38.5 & \cellcolor{tabsecond}58.2 & 69.0 & 22.15 & 14.02 & -- & -- & -- & -- & 24.7 & 32.6 & 38.2 & -- & 30.2 & 38.6 & 44.8 & -- & 10.6 & 13.3 & 16.5 & -- \\
GLOMAP~\cite{pan2024glomap} & 34.9 & 56.1 & 69.3 & 25.14 & 9.64 & -- & -- & -- & -- & 18.2 & 28.5 & 40.7 & -- & 18.7 & 28.2 & 44.8 & -- & 2.8 & 7.7 & 23.1 & -- \\
GLOMAP (full res.)~\cite{pan2024glomap} & 37.4 & 57.3 & 69.4 & 25.28 & 9.48 & -- & -- & -- & -- & 22.4 & 30.4 & 41.0 & -- & 22.4 & 31.7 & 47.4 & -- & 4.3 & 12.1 & 31.0 & -- \\
GLUEMAP~\cite{pan2026gluemap} & 16.9 & 38.7 & 63.7 & 23.73 & 2.42 & -- & -- & -- & -- & \cellcolor{tabsecond}29.0 & \cellcolor{tabsecond}46.9 & 59.0 & -- & 27.2 & \cellcolor{tabsecond}42.8 & 54.0 & -- & \cellcolor{tabsecond}23.1 & \cellcolor{tabsecond}40.3 & \cellcolor{tabsecond}53.6 & -- \\
\bottomrule
\end{tabular}%
}%
}
\vspace{1.2em}
\caption{\textbf{TartanGround}~\cite{patel2025tartanground}. TDX: 59 scenes, 7,718 image sets of 2--128 views; long context: 59 / 59 / 59 sequences. Rows and colors as in \cref{tab:main}.}
\label{tab:supp_per_dataset_tartanground}
\setlength{\tabcolsep}{3pt}
\resizebox*{!}{\ifdim\totalheight>0.42\textheight0.42\textheight\else\totalheight\fi}{%
\resizebox{\ifdim\width>\textwidth\textwidth\else\width\fi}{!}{%
\begin{tabular}{@{}lccc|cc|cc|cc||cccc|cccc|cccc@{}}
\toprule
& \multicolumn{9}{c||}{\textbf{TDX} (2--128 views)} & \multicolumn{12}{c}{\textbf{Long context}} \\
& \multicolumn{3}{c|}{Pose AUC $\uparrow$} &  & \multicolumn{1}{c|}{} & \multicolumn{2}{c|}{Depth} & \multicolumn{2}{c||}{Point map} & \multicolumn{4}{c|}{2--512 frames} & \multicolumn{4}{c|}{513--1,024 frames} & \multicolumn{4}{c}{1,025--2,048 frames} \\
\textbf{Method} & @1 & @5 & @30 & ATE $\downarrow$ & Ray $\downarrow$ & Rel $\downarrow$ & Inl $\uparrow$ & Rel $\downarrow$ & Inl $\uparrow$ & @1 $\uparrow$ & @5 $\uparrow$ & @30 $\uparrow$ & Pt Inl $\uparrow$ & @1 $\uparrow$ & @5 $\uparrow$ & @30 $\uparrow$ & Pt Inl $\uparrow$ & @1 $\uparrow$ & @5 $\uparrow$ & @30 $\uparrow$ & Pt Inl $\uparrow$ \\
\midrule
COLMAP~\cite{schonberger2016sfm} & 20.4 & 35.1 & 50.2 & 35.58 & 38.01 & -- & -- & -- & -- & 15.4 & 22.4 & 28.1 & -- & 14.3 & 20.5 & 26.0 & -- & 12.4 & \cellcolor{tabsecond}17.1 & 21.5 & -- \\
COLMAP (full res.)~\cite{schonberger2016sfm} & \cellcolor{tabsecond}21.5 & 35.9 & 50.5 & 35.72 & 38.23 & -- & -- & -- & -- & \cellcolor{tabsecond}16.3 & \cellcolor{tabsecond}23.1 & 28.9 & -- & \cellcolor{tabsecond}15.2 & \cellcolor{tabsecond}20.6 & 25.4 & -- & \cellcolor{tabsecond}12.9 & \cellcolor{tabsecond}17.1 & 22.1 & -- \\
GLOMAP~\cite{pan2024glomap} & 19.3 & 35.6 & 53.3 & 36.46 & 26.98 & -- & -- & -- & -- & 4.6 & 10.5 & 21.1 & -- & 2.9 & 7.3 & 17.4 & -- & 2.5 & 5.2 & 14.2 & -- \\
GLOMAP (full res.)~\cite{pan2024glomap} & 20.7 & 36.5 & 53.7 & 36.24 & 26.85 & -- & -- & -- & -- & 6.9 & 13.2 & 22.8 & -- & 3.7 & 8.5 & 19.8 & -- & 3.1 & 5.7 & 16.0 & -- \\
GLUEMAP~\cite{pan2026gluemap} & 11.2 & 29.3 & 53.6 & 29.65 & 12.36 & -- & -- & -- & -- & 1.7 & 13.3 & 33.0 & -- & 1.2 & 8.8 & 23.2 & -- & 2.1 & 8.0 & 16.9 & -- \\
\bottomrule
\end{tabular}%
}%
}
\end{table*}

\begin{table*}[t]
\centering
\caption{\textbf{TUM RGB-D dynamic}~\cite{sturm2012benchmark}. TDX: 8 scenes, 1,120 image sets of 2--128 views; long context: 8 / 8 / 2 sequences; full collection: 8 scenes. Rows and colors as in \cref{tab:main}.}
\label{tab:supp_per_dataset_vo_tum_dynamic}
\setlength{\tabcolsep}{3pt}
\resizebox*{!}{\ifdim\totalheight>0.42\textheight0.42\textheight\else\totalheight\fi}{%
\resizebox{\ifdim\width>\textwidth\textwidth\else\width\fi}{!}{%
\begin{tabular}{@{}lccc|cc|cc|cc||cccc|cccc|cccc|cccc@{}}
\toprule
& \multicolumn{9}{c||}{\textbf{TDX} (2--128 views)} & \multicolumn{16}{c}{\textbf{Long context}} \\
& \multicolumn{3}{c|}{Pose AUC $\uparrow$} &  & \multicolumn{1}{c|}{} & \multicolumn{2}{c|}{Depth} & \multicolumn{2}{c||}{Point map} & \multicolumn{4}{c|}{2--512 frames} & \multicolumn{4}{c|}{513--1,024 frames} & \multicolumn{4}{c|}{1,025--2,048 frames} & \multicolumn{4}{c}{Full collection} \\
\textbf{Method} & @1 & @5 & @30 & ATE $\downarrow$ & Ray $\downarrow$ & Rel $\downarrow$ & Inl $\uparrow$ & Rel $\downarrow$ & Inl $\uparrow$ & @1 $\uparrow$ & @5 $\uparrow$ & @30 $\uparrow$ & Pt Inl $\uparrow$ & @1 $\uparrow$ & @5 $\uparrow$ & @30 $\uparrow$ & Pt Inl $\uparrow$ & @1 $\uparrow$ & @5 $\uparrow$ & @30 $\uparrow$ & Pt Inl $\uparrow$ & @1 $\uparrow$ & @5 $\uparrow$ & @30 $\uparrow$ & Pt Inl $\uparrow$ \\
\midrule
COLMAP~\cite{schonberger2016sfm} & 11.6 & 32.1 & 53.3 & 23.76 & 43.31 & -- & -- & -- & -- & 3.9 & 28.3 & 58.0 & -- & 4.6 & 29.8 & 52.5 & -- & 10.6 & 63.0 & 92.1 & -- & 4.5 & 29.9 & 52.5 & -- \\
COLMAP (full res.)~\cite{schonberger2016sfm} & 11.4 & 31.7 & 52.7 & 26.06 & 47.31 & -- & -- & -- & -- & 4.4 & 30.3 & 58.4 & -- & 4.7 & 30.2 & 52.8 & -- & 10.9 & 63.6 & 92.4 & -- & 4.6 & 30.5 & 52.8 & -- \\
GLOMAP~\cite{pan2024glomap} & 15.3 & 40.3 & 69.5 & 5.92 & 11.17 & -- & -- & -- & -- & 6.6 & 24.2 & 57.9 & -- & 4.4 & 19.5 & 55.0 & -- & 3.7 & 41.5 & 81.6 & -- & 4.3 & 20.1 & 55.8 & -- \\
GLOMAP (full res.)~\cite{pan2024glomap} & 15.5 & 40.9 & 70.0 & 5.56 & 10.59 & -- & -- & -- & -- & 7.2 & 25.0 & 62.2 & -- & 5.2 & 24.5 & 61.9 & -- & 5.5 & 47.4 & 85.1 & -- & 4.9 & 24.2 & 61.8 & -- \\
GLUEMAP~\cite{pan2026gluemap} & 20.1 & 46.4 & 77.7 & 0.58 & 1.18 & -- & -- & -- & -- & 12.4 & 40.5 & 71.4 & -- & 12.6 & 43.5 & 78.0 & -- & 10.7 & 58.9 & 84.6 & -- & 12.4 & 43.5 & 78.1 & -- \\
\bottomrule
\end{tabular}%
}%
}
\vspace{1.2em}
\caption{\textbf{VBR}~\cite{brizi2024vbr}. TDX: 7 scenes, 980 image sets of 2--128 views; long context: 7 / 7 / 7 sequences. Rows and colors as in \cref{tab:main}.}
\label{tab:supp_per_dataset_vbr}
\setlength{\tabcolsep}{3pt}
\resizebox*{!}{\ifdim\totalheight>0.42\textheight0.42\textheight\else\totalheight\fi}{%
\resizebox{\ifdim\width>\textwidth\textwidth\else\width\fi}{!}{%
\begin{tabular}{@{}lccc|cc||ccc|ccc|ccc@{}}
\toprule
& \multicolumn{5}{c||}{\textbf{TDX} (2--128 views)} & \multicolumn{9}{c}{\textbf{Long context}} \\
& \multicolumn{3}{c|}{Pose AUC $\uparrow$} &  & \multicolumn{1}{c||}{} & \multicolumn{3}{c|}{2--512 frames} & \multicolumn{3}{c|}{513--1,024 frames} & \multicolumn{3}{c}{1,025--2,048 frames} \\
\textbf{Method} & @1 & @5 & @30 & ATE $\downarrow$ & Ray $\downarrow$ & @1 $\uparrow$ & @5 $\uparrow$ & @30 $\uparrow$ & @1 $\uparrow$ & @5 $\uparrow$ & @30 $\uparrow$ & @1 $\uparrow$ & @5 $\uparrow$ & @30 $\uparrow$ \\
\midrule
COLMAP~\cite{schonberger2016sfm} & 12.0 & 43.3 & 60.4 & 17.45 & 20.30 & \cellcolor{tabsecond}6.4 & 50.1 & 81.0 & 3.2 & 43.9 & 84.1 & \cellcolor{tabsecond}2.2 & 37.6 & 68.2 \\
COLMAP (full res.)~\cite{schonberger2016sfm} & 11.8 & 44.4 & 61.7 & 20.69 & 29.96 & \cellcolor{tabfirst}7.5 & \cellcolor{tabsecond}54.2 & 86.5 & 3.2 & 42.9 & 79.4 & \cellcolor{tabfirst}2.3 & 39.5 & 76.0 \\
GLOMAP~\cite{pan2024glomap} & 17.6 & 64.4 & 88.3 & 3.96 & 2.72 & 6.2 & 49.0 & 84.0 & \cellcolor{tabfirst}4.1 & 46.0 & 79.3 & 2.1 & 36.3 & 78.5 \\
GLOMAP (full res.)~\cite{pan2024glomap} & \cellcolor{tabsecond}18.3 & \cellcolor{tabsecond}65.2 & 90.1 & 3.58 & 2.10 & 6.0 & 46.0 & 76.3 & \cellcolor{tabsecond}4.0 & \cellcolor{tabsecond}46.3 & 84.2 & \cellcolor{tabsecond}2.2 & 37.7 & 78.0 \\
GLUEMAP~\cite{pan2026gluemap} & 15.2 & 62.8 & 90.6 & 2.70 & 1.44 & 4.6 & 49.9 & \cellcolor{tabsecond}90.6 & 2.7 & 45.6 & \cellcolor{tabsecond}88.8 & 2.0 & \cellcolor{tabsecond}44.0 & \cellcolor{tabsecond}85.2 \\
\bottomrule
\end{tabular}%
}%
}
\end{table*}

\clearpage\clearpage

{
    \small
    \bibliographystyle{ieeenat_fullname}
    \bibliography{references}
}

\end{document}